\pdfoutput=1
\documentclass[10pt]{article}
\usepackage{enumerate}
\usepackage[OT1]{fontenc}
\usepackage{amsmath,amssymb}
\usepackage{natbib}
\usepackage[usenames,dvipsnames]{xcolor}
\usepackage{geometry}
\usepackage{dsfont}
\usepackage{pgfplots}
\usepackage{smile}
\usepackage{multirow}
\usepackage{rotating}
\usepackage{esvect}
\usepackage{tikz}
\usetikzlibrary{patterns}
\usetikzlibrary{arrows}
\usepackage[colorlinks,
            linkcolor=mydarkblue,
            anchorcolor=blue,
            citecolor=blue
            ]{hyperref} 
\usepackage{algorithm}
\usepackage{algorithmic}
\usepackage[most,skins]{tcolorbox}
\definecolor{rliableolive}{HTML}{BBCC33}
\definecolor{rliableblue}{HTML}{77AADD}
\definecolor{rliablered}{HTML}{EE8866}
\definecolor{LightCyan}{rgb}{0.88,1,1}
\definecolor{darkblue}{HTML}{2878D9}
\definecolor{navyblue}{HTML}{0000FF}

\usepackage{enumitem}
\usepackage{acronym}
\acrodef{svd}[SVD]{Singular-Value Decomposition}
\acrodef{rgi}[RGI]{Relative Generalization Invariance}
\acrodef{argi}[ARGI]{Asymptotic RGI}
\acrodef{llm}[LLM]{Large Language Model}
\acrodef{ntk}[NTK]{Neural Tangent Kernel}
\acrodef{mf}[MF]{Mean-Field}
\acrodef{ccc}[CCC]{Concordance Correlation Coefficient}
\acrodef{ood}[OOD]{Out-Of-Distribution}

\usepackage{wrapfig}

\definecolor{sorange}{RGB}{252,91,90}
\definecolor{sblue}{RGB}{9,48,138}
\definecolor{syellow}{RGB}{253,179,51}
\definecolor{steal}{RGB}{19,119,116}

\theoremstyle{plain}

\usepackage{mathrsfs}
\usepackage{fullpage}

\usepackage{hyperref}
\usepackage[protrusion=false,expansion=true]{microtype}

\usepackage{xcolor}
\usepackage{amsmath, amssymb}
\usepackage{float} 
\usepackage{natbib}
\usepackage[usenames, dvipsnames]{xcolor}
\usepackage{bm}
\usepackage{graphicx}
\usepackage{hhline}
\usepackage{wrapfig}
\usepackage{dsfont}
\usepackage{pgfplots}
\usepackage{multirow}
\usepackage{rotating}
\usepackage{enumerate}
\usepackage{esvect}
\usepackage{threeparttable}

\usepackage[utf8]{inputenc} 
\usepackage[T1]{fontenc}    
\usepackage{hyperref}       
\usepackage{url}            
\usepackage{booktabs}       
\usepackage{amsfonts}       
\usepackage{nicefrac}       

\usepackage{xcolor}         

\usepackage{tikz}
\usetikzlibrary{patterns}
\usetikzlibrary{arrows}
\usepackage{longtable}         
\usepackage{booktabs}           
\usepackage{array}          
\usepackage{multirow}  
\usepackage{framed}
\colorlet{shadecolor}{orange!15}
\usepackage{algorithm}
\usepackage{algorithmic}
\usepackage{siunitx}

\definecolor{mydarkblue}{rgb}{0,0.08,0.45}
\hypersetup{
	colorlinks=true,
	urlcolor=magenta,
	citecolor=mydarkblue,
}

\usepackage[most,skins]{tcolorbox}
\definecolor{rliableolive}{HTML}{BBCC33}
\definecolor{rliableorange}{HTML}{9A5F51}
\definecolor{rliableblue}{HTML}{77AADD}
\definecolor{rliablered}{HTML}{EE8866}
\definecolor{LightCyan}{rgb}{0.88,1,1}
\definecolor{darkblue}{HTML}{2878D9}
\definecolor{navyblue}{HTML}{0000FF}

\newtcolorbox{AIbox}[2][]{aibox,title=#2,colback=rliableblue!10!white,#1}

\def\##1\#{\begin{align}#1\end{align}}
\def\$#1\${\begin{align*}#1\end{align*}}

\usepackage{arydshln}
\usepackage{diagbox}

\acrodef{ffn}[FFN]{Feed-Forward Networks}
\acrodef{mha}[MHA]{Multi-Head Attention}
\acrodef{gd}[GD]{Gradient Descent}
\acrodef{oco}[OCO]{Online Convex Optimization}
\acrodef{cnn}[CNN]{Convolutional Neural Network}

\usepackage{tcolorbox}
\usepackage{xcolor}
\definecolor{lightroyalblue}{HTML}{F6F8FD} 
\definecolor{lightorange}{RGB}{252,236,219}
\definecolor{royalblue}{HTML}{4169E1}
\definecolor{lighterblue}{HTML}{f2fafd}  

\definecolor{keycolor}{HTML}{B5605C}         
\definecolor{morandibluelight}{HTML}{E2ECF7} 
\definecolor{morandibluedeep}{HTML}{6E8AAD}  

\definecolor{LightCyan}{rgb}{.9, .95, 1.}
\definecolor{rowblue}{RGB}{232,241,255}

\usepackage{tcolorbox}
\usepackage{xcolor}

\newcounter{observation}
\renewcommand{\theobservation}{\arabic{observation}}

\newtcolorbox{abox}[1][]{
  enhanced,
  colback=morandibluelight,
  colframe=morandibluelight,
  boxrule=0pt,
  arc=0pt,
  outer arc=0pt,
  left=10pt,
  right=8pt,
  top=6pt,
  bottom=6pt,
  borderline west={2pt}{0pt}{morandibluedeep},
  before upper={%
    \refstepcounter{observation}%
    \textbf{Observation~\theobservation%
    \if\relax\detokenize{#1}\relax
    \else\ (#1)%
    \fi.}\enspace
  }
}

\usepackage{amsmath,amsfonts,bm}

\def\eqref#1{equation~\ref{#1}}

\def\1{\bm{1}}

\DeclareMathAlphabet{\mathsfit}{\encodingdefault}{\sfdefault}{m}{sl}
\SetMathAlphabet{\mathsfit}{bold}{\encodingdefault}{\sfdefault}{bx}{n}

\usepackage{capt-of}

\acrodef{fp32}[FP32]{32-bit Floating Point}
\acrodef{fp16}[FP16]{16-bit Floating Point}
\acrodef{FA}[\textsc{FA}]{FlashAttention}
\acrodef{bf16}[BF16]{Brain Floating Point 16}
\acrodef{fp8}[FP8]{8-bit floating point}
\acrodef{NS5}[$\operatorname{NS5}$]{five-step Newton--Schulz map}

\usepackage{xcolor}
\definecolor{morandibluelight}{RGB}{236,241,244}
\definecolor{morandibluedeep}{RGB}{87,113,128}

\usepackage[most]{tcolorbox}

\title{Demystifying Maximum Attention-Logit Dynamics in Muon Training}

\author{
    Tianyu Ruan\textsuperscript{1,2,$\ast$} \quad
    Fengzhuo Zhang\textsuperscript{3,$\ast$,$\dagger$} \quad
    Shenggui Li\textsuperscript{4,$\ast$} \\
    Shuche Wang\textsuperscript{3} \quad
    Tianwei Zhang\textsuperscript{4} \quad
    Shihua Zhang\textsuperscript{1,2} \\
    \textsuperscript{1}University of Chinese Academy of Sciences \\
    \textsuperscript{2}Academy of Mathematics and Systems Science, CAS \\
    \textsuperscript{3} National University of Singapore \quad
    \textsuperscript{4} Nanyang Technological University
}
\date{}

\begin{document}

\maketitle
\begingroup
\renewcommand{\thefootnote}{}
\footnotetext{$\ast$ Equal contribution.\quad $\dagger$ Project Lead.}
\footnotetext{Correspondence to:
\textless{}fengzhuo.zhang@yale.edu\textgreater{},
\textless{}zsh@amss.ac.cn\textgreater{}}
\endgroup

\begin{abstract}
Muon has been widely adopted in language-model training due to its superior efficiency, yet the origin of its excess late-stage attention-logit growth remains unclear. Our work systematically investigates the maximum attention-logit dynamics in Muon training. First, by comparing different attention implementations and numerical precisions, we show that excess late-stage growth appears only with FlashAttention (FA) in Brain Floating Point 16 (BF16), indicating that it is not intrinsic to the optimizer design but originates from numerical errors. We further find that, after an early transient, the resulting gradient errors become persistently rank-one, with stable directions and consistent signs, causing them to accumulate coherently rather than cancel and producing structured high-logit heads. Second, motivated by this structure, we analyze a representative retrieval task with additive rank-one gradient errors and prove that the precision-induced logit gap is negligible in the early stage but becomes dominant later, directly linking the observed errors to the two-stage logit growth. Finally, we identify the FA intermediate quantities most responsible for this growth and mitigate it by selectively increasing their precision. Experiments show that these interventions provide a new trade-off between training performance and logit magnitude relative to existing methods.
\begin{figure}[h]
    \centering
    \includegraphics[width=0.9\linewidth]{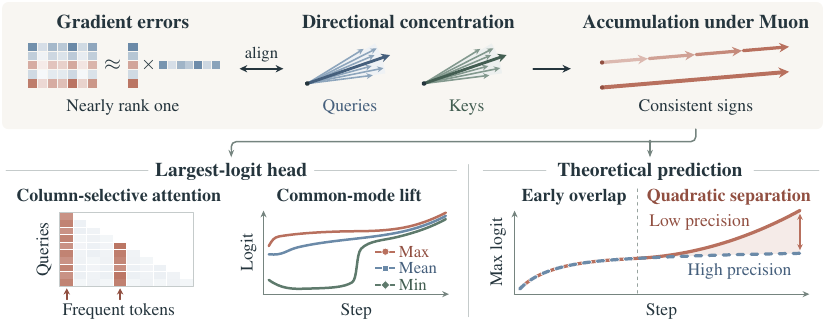}
    \caption{
    Mechanism of excess attention-logit growth under Muon. Nearly rank-one gradient errors align with the mean query and key directions and maintain consistent signs across training steps. The resulting error accumulation induces column-selective attention and a common-mode logit lift. Our theory explains the initial overlap and subsequent separation of attention logits under low- and high-precision training.
    }
    \label{fig:teaser}
\end{figure}

\end{abstract}

\section{Introduction}
\label{sec:introduction}

Muon has shown strong efficiency relative to Adam in \acp{llm} pretraining and is increasingly adopted in large-scale training~\citep{liu2025muon,xu2026deepseek}. By exploiting the matrix structure of parameters to normalize gradients, it improves the learning of tail information in pretraining data~\citep{wang2026muon,kim2026sharp} and achieves the same validation loss in nearly half the training time of Adam~\citep{jordan2024muon}.

Despite its superior efficiency, Muon has been observed to exhibit excess attention-logit growth during late-stage \ac{llm} training~\citep{team2025kimi}. QK-Clip mitigates this behavior by controlling the magnitude of the query and key parameters~\citep{team2025kimi}, but does not analyze its underlying cause. The mechanism driving this excess growth therefore remains unclear. In this work, we systematically investigate the maximum attention-logit dynamics in Muon training. Specifically, we ask the following questions:
\begin{itemize}[leftmargin=2em]
    \item[1. ] \emph{What is the primary source of the excess attention-logit growth observed in Muon training?}
    \item[2. ] \emph{How can the effect of this source on attention-logit growth be characterized theoretically?}
    \item[3. ] \emph{How can this mechanism guide a principled mitigation of the excess logit growth?}
\end{itemize}
To answer the first question, we compare the maximum attention-logit dynamics of Muon across attention implementations, including \textsc{Math} and \ac{FA}, and precisions, including \ac{bf16} and \ac{fp32}. We find that late-stage excess logit growth appears only with low-precision \ac{FA}, identifying its numerical errors as the primary source of the excess. We then analyze the resulting gradient discrepancies. After an early transient, these errors become approximately rank one, where the queries and keys across tokens concentrate around shared directions. Moreover, their signs and dominant directions remain stable across training, causing the errors to accumulate coherently rather than cancel, shown in Figure~\ref{fig:teaser}. This structure predicts two signatures in high-logit heads: a common-mode lift, in which the minimum, mean, and maximum logits rise together, and column-selective attention concentrated on a small set of recurring, often frequent, tokens. Our experiments confirm both predictions.

To answer the second question, we study the attention dynamics in a representative retrieval task, explicitly modeling the persistent rank-one numerical error observed above in low-precision training. By comparing the high- and low-precision dynamics, we prove that this structured error causes the late-stage excess maximum-logit growth. In the early stage, the relative maximum-logit discrepancy remains small, scaling at most as $n/(A+Bn)^2$ at step $n$ for some constants $A,B>0$. In contrast, in the late stage, the discrepancy grows quadratically while the high-precision maximum logit grows only logarithmically, yielding a relative ratio of order $n^2/\log n$. This analysis establishes a direct theoretical link between the observed rank-one gradient errors and the late-stage excess logit growth.

To answer the third question, we selectively increase the precision of the intermediate quantities identified above, revealing a trade-off among maximum-logit control and validation performance. Precision ablations identify the attention output $\texttt{O}$ as the dominant numerical-error source, with the attention probabilities $\texttt{P}$ contributing a smaller additional effect. Retaining $\texttt{O}$ in \ac{fp16} or \ac{fp32} substantially suppresses excess logit growth, while retaining $\texttt{P}$ in \ac{fp32} can provide further reduction.  Notably, Kimi K3~\citep{team2026kimi} also retains the attention output in \ac{fp32} during large-scale training to mitigate biased rounding errors in FlashAttention. These kernel-level interventions offer a different trade-off between performance and logit magnitude from existing techniques such as QK-Clip~\citep{team2025kimi} and QK-Norm~\citep{dehghani2023scaling}.

In summary, we identify a clear mechanism for Muon’s excess logit growth: low-precision \ac{FA} induces persistent rank-one gradient errors that Muon coherently accumulates, driving excess maximum-logit growth and structured high-logit heads. Selectively increasing the precision of key intermediate quantities mitigates this growth while offering a new performance--logit trade-off.

\section{Preliminaries}
\label{sec:preliminaries}

\textbf{Causal self-attention} captures the token relationship within sequences by self-weighted sums. Let $x_i\in\mathbb R^d$, $i=1,\ldots,T$, denote the hidden-state embedding at position $i$. Attention weights are obtained from scaled inner products of learned projections of these embeddings. First, each embedding is mapped to a query and key as $q_i=W_Qx_i+b_Q$ and $k_i=W_Kx_i+b_K$, where $W_Q,W_K\in\mathbb R^{d_h\times d}$ and $b_Q,b_K\in\mathbb R^{d_h}$. Second, under Rotary Positional Embeddings (RoPE) \citep{su2024roformer}, positional information is injected by rotating them to $R_iq_i$ and $R_ik_i$, where $R_i\in\mathbb R^{d_h\times d_h}$ is unitary. Specifically, writing $R_{ij}=R_i^\top R_j$, the attention logit and its scaled version are $L_{ij}=q_i^\top R_{ij}k_j$ and $S_{ij}=\tau L_{ij}$, respectively, where $\tau=d_h^{-1/2}$. The attention weights are normalized versions of $S_{ij}$, i.e., $P_{ij}=\exp(S_{ij})/\sum_{\ell=1}^{T}\exp(S_{i\ell})$. Finally, the output is $O_i=\sum_{j=1}^{T}P_{ij}v_j$, where $v_j=W_Vx_j+b_V$, $W_V\in\mathbb R^{d_h\times d}$, and $b_V\in\mathbb R^{d_h}$. During training, backpropagation through the attention scores gives $\mathrm{d}q_i=\tau\sum_{j\le i}\mathrm{d}S_{ij}R_{ij}k_j$ and $\mathrm{d}k_j=\tau\sum_{i\ge j}\mathrm{d}S_{ij}R_{ij}^\top q_i$, where $\mathrm{d}X$ denotes the gradient of the loss $\mathcal L$ with respect to $X$. For NoPE, the rotations are removed, i.e., $R_i=I$ and $L_{ij}=q_i^\top k_j$. For our later analysis, given a set of token sequences $\mathcal B$ and attention head $h$, we define the maximum attention logit as $\operatorname{Logit}_{\max}^{h}(\mathcal B)=\max_{b\in\mathcal B}\max_{1\le j\le i\le T}L_{ij}^{h}(b)$, where $L_{ij}^{h}(b)$ denotes the attention logit at positions $(i,j)$ for sample $b=(x_1,\cdots,x_T)$.

\textbf{Attention implementations} specify how attention is executed on hardware, with two common choices being \textsc{Math} and \ac{FA}. \textsc{Math} materializes the score matrix $S$ and probability matrix $P$ in full, whereas the I/O-aware \ac{FA} uses tiled computation and online softmax to avoid materializing these and maintain a small set of intermediate quantities~\citep{dao2022flashattention,dao2024flashattention}. In low-precision \ac{FA}, e.g., \ac{bf16}, some selected intermediate quantities are rounded to the target precision, but softmax statistics and accumulations are always maintained in \ac{fp32}. Specifically, in the forward pass, \ac{FA} computes $S$ and $P$ tile-wise, maintaining the row-wise softmax statistics and output accumulator in \ac{fp32} and storing the resulting row-wise log-sum-exp values for backward. In this process, $P$ is rounded before the low-precision $PV$ multiplication, and the normalized accumulator is rounded when $O$ is stored. The backward pass likewise proceeds tile-wise using the stored log-sum-exp values. With RoPE, let $\widetilde Q,\widetilde K,V,O\in\mathbb R^{T\times d_h}$ stack $(R_iq_i)^\top,(R_ik_i)^\top,v_i^\top,$ and $O_i^\top$ row-wise. Then the backward pass first reconstructs $P$ tile-wise and computes $\mathrm{d}P=\mathrm{d}O V^\top$ together with the row-wise softmax correction $D=\operatorname{rowsum}(\mathrm{d}O\circ O)$, where $\circ$ denotes element-wise multiplication. It then forms $\mathrm{d}S=P\circ(\mathrm{d}P-D\mathbf 1^\top)$, where $\mathbf 1\in\mathbb R^T$ is the all-ones vector. Finally, it propagates through the query--key products as $\mathrm{d}\widetilde K=\tau,\mathrm{d}S^\top\widetilde Q$ and $\mathrm{d}\widetilde Q=\tau,\mathrm{d}S\widetilde K$. Here, causal-masked entries of $P$ and $\mathrm{d}S$ are zero. Rotating the gradients back gives $\mathrm{d}q_i=R_i^\top\mathrm{d}\widetilde q_i$ and $\mathrm{d}k_i=R_i^\top\mathrm{d}\widetilde k_i$, recovering the causal-attention gradients above. Suppressing the batch index, the corresponding parameter gradients are
$
\mathrm{d}W_Q=\sum_{i=1}^T \mathrm{d}q_i x_i^\top,
\text{ and }
\mathrm{d}W_K=\sum_{i=1}^T \mathrm{d}k_i x_i^\top.
$
For NoPE, setting $R_i=I$ reduces the above expressions to $\widetilde Q=Q$ and $\widetilde K=K$. See Appendix~\ref{sec:related-work} for more related works.

\textbf{Muon} has recently emerged as a matrix-aware optimizer for large-scale \acp{llm} training \citep{jordan2024muon,liu2025muon}. It updates matrix parameters using a spectrally normalized gradient estimate. For a matrix parameter $W_t\in\mathbb R^{m\times n}$, let $G_t=\mathrm{d}W_t$ denote its backpropagated gradient. Muon first forms a momentum-based gradient estimate 
$
M_t=\beta M_{t-1}+(1-\beta)G_t, \text{ and }M_0=0,
$
where $\beta\in[0,1)$. It then normalizes the nonzero singular values of $M_t$ to one for the parameter update. In practice, Muon approximates this normalization using \ac{NS5} as follows. With $(\omega_0,\omega_1,\omega_2)$ as $(3.4445,-4.7750,2.0315)$ and $\varepsilon_{\mathrm{NS}}>0$, initialize $X_0=M_t/(\Vert M_t\Vert_F+\varepsilon_{\mathrm{NS}})$ and iterate
$
Y_r=X_rX_r^\top,
X_{r+1}=\omega_0X_r+(\omega_1Y_r+\omega_2Y_r^2)X_r
\text{ for } r=0,\ldots,4.
$
We denote the resulting $X_5$ as $\operatorname{NS5}(M_t)$ and update
$W_{t+1}=W_t-\eta_t\operatorname{NS5}(M_t)$,
where $\eta_t$ is the learning rate.

\section{Empirical Analyses of Maximum Logit Growth}
\label{sec:intrinsic-interaction}

\paragraph{Experimental setting}
\label{subsec:observation-setting}
Throughout the paper, we train 124M- and 1B-parameter GPT-2 models on FineWeb~\cite{penedo2024the} for $10{,}000$ steps. For each model size, we sweep learning rates over $\{1,2,5\}\times\{10^{-6},10^{-5},10^{-4},10^{-3},10^{-2}\}$ and select the best according to validation loss. Our main experiments consider RoPE, NoPE, and sinusoidal positional encoding, without additional query--key normalization unless otherwise specified. For clarity, the main text focuses on RoPE, with the remaining positional-encoding results reported in Appendix~\ref{app:additional-pe-experiments}. Additional experimental details are provided in Appendix~\ref{app:experimental-details}. 

\vspace{-0.8em}
\subsection{Excess Logit Growth Originates From Numerical Errors}
\label{subsec:intrinsic-interaction-growth}
\begin{figure*}[t]
\centering
\subfigure[Maximum logit]{ \includegraphics[width=0.23\textwidth]{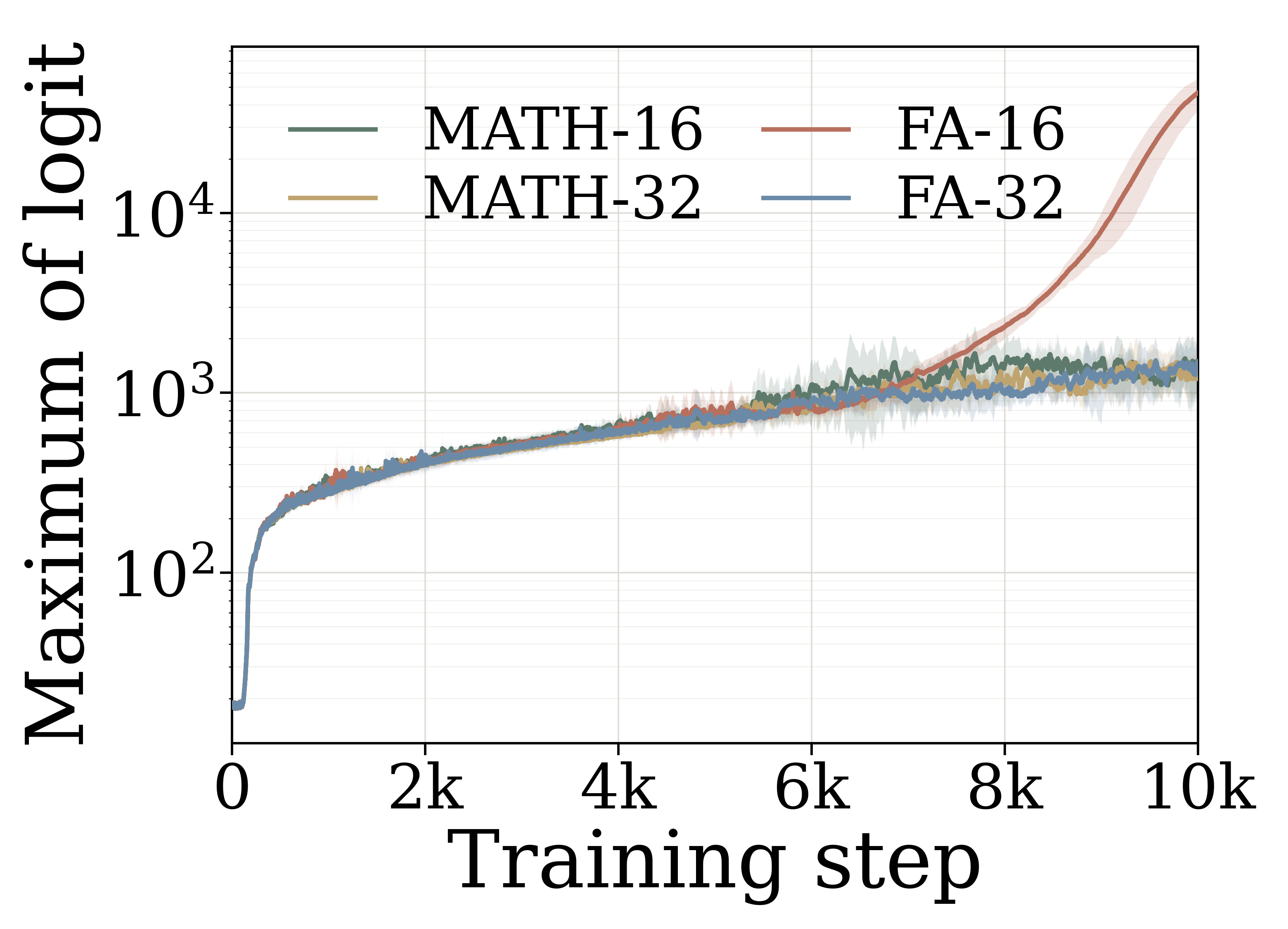} \label{fig:rope-logit} } 
\subfigure[Validation loss]{ \includegraphics[width=0.23\textwidth]{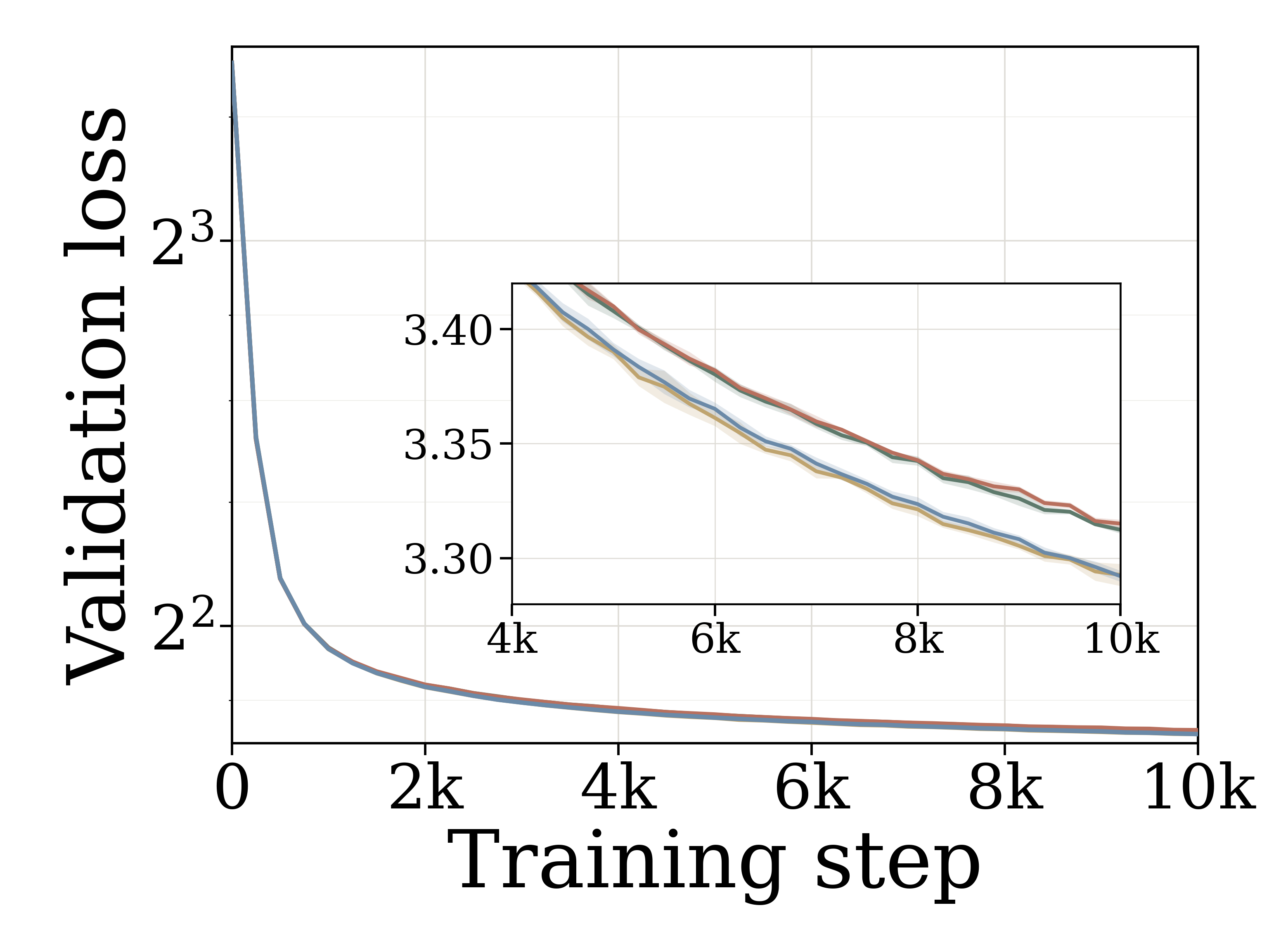}
\label{fig:rope-valloss} }
\subfigure[Maximum logit in \cite{qiu2025low}]{
    \includegraphics[width=0.23\textwidth]{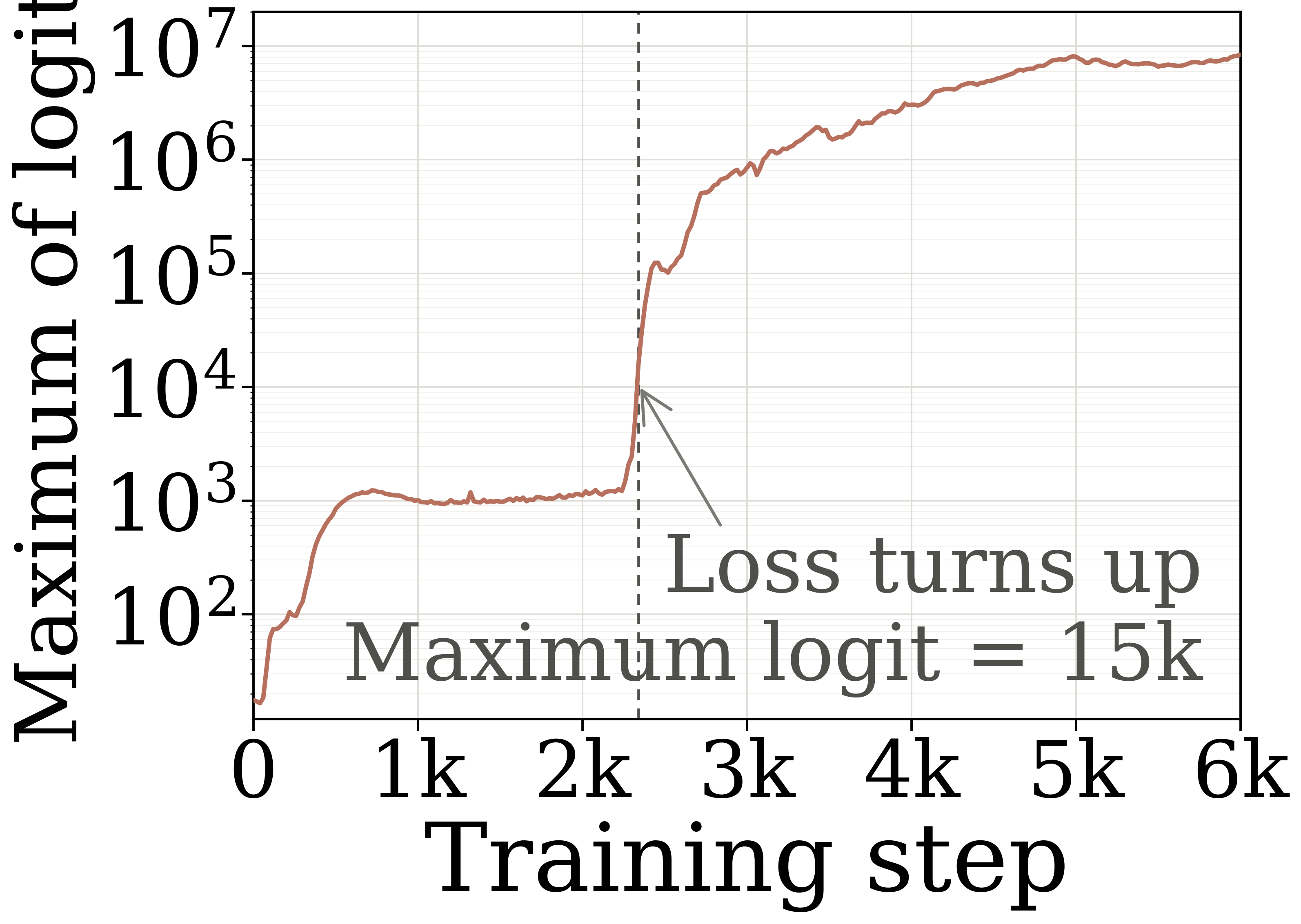}
    \label{fig:collapse-logitmax}
}
\subfigure[Training loss in \cite{qiu2025low}]{
    \includegraphics[width=0.22\textwidth]{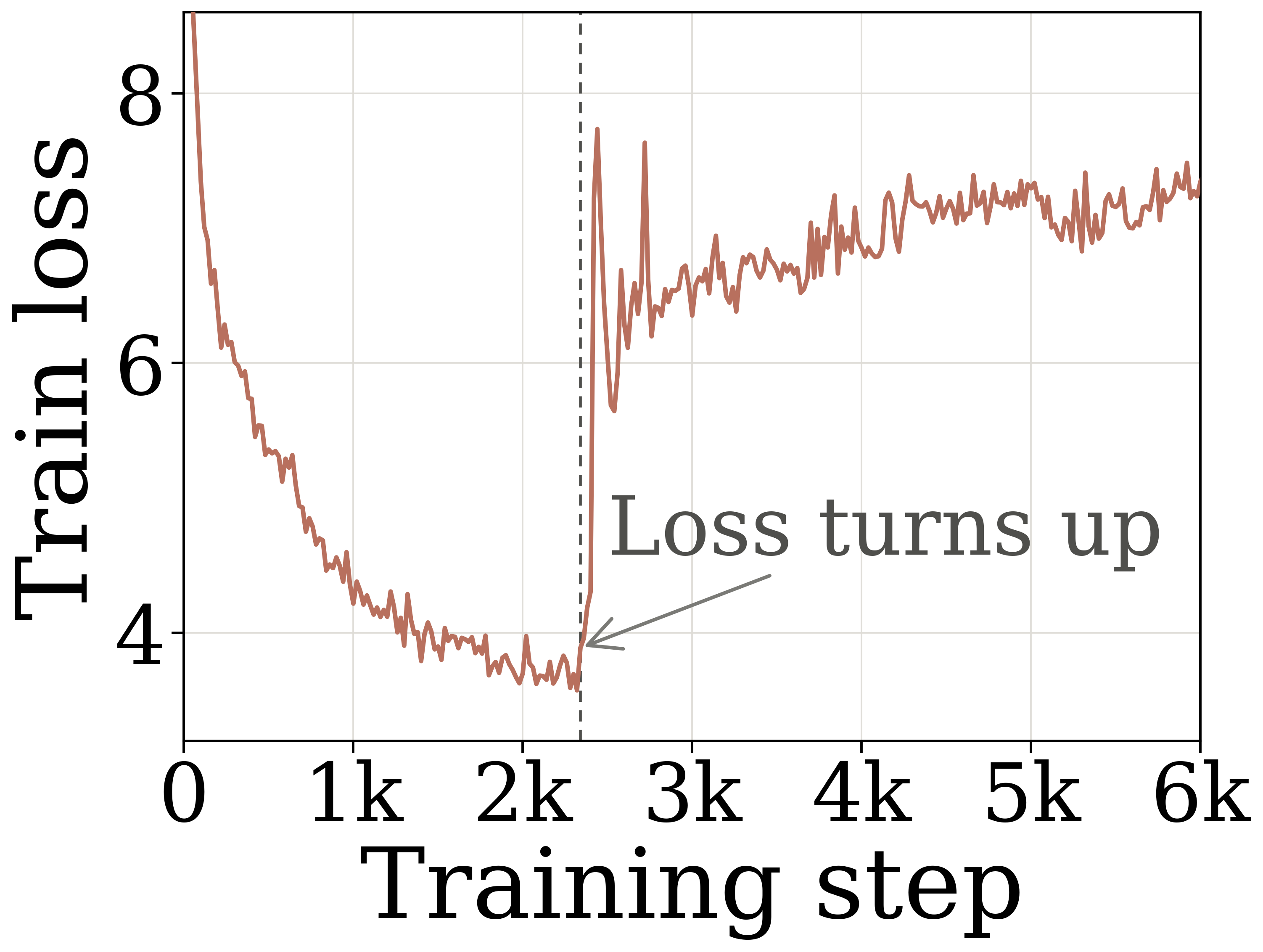}
    \label{fig:collapse-trainloss}
}
\vspace{-1em}
\caption{Maximum attention logits and losses in successful \textsc{FA-16} and collapsed runs.
(a)--(b) Under RoPE, \textsc{FA-16} departs from the intrinsic logit trajectory at late stages while maintaining validation loss comparable to \textsc{FA-32} (five-seed average).
(c)--(d) In the collapsed run from \cite{qiu2025low}, collapse begins at $\operatorname{Logit}_{\max}\approx1.5\times10^4$, before the subsequent extreme growth, showing that collapse and excess logit growth are distinct phenomena.
}
\vspace{-1em}
\label{fig:rope-logit-loss}
\end{figure*}

To disentangle the growth related to optimizer design from implementation and numerical effects, we compare four matched settings combining \textsc{Math} or \ac{FA} attention with \ac{bf16} or \ac{fp32} training: \textsc{Math-16}, \textsc{Math-32}, \textsc{FA-16}, and \textsc{FA-32}. Among them, \textsc{Math-32} has the smallest numerical errors, as it incurs minimal quantization error and is free from the online-computation error introduced by \ac{FA}. As shown in Figure~\ref{fig:rope-logit}, \textsc{Math-16}, \textsc{Math-32}, and \textsc{FA-32} follow a common trajectory: their maximum logits increase rapidly from approximately $20$ and soon enter an approximately linear growth regime, eventually reaching values on the order of $10^3$. We refer to the trajectory of \textsc{Math-32}, which is also shared by \textsc{Math-16} and \textsc{FA-32}, as the \emph{intrinsic logit growth}, since it persists in the setting with minimal numerical error.


Against this intrinsic trajectory, \textsc{FA-16}, which combines \ac{FA} with low-precision arithmetic and is commonly used in large-scale LLM training~\citep{team2025kimi,xu2026deepseek}, exhibits a clear two-stage behavior, as shown in Figure~\ref{fig:rope-logit}. Initially, its maximum attention logit is nearly indistinguishable from that of \textsc{Math-32}; after approximately step $6{,}000$, it departs from the intrinsic trajectory and accelerates to values on the order of $10^4$. In addition to RoPE, the same two-stage behavior appears under sinusoidal positional encoding and NoPE, as shown in Appendix~\ref{app:additional-pe-experiments}. We call the additional growth of \textsc{FA-16} above the intrinsic trajectory the \emph{excess logit growth}. Its absence in \textsc{Math-16} and \textsc{FA-32} rules out \ac{bf16} arithmetic and \ac{FA} alone, respectively, suggesting that numerical errors specific to their low-precision combination contribute to the late-stage excess. Notably, this divergence in attention-logit dynamics is not mirrored in validation loss: \textsc{FA-16} and \textsc{Math-16} have nearly identical validation-loss trajectories, as do \textsc{FA-32} and \textsc{Math-32} (Figure~\ref{fig:rope-valloss}). This yields the following observation.

\begin{abox}[Intrinsic and excess logit growth]
With low-precision \ac{FA}, the maximum attention-logit growth exhibits two stages: an initial regime that closely tracks the intrinsic logit growth, followed by late-stage excess logit growth associated with numerical errors specific to low-precision \ac{FA}.
\end{abox}


Having identified numerical errors in low-precision \ac{FA} as the source of excess logit growth, we next ask whether this phenomenon is another manifestation of training collapse, a known consequence of \ac{FA} numerical errors. We define collapse as a sharp increase in training loss that fails to recover or becomes non-finite~\cite{qiu2025low}. The distinction is evident from both successful and collapsed runs. First, large attention logits need not cause collapse: in the RoPE \textsc{FA-16} run, $\operatorname{Logit}_{\max}$ reaches approximately $4\times10^4$ at step $10{,}000$ while the validation loss remains close to that of \textsc{Math-16}, and further grows to $3.46\times10^5$ by step $20{,}000$ without collapse (Figure~\ref{fig:rope-logit}). Second, in the collapsed run of \cite{qiu2025low}, collapse begins near step $2{,}340$, when $\operatorname{Logit}_{\max}\approx1.5\times10^4$, substantially below the $4\times10^4$ already reached without collapse in our successful run; logits near $10^7$ appear only after the loss has failed (Figures~\ref{fig:collapse-logitmax} and \ref{fig:collapse-trainloss}). Thus, although both can arise from numerical errors in low-precision \ac{FA}, excess logit growth and training collapse are distinct and not tightly coupled.


\subsection{Numerical Gradient Errors Are Consistently Low-rank}
\label{sec:noise-model}

To understand how numerical errors contribute to logit growth, we next examine how the gradient errors induced by low-precision \ac{FA} accumulate over training. In the following, for any quantity $Z$, let $\Delta Z=Z^{\mathrm{lo}}-Z^{\mathrm{hi}}$ denote the discrepancy between paired low-precision (\ac{bf16}) and high-precision (\ac{fp32}) \ac{FA} evaluations of the same network input and model state, differing only in the precision of the \ac{FA} kernels.

\begin{figure*}[t]
\centering
\subfigure[$\Delta G_Q$ at step $6{,}000$]{
    \includegraphics[width=0.305\textwidth]{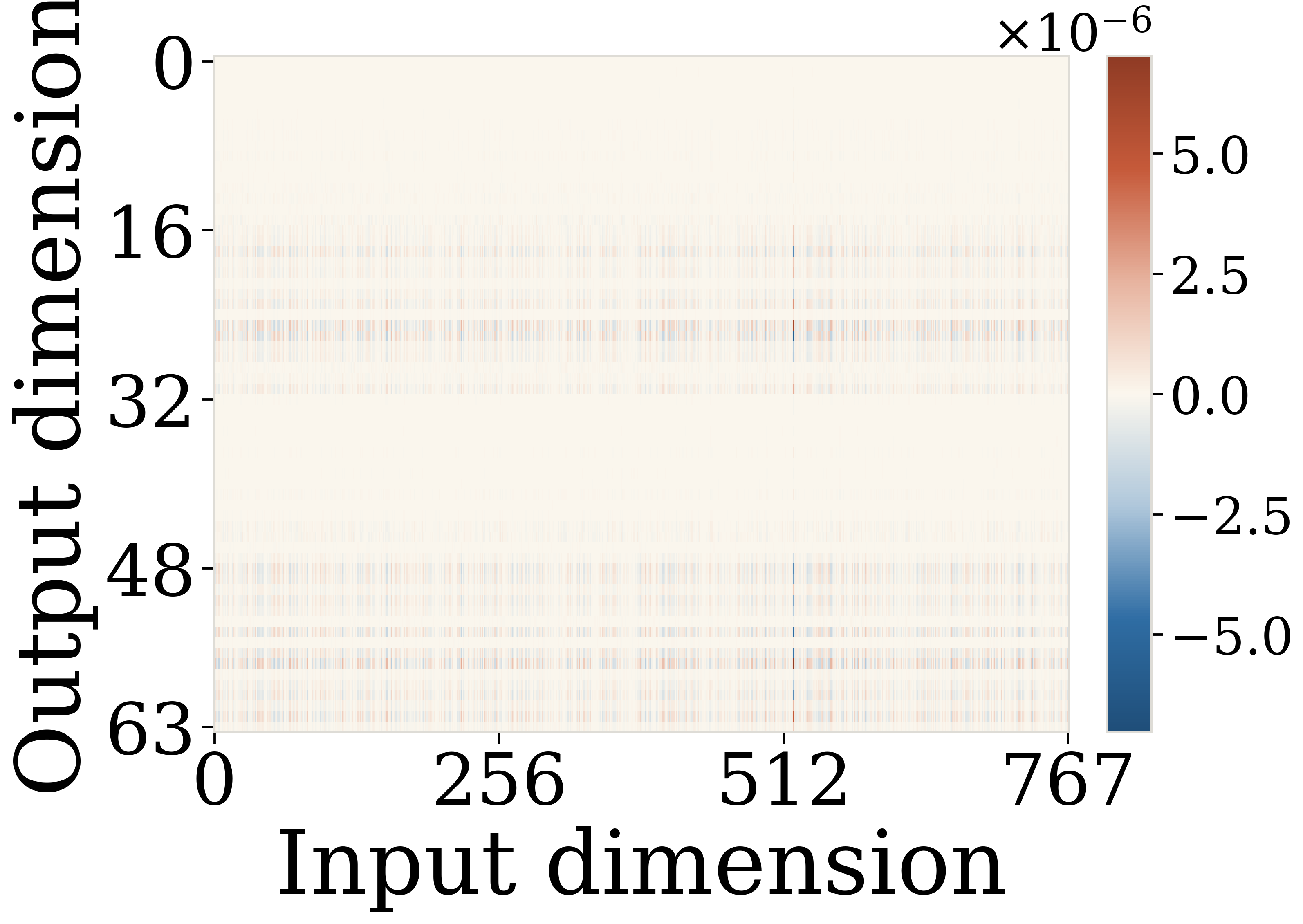}
    \label{fig:rank-one-dgq}
}
\hfill
\subfigure[$\Delta G_K$ at step $6{,}000$]{
    \includegraphics[width=0.305\textwidth]{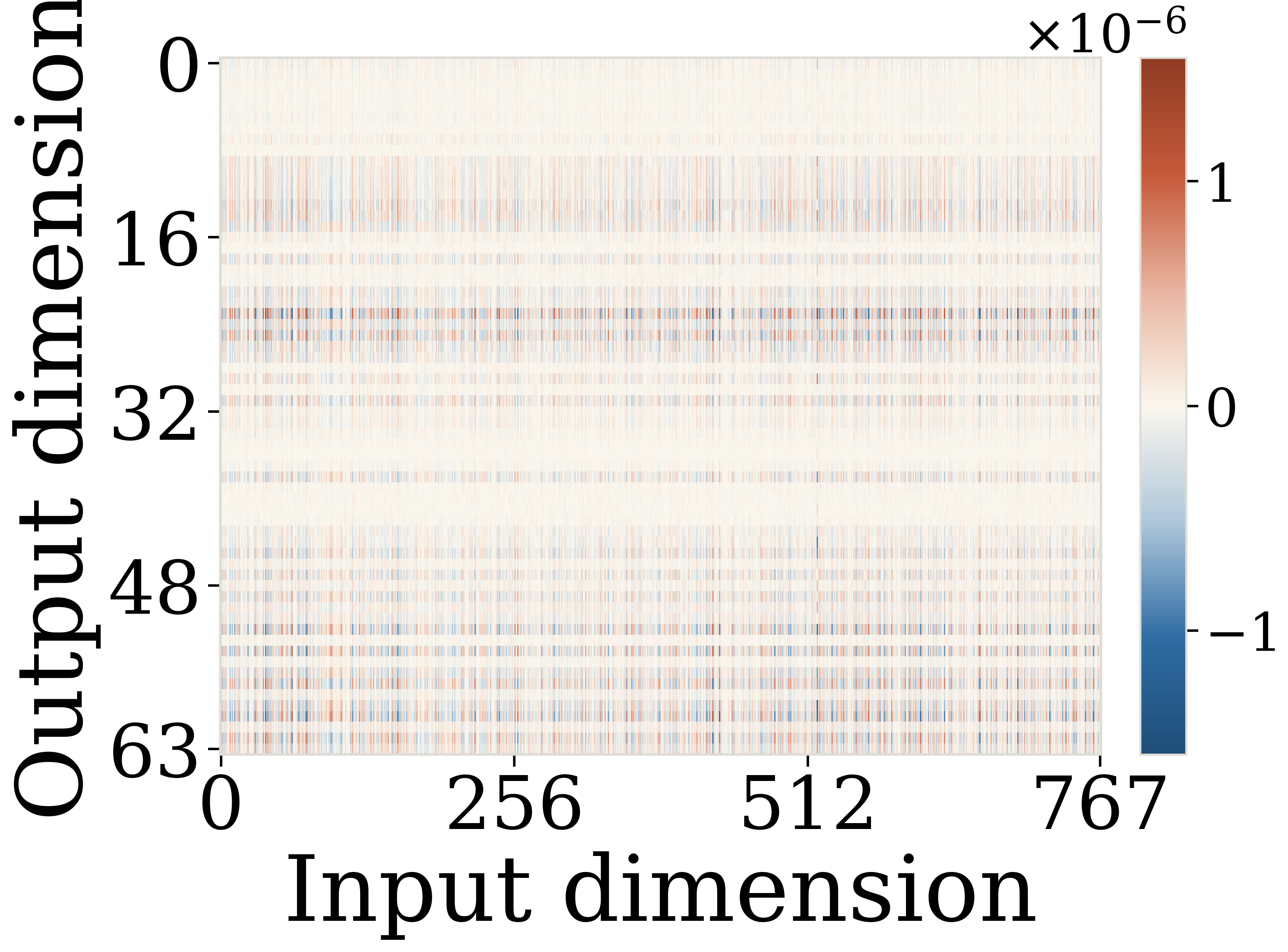}
    \label{fig:rank-one-dgk}
}
\hfill
\subfigure[Stable rank]{
    \includegraphics[width=0.29\textwidth]{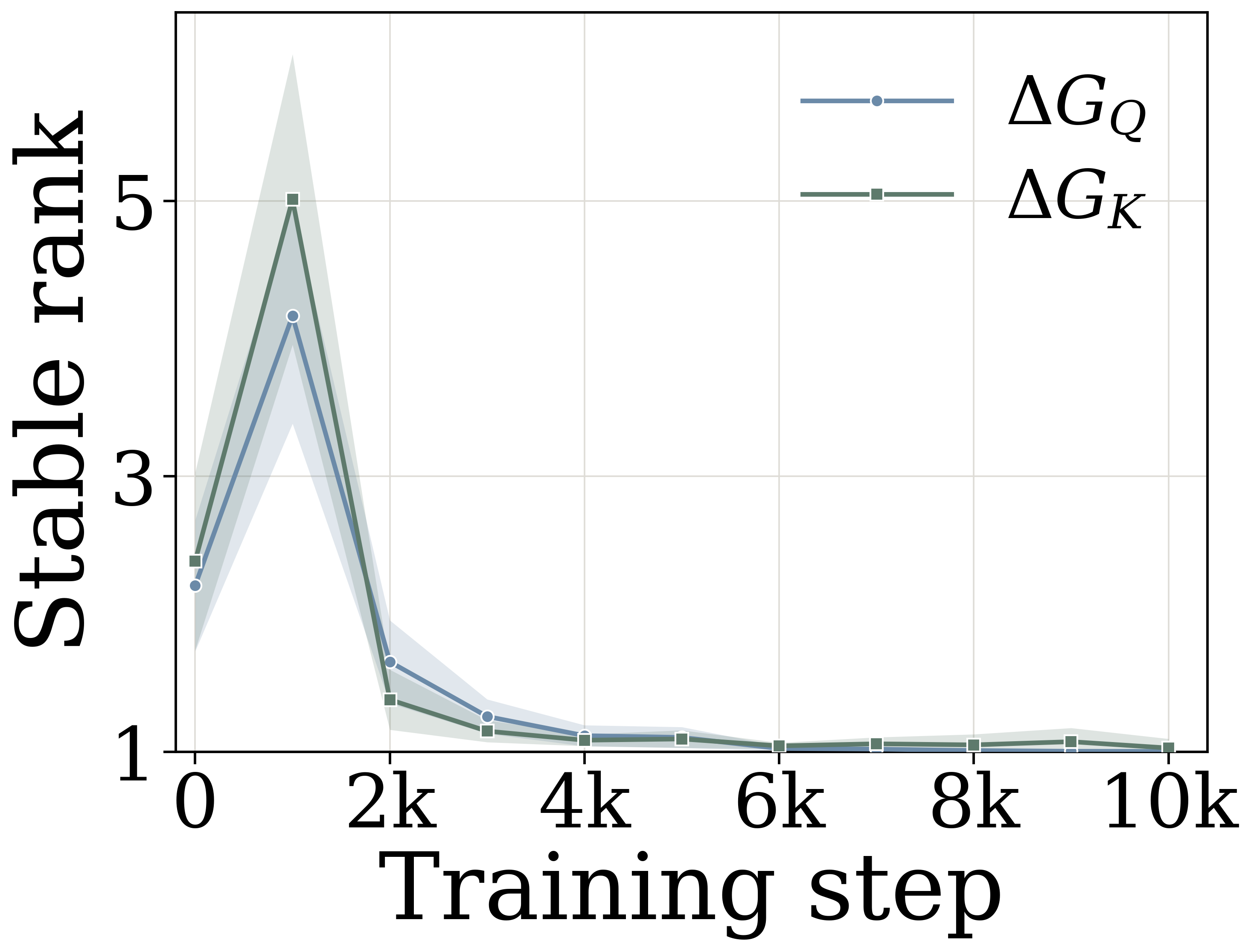}
    \label{fig:rank-one-stable-rank}
}
\vspace{-1em}
\caption{
Empirically observed rank-one gradient errors in a representative head with excess logit growth.
(a)--(b) Direct views of $\Delta G_Q$ and $\Delta G_K$ at step $6{,}000$, both exhibiting a pronounced approximately rank-one structure.
(c) The stable ranks of the two gradient errors approach one after an early transient and remain close to one thereafter.
}
\vspace{-1em}
\label{fig:rank-one-noise-validation}
\end{figure*}

\paragraph{Empirically rank-one gradient errors.}
We begin by directly inspecting the gradient errors of the query and key parameters in the logit-exploding head. As shown in Figures~\ref{fig:rank-one-dgq} and~\ref{fig:rank-one-dgk}, the gradient numerical errors of $W_Q$ and $W_K$, denoted by $\Delta G_Q=\Delta\mathrm{d}W_Q$ and $\Delta G_K=\Delta\mathrm{d}W_K$, already exhibit a pronounced rank-one structure at step $6{,}000$. This motivates us to examine whether this approximately rank-one structure persists throughout training once established. To quantify this, we track stable rank \cite{rudelson2007sampling}, \(\operatorname{srank}(Z)=\lVert Z\rVert_F^2/\lVert Z\rVert_2^2\). Figure~\ref{fig:rank-one-stable-rank} shows that the stable ranks of both $\Delta G_Q$ and $\Delta G_K$ approach one after an initial transient and remain close to one thereafter. Thus, although the numerical errors arise from many token-level operations within the attention kernel, their aggregate effect on the query and key gradients is dominated by a rank-one component.

\paragraph{Localizing the dominant numerical source.}
To understand what gives rise to the dominant rank-one component and excess logit growth, we identify the primary source of numerical error through controlled precision ablations that selectively retain intermediate quantities in \ac{fp32}, as detailed in Appendix~\ref{app:output-path-ablation}. The ablations show that preserving the attention probabilities $P$ used in the $PV$ multiplication \emph{alone} leaves the excess logit growth largely unchanged, whereas preserving the resulting attention output $O$ in higher precision suppresses most of the excess. Combining the two interventions removes the remaining excess and brings the trajectory close to the full-precision reference. These results identify the low-precision storage of $O$ as the dominant error source, while the precision of $P$ contributes a smaller additional error that further promotes logit growth. We therefore focus in what follows on how the rounding error in $O$ propagates into the query and key gradients.

\paragraph{Output rounding induces a sum of rank-one terms in the gradient error.}
Consider paired \ac{bf16} and \ac{fp32} evaluations with identical $Q,K,V,P,\mathrm{d}O$, and input features, differing only in the stored attention output $O$ due to rounding. As shown in Section~\ref{sec:preliminaries}, the output discrepancy first enters the backward pass through the row-wise correction,
$\Delta D_i=\langle \mathrm{d}O_i,\Delta O_i\rangle$,
and consequently induces
$\Delta\mathrm{d}S_{ij}=-P_{ij}\Delta D_i$.
For RoPE, defining the attention-weighted key
$\overline{k}_i=\sum_{j\le i}P_{ij}R_{ij}k_j$,
the resulting query- and key-gradient discrepancies are sums of rank-one matrices as follows.
\begin{equation}
\Delta G_Q
=-\tau\sum_{i=1}^{T}\Delta D_i\,\overline{k}_i x_i^\top,
\qquad
\Delta G_K
=-\tau\sum_{i=1}^T\Delta D_i
\sum_{j\le i}P_{ij}(R_{ij}^{\top}q_i)x_j^\top.
\label{eq:delta-gqk-output}
\end{equation}
A detailed derivation is given in Proposition~\ref{prop:output-error-propagation} in Appendix~\ref{app:output-error-propagation}. For NoPE, the same expressions follow by setting $R_{ij}=I_{d_h}$. Thus, the rounding error in $O$ propagates into both parameter gradients as weighted sums of rank-one outer products. 

\begin{figure}[t]
\centering
\subfigure[Directional concentration]{
    \includegraphics[width=0.27\textwidth]{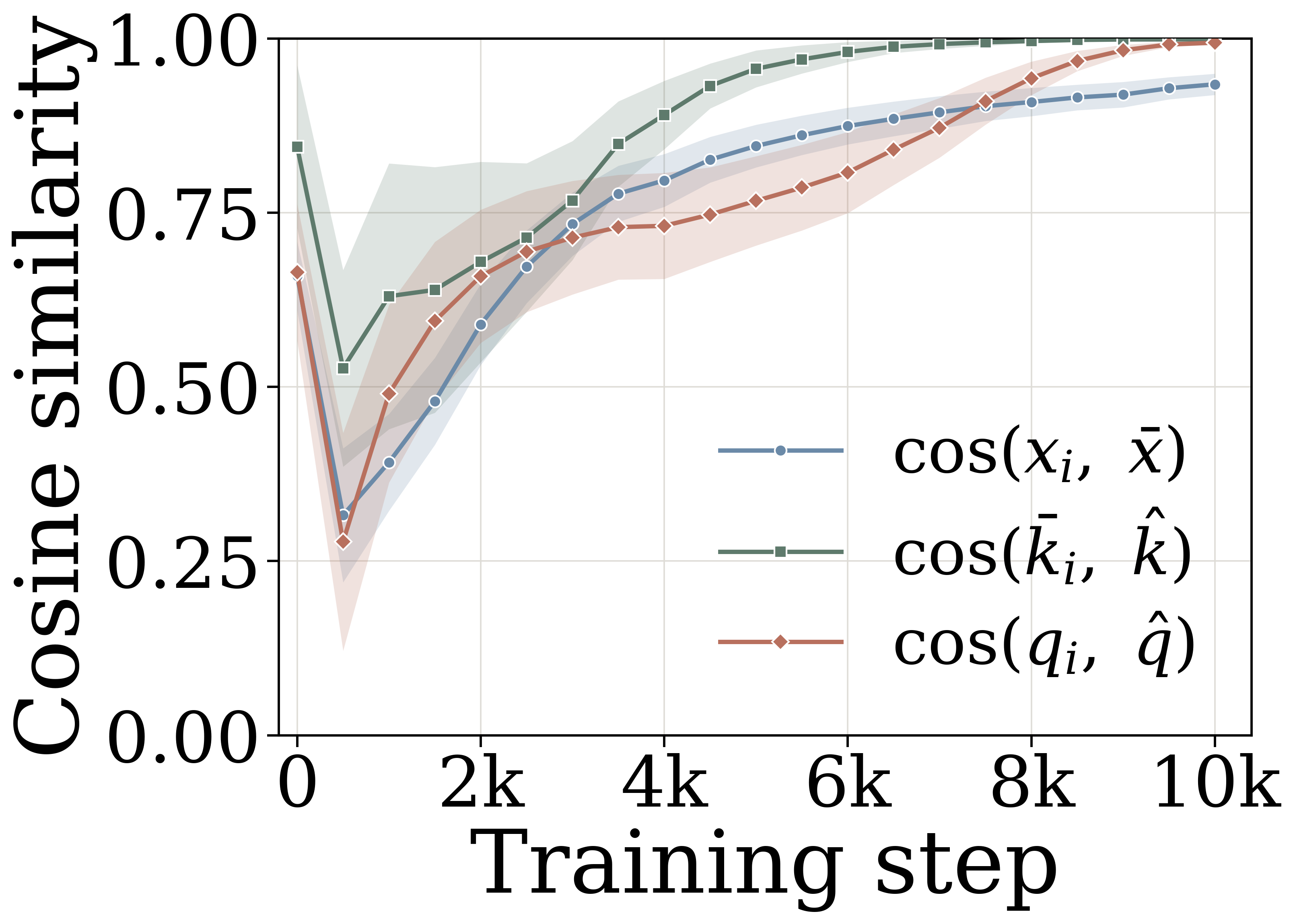}
    \label{fig:rank-one-alignment}
}
\subfigure[Directional alignment]{
    \includegraphics[width=0.27\textwidth]{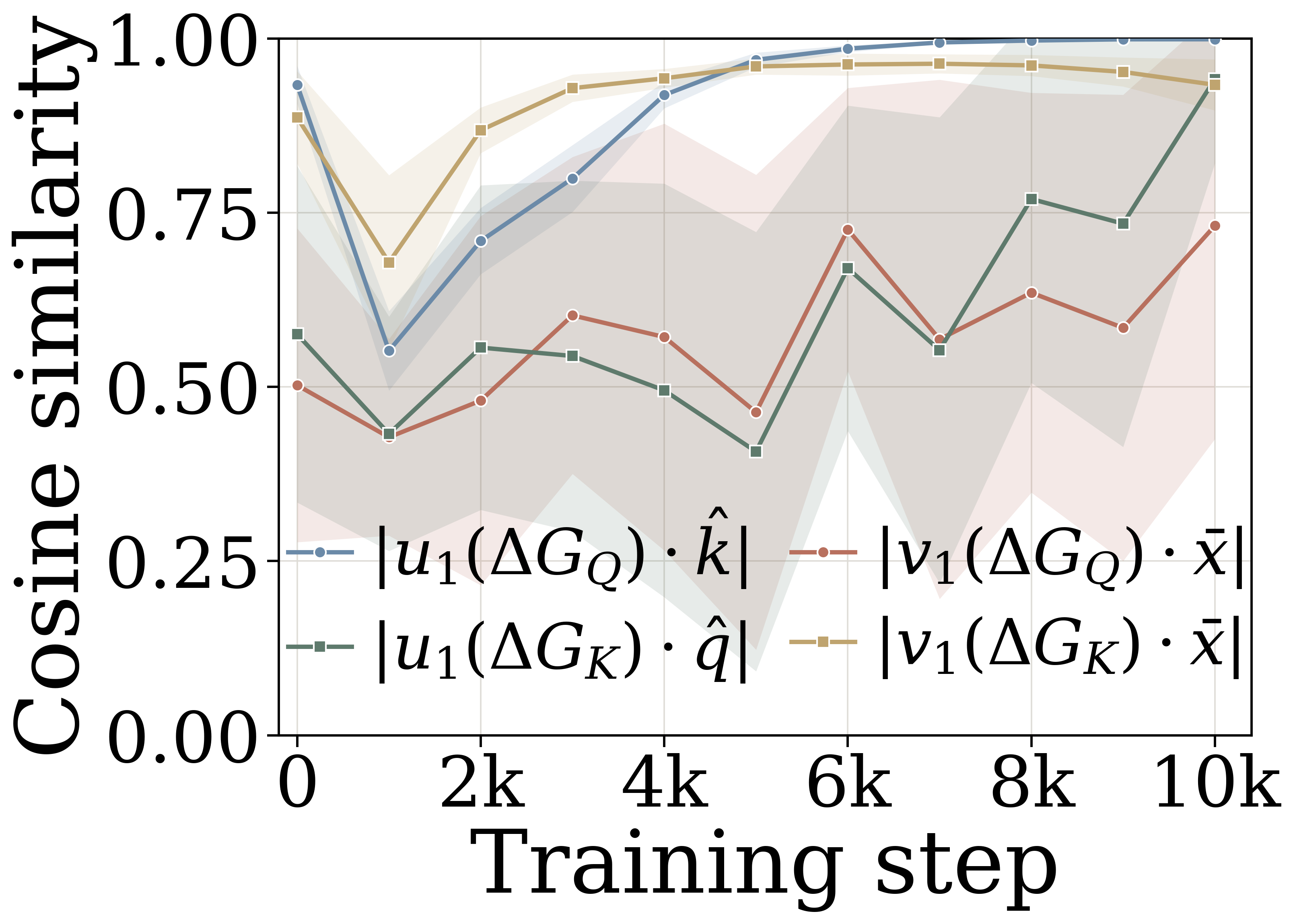}
    \label{fig:rank-one-singular-directions}
}
\subfigure[Sign consistency]{
    \includegraphics[width=0.30\textwidth]{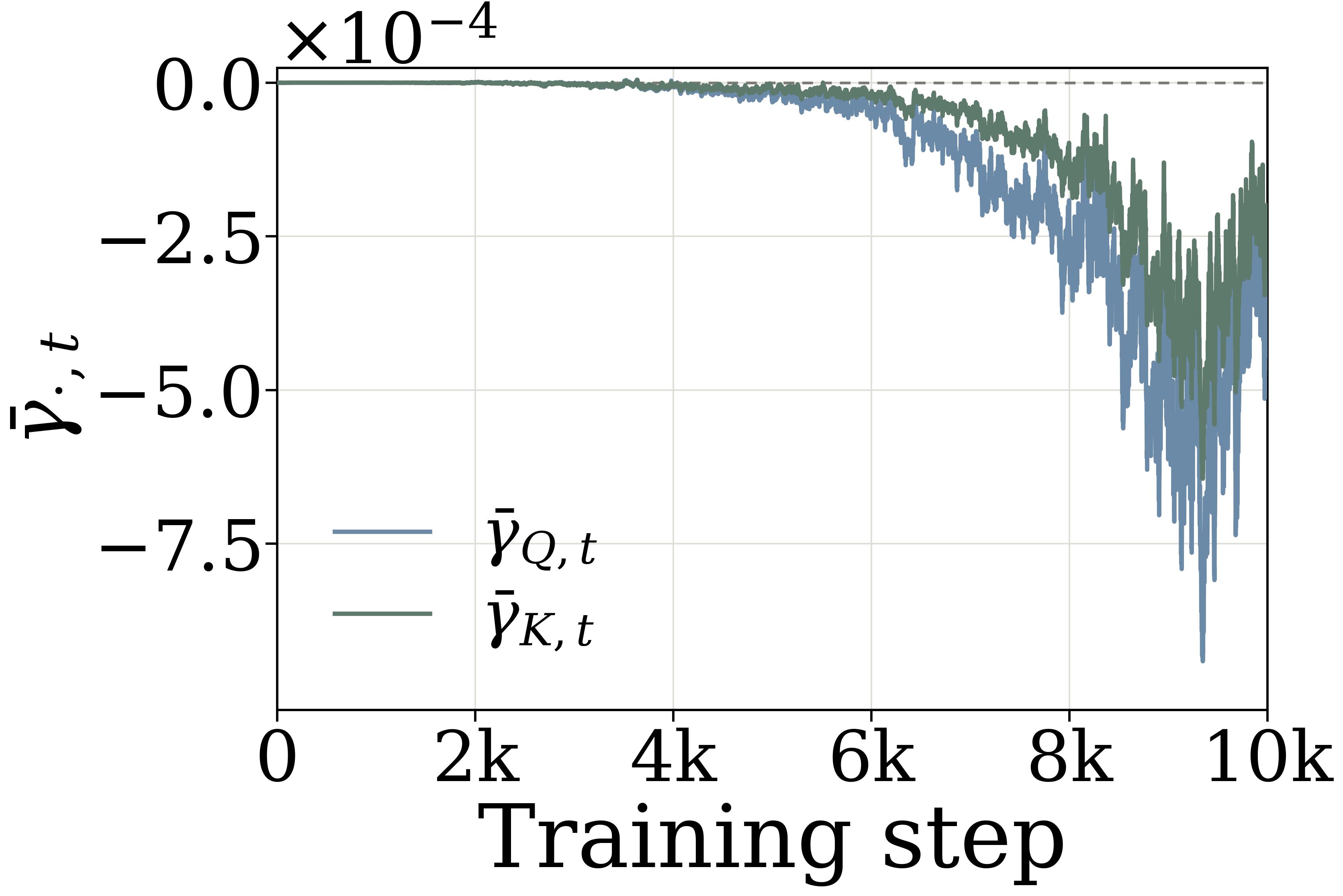}
    \label{fig:gamma-ema-sign}
}
\vspace{-1em}
\caption{
Verification of the rank-one gradient-error structure and sign consistency. (a) Token-dependent input, key, and query factors concentrate around their mean directions. (b) The leading singular vectors of $\Delta G_Q$ and $\Delta G_K$ align with these directions. (c) The gradient-error sign remains consistent throughout training.
}
\vspace{-1em}
\label{fig:rank-one-noise-validation}
\end{figure}

\paragraph{Mean directions explain the rank-one structure.}
A natural hypothesis for the near-rank-one structure of $\Delta G_Q$ and $\Delta G_K$ is that the rank-one components in Eqn.~\ref{eq:delta-gqk-output} concentrate around common ``mean'' directions. To test this hypothesis, we first define these directions. Given a token sequence $(x_1,\ldots,x_T)$, let $\mu_x=T^{-1}\sum_{i=1}^{T}x_i$ and define the normalized mean feature direction as $\overline x=\mu_x/\lVert\mu_x\rVert_2$, together with $\mu_q=W_Q\mu_x+b_Q$ and $\mu_k=W_K\mu_x+b_K$. For RoPE, let $\overline R=T^{-1}\sum_{i=1}^{T}R_i$ denote the average rotation over the sequence positions, and define
$\widehat q=\overline R^\top\mu_q/\lVert\overline R^\top\mu_q\rVert_2$
and
$\widehat k=\overline R\mu_k/\lVert\overline R\mu_k\rVert_2$.
For NoPE, this reduces to $\overline R=I_{d_h}$. The vectors $\overline x$, $\widehat q$, and $\widehat k$ therefore provide predicted mean directions for the token-dependent factors in Eqn.~\ref{eq:delta-gqk-output}. Figures~\ref{fig:rank-one-alignment} and~\ref{fig:rank-one-singular-directions} verify this concentration: the token-dependent factors exhibit high average cosine similarity with $\overline x$, $\widehat k$, and $\widehat q$, while the leading singular directions of $\Delta G_Q$ and $\Delta G_K$ align with the corresponding predicted directions. This motivates the following approximation.
\begin{align}
\Delta G_Q=\gamma_Q\widehat k\overline x^\top\!+\!R_Q,\,\Delta G_K=\gamma_K\widehat q\overline x^\top\!+\!R_K,\,
 \gamma_Q=\langle\Delta G_Q,\widehat k\overline x^\top\rangle_F,\,
 \gamma_K=\langle\Delta G_K,\widehat q\overline x^\top\rangle_F,\label{eq:gq-rank1}
\end{align}
where $R_Q$ and $R_K$ are the Frobenius-orthogonal residuals of $\Delta G_Q$ and $\Delta G_K$ with respect to their respective rank-one components.



\begin{remark}
Similar to \citet{qiu2025low} who focus on training failure, we attribute logit growth to low-rank gradient errors induced by low-precision \ac{FA}. Our analysis further characterizes the dominant rank-one directions of the gradient errors and identifies the components along $\widehat k\overline x^\top$ in $\Delta G_Q$ and $\widehat q\overline x^\top$ in $\Delta G_K$ as the primary contributors to logit growth.
\end{remark}

\begin{figure*}[t]
\centering
\subfigure[Input direction]{
    \includegraphics[width=0.31\textwidth]{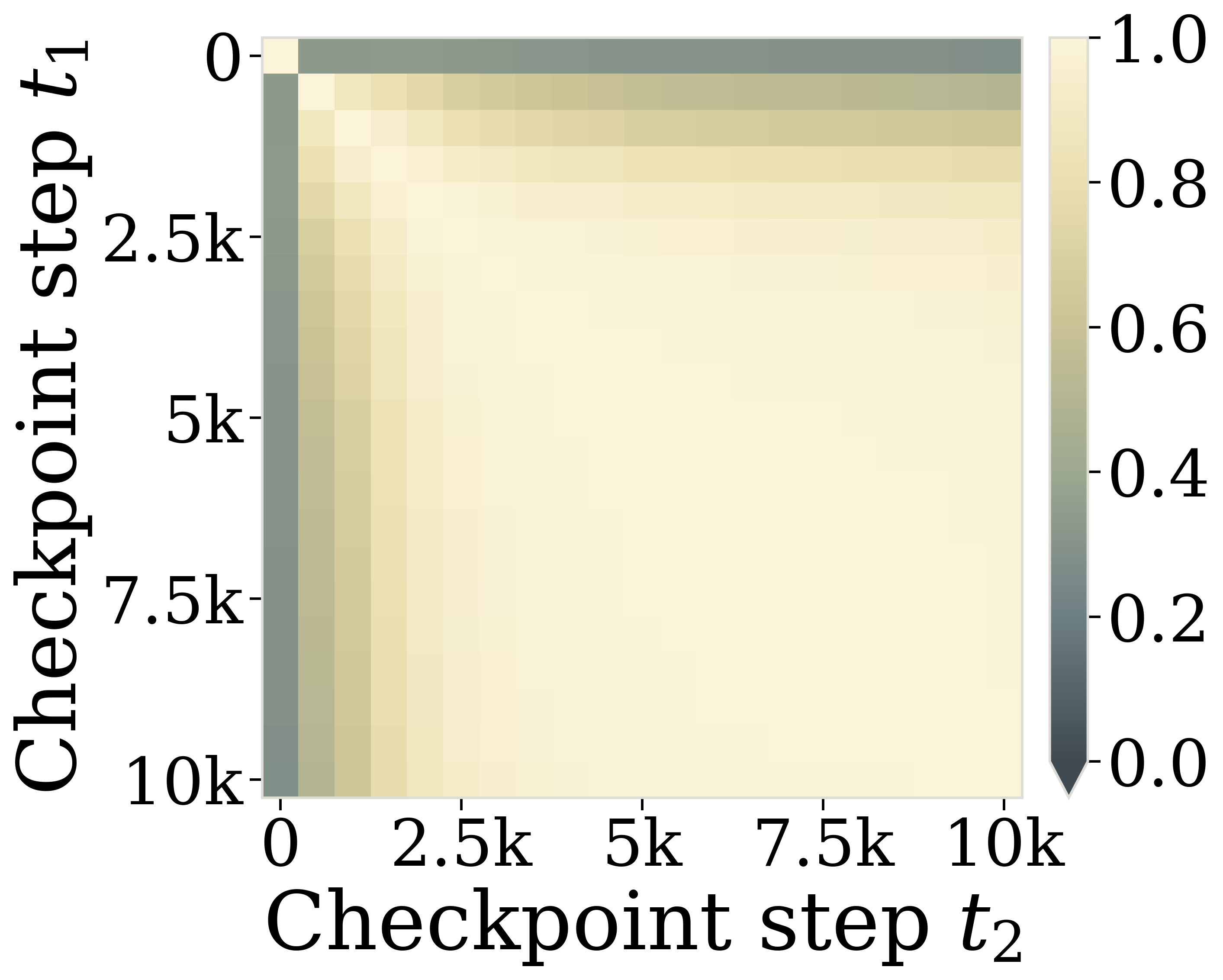}
    \label{fig:xbar-persistence}
}
\hfill
\subfigure[Key direction]{
    \includegraphics[width=0.31\textwidth]{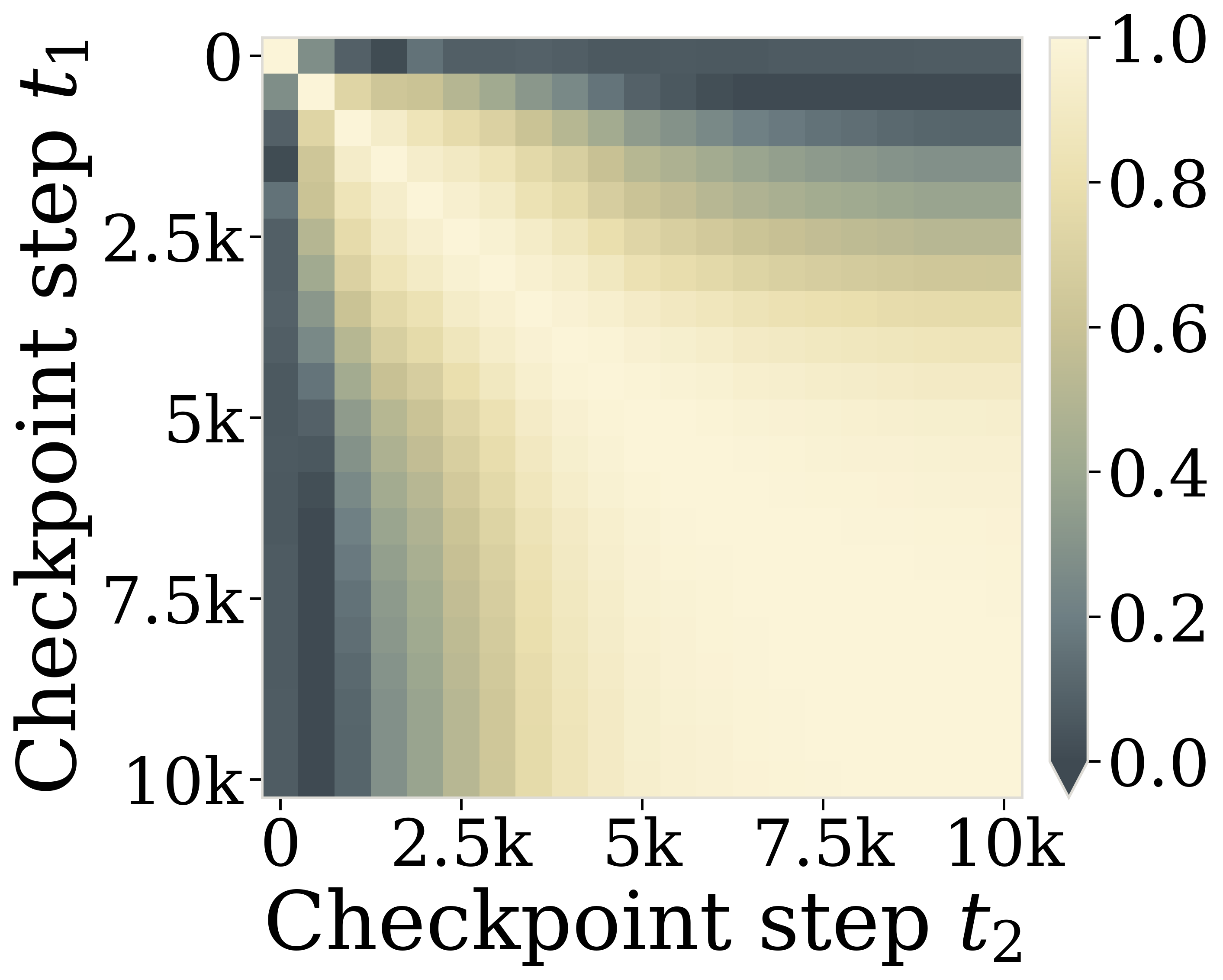}
    \label{fig:khat-persistence}
}
\hfill
\subfigure[Query direction]{
    \includegraphics[width=0.31\textwidth]{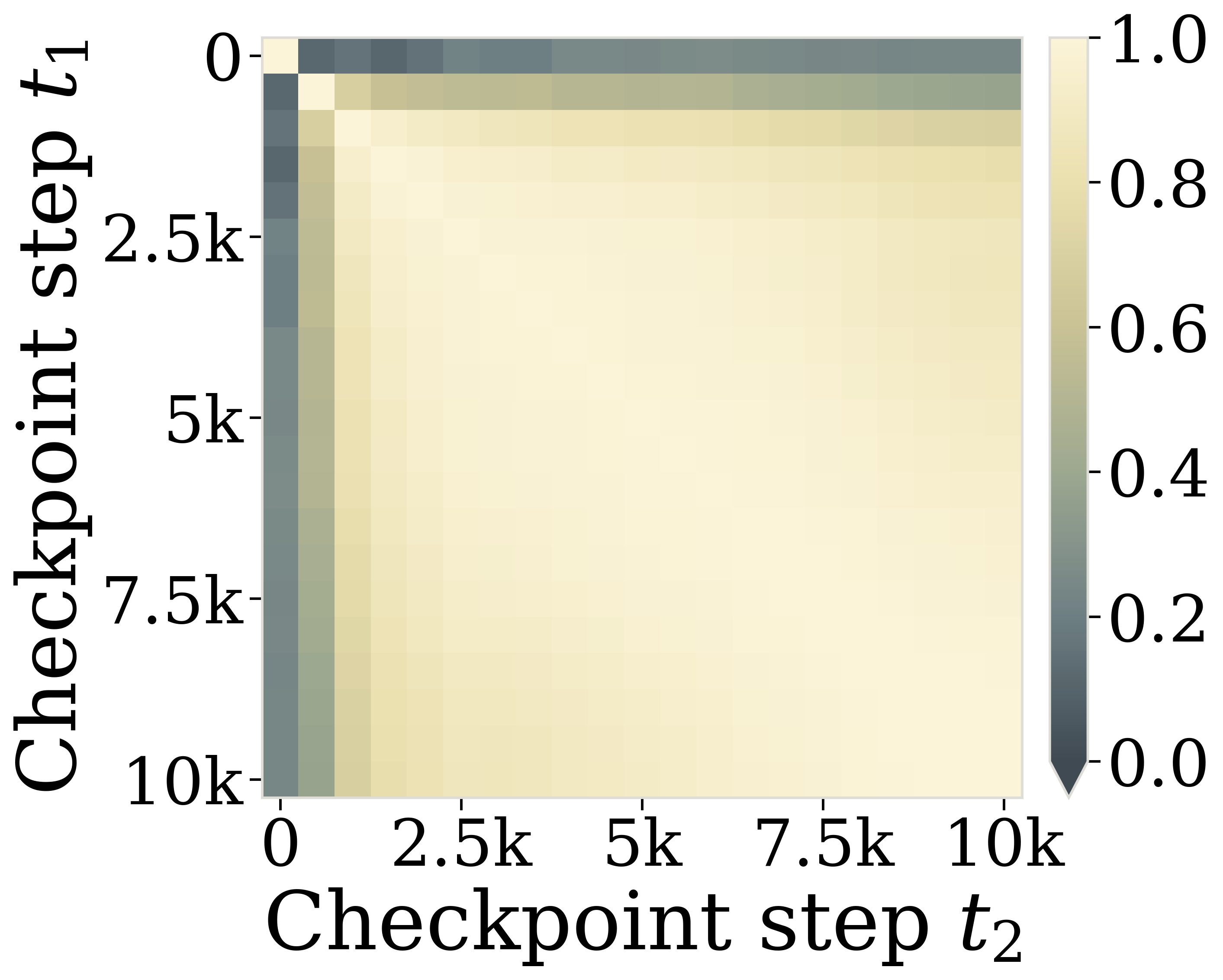}
    \label{fig:qhat-persistence}
}
\vspace{-1em}
\caption{
Pairwise cosine similarities of (a) $\overline{x}$, (b) $\widehat{k}$, and (c) $\widehat{q}$ evaluated between different training steps. Lighter cells indicate higher similarity. These directions remain stable after the initial transient.
}
\vspace{-1em}
\label{fig:common-axis-persistence}
\end{figure*}

\paragraph{Consistent push across steps.} To determine whether these errors accumulate coherently across steps, we track the signs of $\gamma_Q$ and $\gamma_K$ together with the temporal stability of $\widehat k$, $\widehat q$, and $\overline x$. At each low-precision training step, we compute a paired high-precision gradient, evaluate $\gamma_{c,t}$ from Eq.~\ref{eq:gq-rank1}, and track its momentum average $\overline\gamma_{c,t}=\beta\overline\gamma_{c,t-1}+(1-\beta)\gamma_{c,t}$ for $c\in{Q,K}$, initialized at zero using the Muon momentum coefficient $\beta$. Figure~\ref{fig:gamma-ema-sign} shows that both momentum averages remain consistently negative throughout training, while the cosine similarities in Figure~\ref{fig:common-axis-persistence} show that $\overline x$, $\widehat k$, and $\widehat q$ vary slowly after the early transient. Thus, the gradient errors repeatedly push along nearly fixed rank-one directions with consistent signs.


\begin{abox}[Structured numerical error]
    After an initial transient of a few thousand steps, the low-precision \ac{FA} errors in the query and key parameter gradients develop a persistent signed component along slowly varying rank-one directions. Momentum accumulates these errors coherently, producing a consistent push along query--key directions.
\end{abox}

\subsection{Low-Rank Gradient Errors Induce Structured High-Logit Heads}
\label{sec:data-architecture}
Since the persistent low-rank gradient errors in Section~\ref{sec:noise-model} align with the concentrated input direction $\overline x$, we expect two characteristic structures in heads with large maximum logits. First, because token
\begin{wrapfigure}{r}{0.33\columnwidth}
    \centering
    \vspace{-0.6em}
    \includegraphics[width=\linewidth]{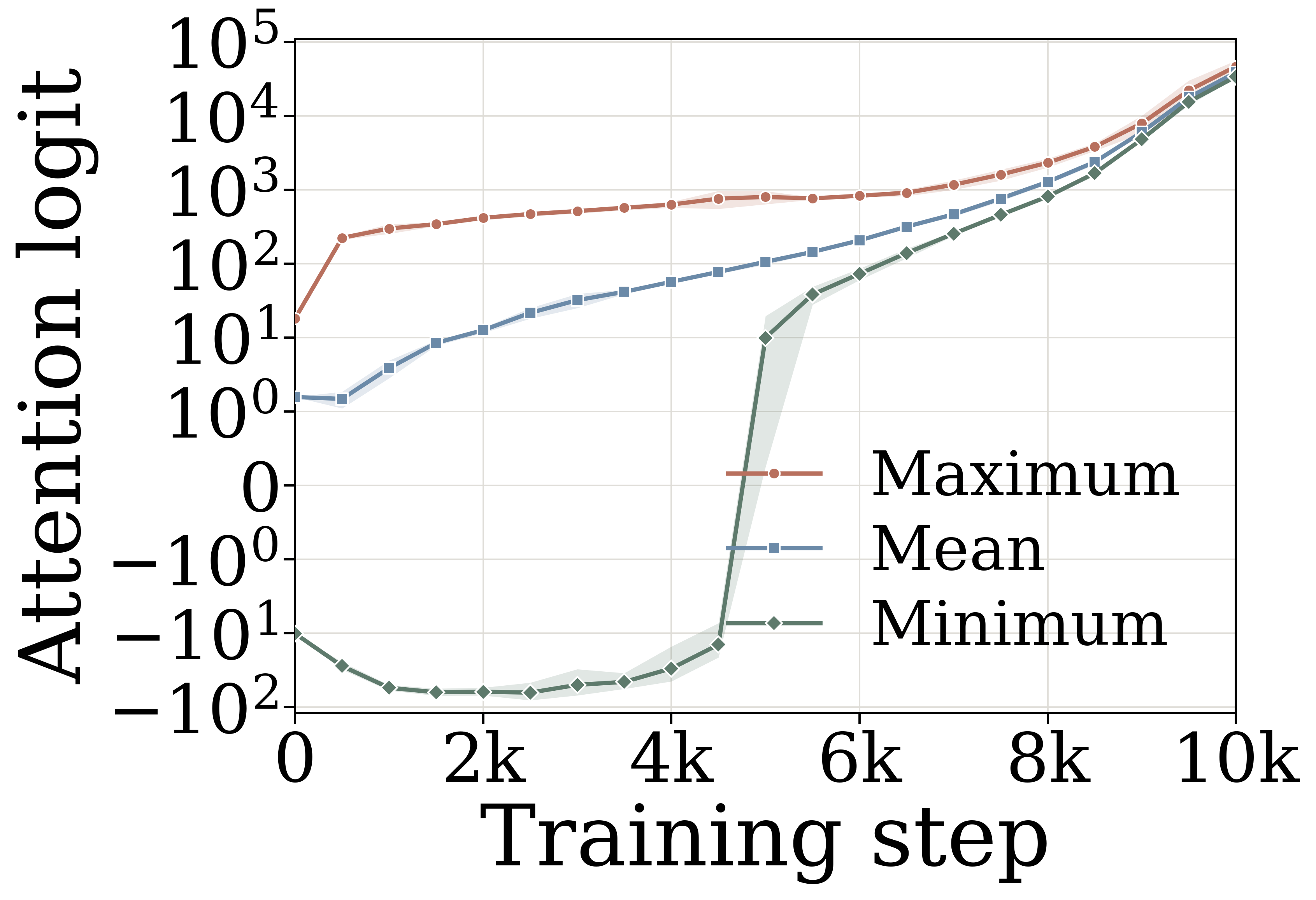}
    \vspace{-2.4em}
    \caption{\small Logit statistics of the representative largest-logit head.}
    \label{fig:head-logit-statistics}
    \vspace{-2.0em}
\end{wrapfigure}representations share a strong common component along $\overline x$, these errors should induce a common upward shift across tokens, causing the minimum, mean, and maximum logits to grow together. Second, frequent tokens that contribute strongly to $\overline x$ may exhibit more pronounced logit and attention patterns. We next test these predictions empirically.

\textbf{Common-mode logit lift.}
We test predicted common shifts by tracking the minimum, mean, and maximum attention logits of a representative high-logit head in Figure~\ref{fig:head-logit-statistics}. After the initial transient, all three statistics rise together to the same order of magnitude. Thus, the growing maximum reflects a broad upward displacement of the score matrix rather than an isolated extreme produced by a small number of query--key pairs. We refer to this shared shift as a \emph{common-mode lift}.

\begin{wrapfigure}{r}{0.33\columnwidth}
    \centering
    \vspace{-1.4em}
    \includegraphics[width=\linewidth]{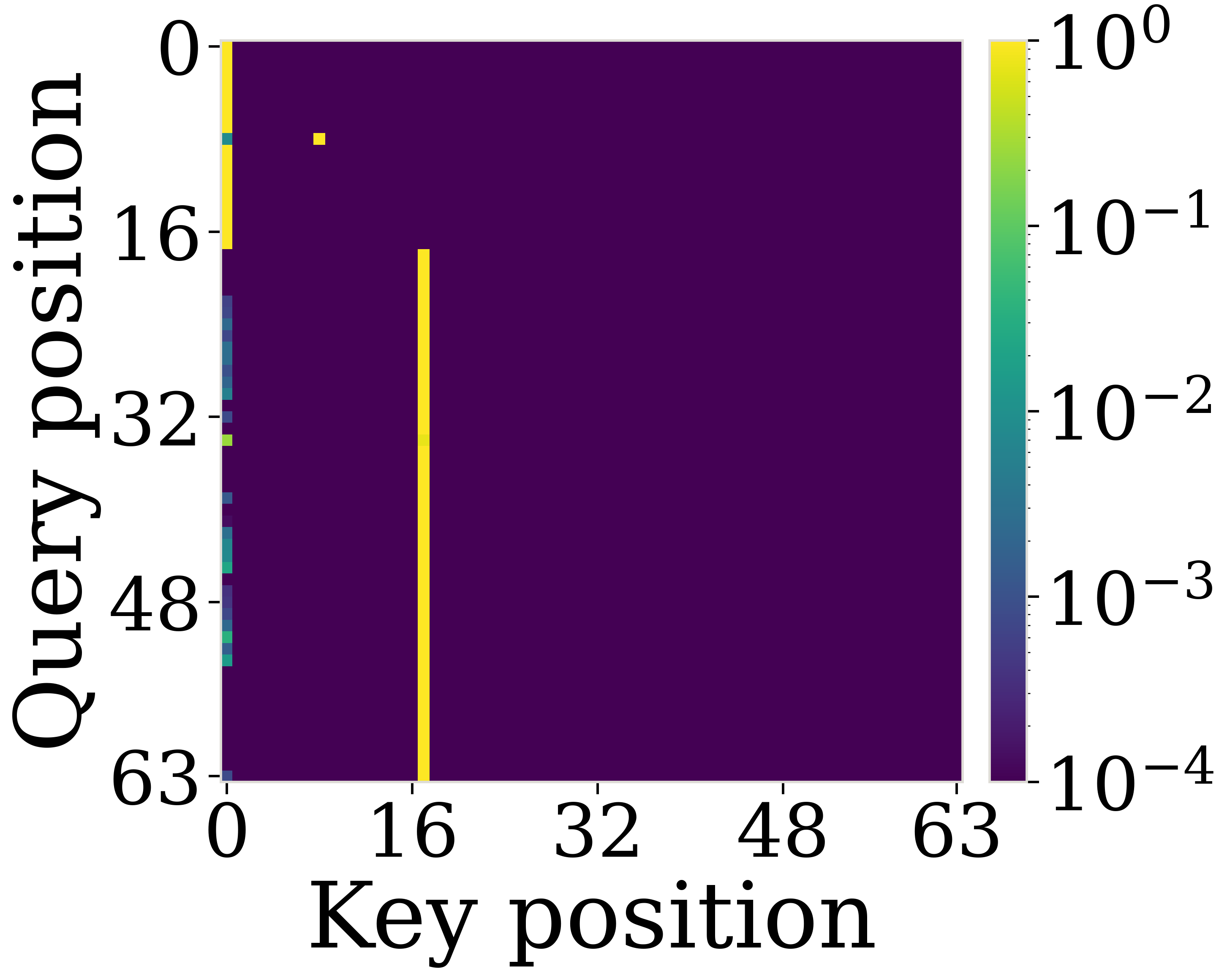}
    \vspace{-2.4em}
    \caption{\small Attention map of the representative head at step $10{,}000$.}
    \label{fig:head-attention-map}
    \vspace{-1.0em}
\end{wrapfigure}
\textbf{Column-selective attention.}
To examine the predicted token-dependent structure, we inspect the attention map of the same head and aggregate attention mass by token identity. Figure~\ref{fig:head-attention-map} shows pronounced vertical stripes, indicating that many queries attend to a small set of key tokens. In this representative RoPE head, approximately $40\%$ of the attention mass is assigned to ``\texttt{.}'', $32\%$ to ``$\backslash n$'', and $17\%$ to ``\texttt{,}'', together accounting for nearly $90\%$ of the total attention mass. Although the dominant token identities vary with context, the inspected examples consistently show attention concentrated on a few key columns, often corresponding to frequent tokens.This pattern shows substantial overlap with the corpus-level token-frequency ranking, as detailed in Appendix~\ref{app:token-frequency}.

\begin{abox}[Common lift with selective attention]
The largest-logit head exhibits a broad upward shift in its attention logits, while its normalized attention remains concentrated on a small set of key positions and tokens.
 
\end{abox}

\subsection{Does Adam Exhibit the Same Error-Accumulation Mechanism?}

\begin{figure}[t]
\centering
\subfigure[Directional alignment]{
    \includegraphics[width=0.31\linewidth]
    {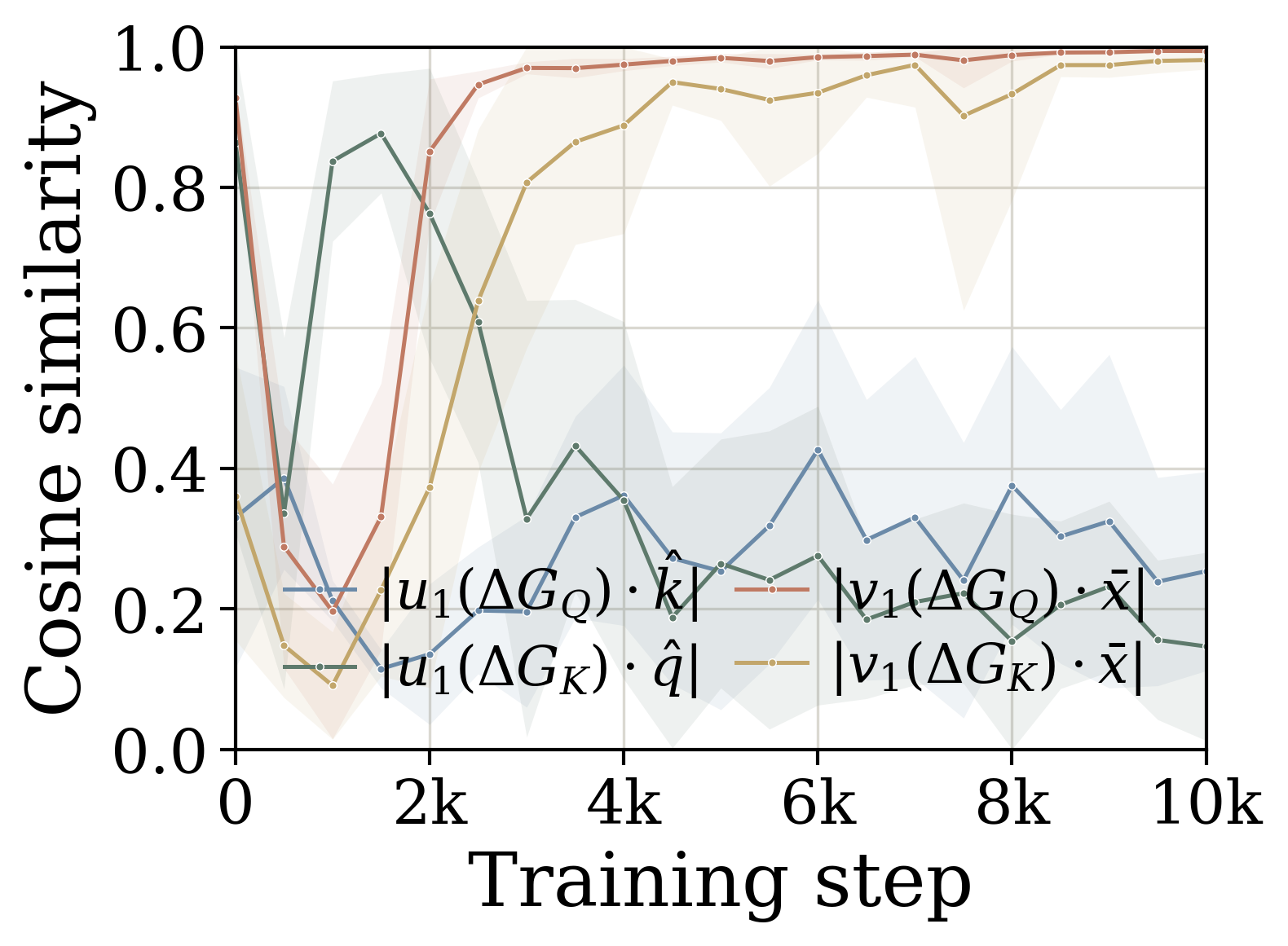}
    \label{fig:adam_direction}
}
\hfill
\subfigure[Sign consistency]{
    \includegraphics[width=0.31\linewidth]
    {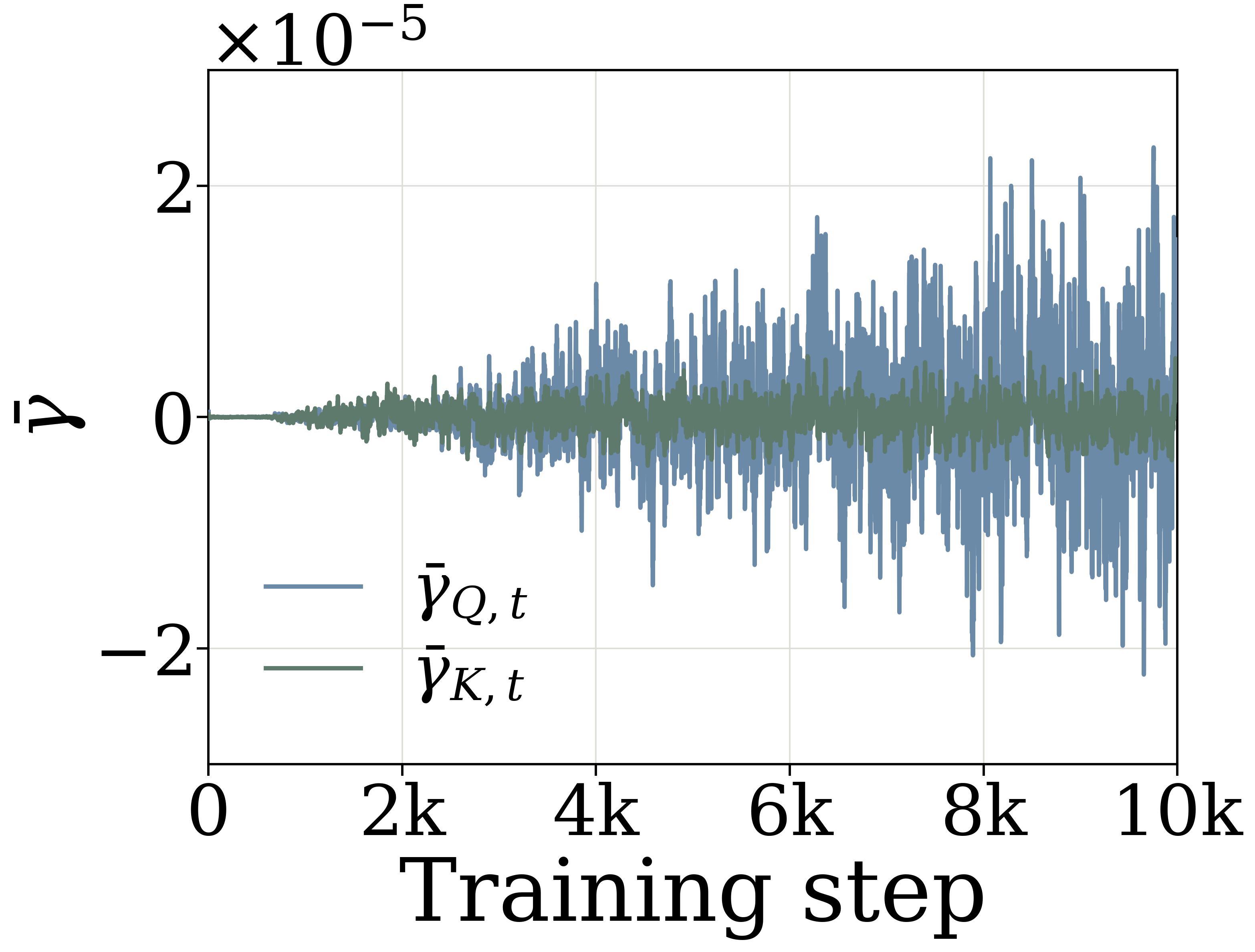}
    \label{fig:adam_sign}
}
\hfill
\subfigure[Maximum logit]{
    \includegraphics[width=0.31\linewidth]
    {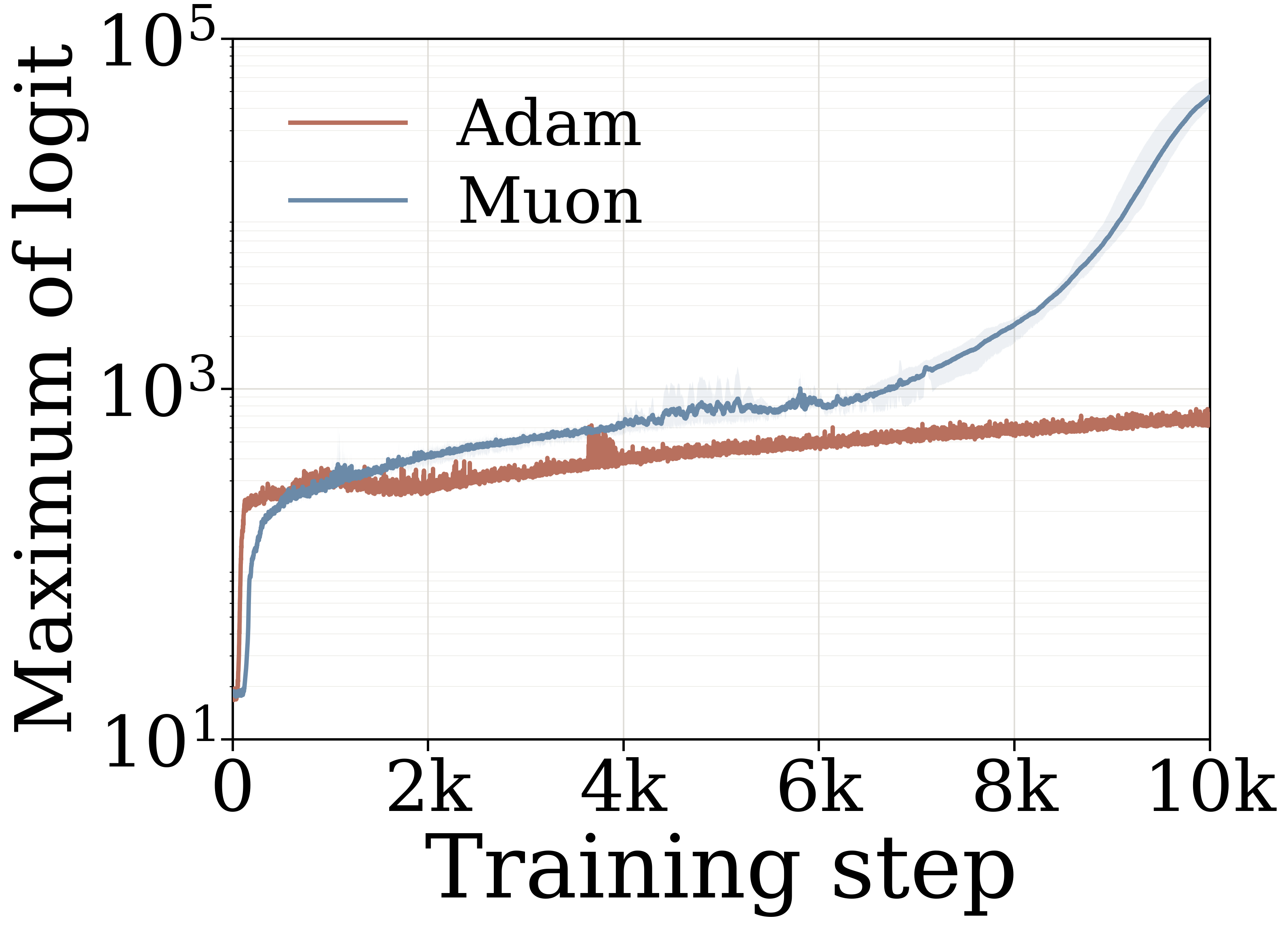}
    \label{fig:adam_logit}
}
\caption{Directional alignment, sign consistency, and logit growth under FA16--Adam. (a) The leading left singular vectors exhibit weak alignment with their mean directions. (b) The gradient-errors show no persistent signed bias. (c) The pronounced late-stage excess in maximum attention logits observed under FA16--Muon is absent.
}
\label{fig:adam-comparison}
\end{figure}

To examine whether Adam exhibits the same structured gradient-error accumulation as Muon, we repeat the diagnostics under FA16--Adam. As under FA16--Muon, the gradient discrepancies exhibit low-rank structure and token features show substantial common-mode alignment (Appendix~\ref{app:adam-geometry}). However, the two optimizers differ in directional alignment and sign consistency. As shown in Figure~\ref{fig:adam_direction}, the leading right singular vectors of both discrepancies align strongly with $\bar{x}$, whereas their leading left singular vectors align only weakly with $\hat{k}$ and $\hat{q}$, respectively. Moreover, Figure~\ref{fig:adam_sign} shows that the momentum-averaged projected errors $\bar{\gamma}_{Q,t}$ and $\bar{\gamma}_{K,t}$ fluctuate around zero and repeatedly change sign, exhibiting no persistent signed bias. Thus, although some low-rank structures emerge under Adam, the directional-alignment and sign-consistency conditions observed under FA16--Muon do not hold jointly, providing no evidence for the same coherent query--key error-accumulation mechanism. Consistent with these observations, Figure~\ref{fig:adam_logit} shows only moderate maximum attention-logit growth under Adam, without the distinct two-stage behavior observed under FA16--Muon in Figure~\ref{fig:rope-logit}, where an initial shared growth regime is followed by pronounced late-stage excess growth.

\section{Theoretical Analyses of Maximum Logit Growth}
\label{sec:theory}
The previous section empirically links excess attention-logit growth to persistent structured gradient errors induced by low-precision \ac{FA}. In this section, we prove in a representative model that these errors \emph{cause} the excess logit growth observed in the second growth stage of Section~\ref{sec:intrinsic-interaction}.

We study a representative retrieval task in which the model retrieves information from context tokens paired with the query token. Specifically, let $\mathcal C=\{c_1,\ldots,c_M\}$ and $\mathcal Z=\{z_1,\ldots,z_M\}$ denote paired context-token and query-token embeddings, where $c_m,z_m\in\mathbb{R}^d$ for $m\in[M]$. A prompt $(x_1,\ldots,x_T,x_{T+1})$ of length $T+1$ is sampled as follows. First, the query token $x_{T+1}$ is sampled uniformly from $\mathcal Z$. Let $m$ denote its index, so that $x_{T+1}=z_m$. The $T$ context tokens $x_1,\ldots,x_T$ are then sampled i.i.d. uniformly from $\mathcal C$, conditioned on the event that at least one of them equals $c_m$. The target output is $W c_m$, where $W \in\mathbb{R}^{d_h\times d}$ extracts the relevant information from the paired context embedding. Thus, given a prompt $(x_1,\ldots,x_T,x_{T+1})$ with query $x_{T+1}=z_m$, the model is trained to retrieve the corresponding context token $c_m$ and output $Wc_m$.

For ease of analysis and to highlight the main tension, we consider a NoPE attention with trainable $W_Q, W_K\in\mathbb{R}^{d_h\times d}$ and a fixed language-model head $F\in\mathbb{R}^{d_h\times M}$. Given the prompt $(x_1,\ldots,x_T,x_{T+1})$, the attention first computes $L_j=L_{T+1,j}=(W_Qx_{T+1})^\top(W_K x_j)$ and then the attention weights $P_j=\exp(\tau L_j)/\sum_{l=1}^{T}\exp(\tau L_l)$, where $\tau=d_h^{-1/2}$. Finally, the attention output is $o=\sum_{j=1}^{T}P_j W_V x_j$, where $W_V\in\mathbb{R}^{d_h\times d}$ is fixed to $W$ for simplification. Define $f_m=Wc_m$ for $m\in[M]$. Since the attention is targeted to output $Wc_m,$ given $x_{T+1}=z_m$, the language model head is fixed as $F=[f_1,\cdots,f_M]$, and the cross entropy loss is $\mathcal L(W_Q,W_K)=\mathbb E[\mathbb E[-\log (\exp(\lambda f_m^\top o)/\sum_{l=1}^{M}\exp(\lambda f_l^\top o))| x_{T+1}=z_m]],$ where the expectation is over the prompt distribution of $x_1,\cdots,x_{T+1}$, and $\lambda>0$ is the reverse temperature. 

To study the precision-dependent dynamics of maximum logits and loss, we optimize $W_Q^{\mathfrak b}$ and $W_K^{\mathfrak b}$ under two precision regimes indexed by $\mathfrak b\in\{\mathrm{hi},\mathrm{lo}\}$, using corresponding high- and low-precision gradient oracles. At step $n$, the oracle for $W_{Q,n}^{\mathfrak b}$ returns
$G_{Q,n}^{\mathfrak b}=\nabla_{W_Q}\mathcal L_n^{\mathfrak b}-\mathbf1\{\mathfrak b=\mathrm{lo}\}\cdot\Gamma E_{Q,n}$,
where $\nabla_{W_Q}\mathcal L_n^{\mathfrak b}\in\mathbb{R}^{d_h\times d}$ is the exact gradient evaluated at $(W_{Q,n}^{\mathfrak b},W_{K,n}^{\mathfrak b})$, $\Gamma>0$ controls the scale of the low-precision error, and $E_{Q,n}\in\mathbb{R}^{d_h\times d}$ denotes its direction. We consider Muon with fixed learning rate $\eta>0$, zero momentum, and zero weight decay, updating
$W_{Q,n+1}^{\mathfrak b}=W_{Q,n}^{\mathfrak b}-\eta\operatorname{NS5}(G_{Q,n}^{\mathfrak b})$,
where $\operatorname{NS5}$ is defined in Section~\ref{sec:preliminaries}. The update for $W_K$ is defined analogously. The parameters are initialized as $W_{Q,0}^{\mathfrak b}$ and $W_{K,0}^{\mathfrak b}$.

We next impose several assumptions to capture the practical dynamics observed in Section~\ref{sec:intrinsic-interaction}, with their consistency with empirical observations verified in Appendix~\ref{app:check_assumptions}.

\begin{assumption}[Concentrated token embeddings]\label{ass:concen}
Token embeddings are concentrated around a shared direction $\overline x$:
$c_m=\sigma_{\mathrm{com}}\overline x+\sigma_{\mathrm{type}}e_{c,m}$ and
$z_m=\sigma_{\mathrm{com}}\overline x+\sigma_{\mathrm{type}}e_{z,m}$,
where $\overline x$ is a unit vector and $\sigma_{\mathrm{com}},\sigma_{\mathrm{type}}>0$. The type-specific features satisfy $\overline x^\top e_{c,m}=0$ and $e_{c,m}^\top e_{c,m'}=\mathbf1\{m=m'\}-1/M$, with $e_{z,m}$ satisfying the same conditions. Accordingly, we assume $W\overline x=0$ and $f_m^\top f_{m'}=\mathbf1\{m=m'\}-1/M$ for $f_m=Wc_m$.

\end{assumption}
This assumption captures the concentration of token embeddings observed in Section~\ref{sec:noise-model}. Specifically, embeddings of different tokens share a common component, while their type-specific components are nearly orthogonal; the extracted information lies outside the shared component. The correction term $1/M$ is introduced for analytical convenience, and our results readily extend to the setting with exactly orthogonal type-specific components.

\begin{assumption}[Task-aligned initialization]
\label{ass:theory-initialization}
Let $\Phi_Q,\Phi_K\in\mathbb R^{d_h\times d}$ be any matrices specifying the initial query--key geometry: $\Phi_Q^\top\Phi_Q=\sum_{m=1}^M e_{z,m}e_{z,m}^\top$, $\Phi_K^\top\Phi_K=\sum_{m=1}^M e_{c,m}e_{c,m}^\top$, and $\Phi_Qe_{z,m}=\Phi_Ke_{c,m}$ for all $m\in[M]$.
We assume that parameters are initialized as $W_{Q,0}^{\mathfrak b}=u_0\Phi_Q$ and $W_{K,0}^{\mathfrak b}=u_0\Phi_K$, where $u_0>0$ denotes the initialization scale.
\end{assumption}
The first two conditions correspond to an initialization that is isometric on the query- and context-type feature subspaces, since the two sums are the corresponding orthogonal projectors under Assumption~\ref{ass:concen} (Lemma~\ref{lem:geometry}). The condition $\Phi_Qe_{z,m}=\Phi_Ke_{c,m}$ further encodes the correspondence between matched query and context tokens. This structure is motivated by the approximately projector-like query and key initialization observed in experiments and, together with the other assumptions, confines the parameter dynamics to a low-dimensional subspace, simplifying the analysis.

\begin{assumption}[Persistent rank-one error]
\label{ass:theory-rank-one-error}
The numerical errors are rank one:
$E_{Q,n}=\widehat k\overline x^\top$ and
$E_{K,n}=\widehat q\overline x^\top$
for all $n\geq0$, where $\widehat k,\widehat q\in\mathbb R^{d_h}$ are unit error vectors. We further assume $\widehat k$ and $\widehat q$ are aligned, i.e., $\chi=\widehat k^\top\widehat q>0$, and are orthogonal to the column spaces of $\Phi_Q$ and $\Phi_K$ respectively.
\end{assumption}
This assumption idealizes the approximately rank-one, slowly varying gradient errors observed in Section~\ref{sec:noise-model} as coherent errors along fixed directions, capturing their accumulation during training. The condition $\chi>0$ ensures that the query and key error directions contribute positively to logit growth. The orthogonality to $\Phi_Q$ and $\Phi_K$ is motivated by the weak coupling between excess logit growth and task performance observed in Section~\ref{sec:intrinsic-interaction}, together with the verification in Appendix~\ref{app:check_assumptions}.



Before stating the results, we define several quantities. To characterize the loss dynamics, let $\mathcal L_n^{\mathfrak b}$ denote the loss at step $n$ under the $\mathfrak b$-precision oracle, and define the optimal loss value as
$\mathcal L^\star=\inf_{W_Q,W_K\in\mathbb{R}^{d_h\times d}}\mathcal L(W_Q,W_K)$. For the logit comparison, let $\operatorname{Logit}_{\max,n}^{\mathfrak b}$ denote the maximum attention logit at step $n$ under precision $\mathfrak b\in\{\mathrm{hi},\mathrm{lo}\}$, and set $\Delta_n=\operatorname{Logit}_{\max,n}^{\mathrm{lo}}-\operatorname{Logit}_{\max,n}^{\mathrm{hi}}$. We further define $\mathcal G_0=\Vert\nabla_{W_Q}\mathcal L_0^{\mathrm{hi}}\Vert_F$, $\kappa_{\mathrm{com}}=\sigma_{\mathrm{com}}^2\chi$, and $\kappa_\Gamma=\psi_5(\Gamma/(\Gamma+\varepsilon_{\mathrm{NS}}))$, where $\psi_5=\psi^{\circ5}$ for $\psi(t)=\omega_0t+\omega_1t^3+\omega_2t^5$ with $(\omega_0,\omega_1,\omega_2)=(3.4445,-4.7750,2.0315)$.

\begin{figure}[h]
\centering
\includegraphics[width=0.42\linewidth]{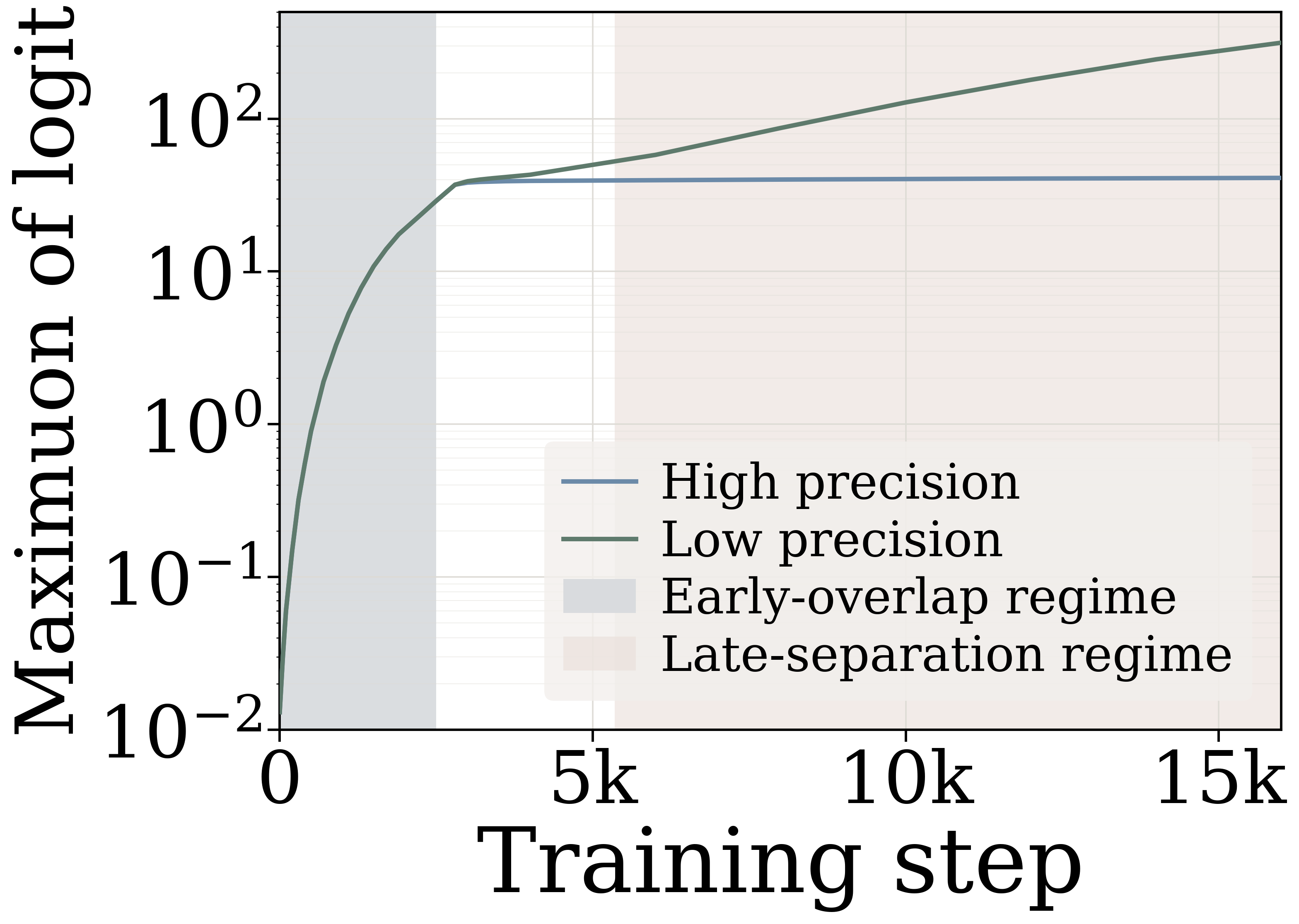}
\caption{Maximum attention logit in the retrieval model.}
\label{fig:toy-overlap}
\end{figure}

\begin{theorem}
\label{thm:precision-regimes}\label{thm:task-learning}\label{thm:logit-overlap}\label{thm:quadratic-separation}\label{thm:precision-dependent-growth}
Under Assumptions~\ref{ass:concen}, \ref{ass:theory-initialization}, and \ref{ass:theory-rank-one-error}, the following statements hold.
\vspace{-0.5em}
\begin{enumerate}[label=(\roman*),leftmargin=1.8em,itemsep=3pt,parsep=0pt]
\item \textbf{Convergence to $\mathcal L^*$.}
At both precisions, the population loss $\mathcal L_n^{\mathfrak b}$ decreases to $\mathcal L^*$ as $n\rightarrow\infty$.
\item \textbf{Early logit overlap.} For any task-gradient level $\mathcal G_{\mathrm E}\in(0,\mathcal G_0)$, there exist $\eta_{\mathrm E},C_{\mathrm E}>0$ such that for every $0<\eta\leq\eta_{\mathrm E},\Gamma>0$, and its corresponding step threshold $N_{\mathrm E}=N_{\mathrm E}(\mathcal G_{\mathrm E},\eta)\geq1$, we have that $|\Delta_{n+1}-\Delta_n|\leq C_{\mathrm E}\Gamma^2\eta$ for $0\leq n<N_{\mathrm E}$, and $|\Delta_n|\leq C_{\mathrm E}\Gamma^2\eta n$ for $0\leq n\leq N_{\mathrm E}$. Moreover, $|\Delta_n|/\operatorname{Logit}_{\max,n}^{\mathrm{hi}}\leq C_{\mathrm E}\Gamma^2\eta n/(u_0+\eta n)^2$ for $0\leq n\leq N_{\mathrm E}$.
\item \textbf{Late logit separation.} As $n\to\infty$, $\operatorname{Logit}_{\max,n}^{\mathrm{hi}}=O(\log n)$, $\Delta_n=\kappa_{\mathrm{com}} \kappa_\Gamma^2(\eta n)^2+o((\eta n)^2)$, and $\Delta_{n+1}-\Delta_n=2\kappa_{\mathrm{com}} \kappa_\Gamma^2\eta^2n+o(\eta^2n)$. In particular, $\Delta_n=\Theta(n^2)$ and $\Delta_{n+1}-\Delta_n=\Theta(n)$.
\end{enumerate}
\end{theorem}
The proof is given in Appendix~\ref{app:proof-early}, which also provides the explicit definition of $N_{\mathrm E}$. For the loss, both precision regimes converge to the optimal loss $\mathcal L^\star$, consistent with the comparable validation losses of \textsc{FA-16} and \textsc{FA-32} in Figure~\ref{fig:rope-valloss}. For the maximum logit, the relative discrepancy remains small in the early stage: $|\Delta_n|/\operatorname{Logit}_{\max,n}^{\mathrm{hi}}$ grows at most linearly with $n$. In contrast, in the late stage, this relative discrepancy can grow as $\Omega(n^2/\log n)$, substantially faster than in the early stage. This theoretical separation matches the two-stage behavior observed in Section~\ref{subsec:intrinsic-interaction-growth}. As shown in Figure~\ref{fig:toy-overlap}, numerical simulations of our retrieval model reproduce both the early overlap and late-stage excess growth of the maximum attention logits observed in real training, as indicated by the shaded regions. These results show that the low-rank gradient errors identified in Section~\ref{sec:noise-model} can drive the observed maximum-logit dynamics. Additional experimental results for our representative model are provided in Appendix~\ref{app:toy-experiment}.

\section{Mitigating the Precision-Dependent Logit Growth}
\label{sec:fixes}

The previous sections identify low-precision numerical errors as a major source of excess logit growth. We now investigate whether selectively increasing precision can mitigate this growth.

\paragraph{Methods and baselines.}
Numerical errors from different intermediate quantities contribute unequally to logit growth. The ablations in Appendix~\ref{app:output-path-ablation} identify low-precision storage of the attention output $O$ as the dominant contributor, with the precision of $P$ having a smaller additional effect. This suggests a direct mitigation strategy: selectively increasing precision along these error-producing paths within the \ac{FA} kernel. For the attention output, \texttt{O32} retains an \ac{fp32} copy of $O$, while \texttt{O16} retains an \ac{fp16} copy as a lower-cost alternative that reduces rounding error relative to \ac{bf16} when values remain within the \ac{fp16} representable range. For the attention probabilities, \texttt{P32} retains $P$ in \ac{fp32} for the $PV$ multiplication and can be combined with either output-storage modification. We compare these methods with QK-Norm~\citep{dehghani2023scaling}, which normalizes queries and keys before scoring, and QK-Clip~\citep{team2025kimi}, which rescales the query--key projection weights when a head's maximum score exceeds a prescribed threshold. We also tested the low-precision stabilization method of \citet{qiu2025low}, which modifies the internal \ac{FA} computation; however, it frequently encountered numerical issues in our setting and is therefore excluded from the main comparison. Experimental details are provided in Appendix~\ref{app:experimental-details}.
\begin{table*}[t]
\centering

\begin{minipage}[t]{0.48\textwidth}
\centering
\small
\captionof{table}{Mitigation results under NoPE at step $10{,}000$. Mean $\pm$ std over five seeds.}
\label{tab:fix-nope}

\begin{tabular*}{\linewidth}{@{\extracolsep{\fill}}lrr@{}}
\toprule
Setting & $\operatorname{Logit}_{\max}\,(\downarrow)$ & $\text{Val. loss}\,(\downarrow)$ \\
\midrule
Vanilla \textsc{FA-16}
    & $156672\pm2896$ & $3.3915\pm0.0012$ \\
\midrule
\texttt{O32} \textsuperscript{a}
    & $3648\pm950$ & $3.3681\pm0.0004$ \\
\texttt{O16}
    & $3776\pm1267$ & $3.3682\pm0.0006$ \\
\texttt{O32}+\texttt{P32}
    & $1284\pm6$ & $3.3667\pm0.0004$ \\
\texttt{O16}+\texttt{P32}
    & $1296\pm10$ & $3.3676\pm0.0009$ \\
\midrule
QK-Clip
    & $4024\pm11$ & $3.3683\pm0.0018$ \\
QK-Norm
    & $64\pm0$ & $3.3825\pm0.0010$ \\
\bottomrule
\end{tabular*}
\end{minipage}
\hfill
\begin{minipage}[t]{0.48\textwidth}
\centering
\small
\captionof{table}{Mitigation results under RoPE at step $10{,}000$. Mean $\pm$ std over five seeds.}
\label{tab:fix-rope}

\begin{tabular*}{\linewidth}{@{\extracolsep{\fill}}lrr@{}}
\toprule
Setting & $\operatorname{Logit}_{\max}\,(\downarrow)$ & $\text{Val. loss}\,(\downarrow)$ \\
\midrule
Vanilla \textsc{FA-16}
    & $46720\pm9382$ & $3.3150\pm0.0017$ \\
\midrule
\texttt{O32}
    & $1416\pm158$ & $3.3146\pm0.0042$ \\
\texttt{O16}
    & $1099\pm107$ & $3.3145\pm0.0024$ \\
\texttt{O32}+\texttt{P32}
    & $996\pm40$ & $3.3120\pm0.0003$ \\
\texttt{O16}+\texttt{P32}
    & $1330\pm153$ & $3.3146\pm0.0016$ \\
\midrule
QK-Clip
    & $802\pm3$ & $3.3155\pm0.0024$ \\
QK-Norm
    & $62\pm0$ & $3.3251\pm0.0244$ \\
\bottomrule
\end{tabular*}
\end{minipage}

\par\vspace{2pt}
\begin{minipage}{\textwidth}
\footnotesize
\raggedright
{\textsuperscript{a} Similarly, Kimi K3~\cite{team2026kimi} retains the attention output in FP32.}
\end{minipage}

\end{table*}


\paragraph{Training performance and logit magnitude comparison.}
We evaluate these methods on $124$M and $1$B models under RoPE and NoPE. Tables~\ref{tab:fix-nope} and~\ref{tab:fix-rope} report the $124$M results, where all methods substantially suppress excess logit growth. Across both positional encodings, QK-Norm achieves the smallest maximum logit but the highest validation loss. Under NoPE, \texttt{O16} and \texttt{O32} reduce $\operatorname{Logit}_{\max}$ from about $1.6\times10^5$ to below $4\times10^3$, below QK-Clip while achieving comparable validation loss; adding \texttt{P32} further reduces it to approximately $1.3\times10^3$ and improves validation loss. Under RoPE, \texttt{O16} and \texttt{O32} reduce $\operatorname{Logit}_{\max}$ by more than an order of magnitude, with lower validation losses than QK-Clip despite larger maximum logits. Notably, \texttt{O32}+\texttt{P32} consistently improves upon \texttt{O32} on both metrics under both positional encodings. Overall, these methods provide a distinct trade-off between validation performance and logit magnitude. Results for the $1$B model in Appendix~\ref{app:1Bmodel} show consistent trends.

\paragraph{Computation and memory cost.}
To quantify the cost of the proposed methods, we benchmark them on an A40 with batch size $1{,}024$, sequence length $1{,}024$, and attention with $16$ heads, dimension $64$. Table~\ref{tab:fix-cost} reports runtime and peak-memory overhead relative to Vanilla \ac{FA}. Among these methods, \texttt{O16} is the lowest-cost variant, adding only $0.6\%$ total kernel time and $5.9\%$ peak memory while suppressing most excess growth. \texttt{O32} incurs modest overheads of $3.4\%$ in runtime and $11.7\%$ in peak memory. Adding \texttt{P32} further increases the forward cost, but keeps total runtime overhead below $8\%$ for both combinations. Overall, these results reveal an additional cost--effectiveness trade-off: higher precision along the numerical-error path yields lower maximum logits and improved validation loss at the cost of increased computation. In particular, \texttt{O16} provides a low-cost operating point, while \texttt{O32}$+$\texttt{P32} offer higher-precision alternatives at progressively greater cost.

\begin{table}[htbp]
\centering
\small
\caption{Runtime and peak-memory increases relative to Vanilla \ac{FA}. Mean $\pm$ std over five runs.}
\label{tab:fix-cost}
\begin{tabular}{@{}lrrrr@{}}
\toprule
Variant & Forward time & Backward time & Total time & Peak memory \\
\midrule
\texttt{O32}
& $+5.8{\pm}0.2\%$
& $+2.7{\pm}0.2\%$
& $+3.4{\pm}0.1\%$
& $+11.7{\pm}0.0\%$ \\
\texttt{O16}
& $+1.8{\pm}0.2\%$
& $+0.2{\pm}0.2\%$
& $+0.6{\pm}0.1\%$
& $+5.9{\pm}0.0\%$ \\
\texttt{O32}+\texttt{P32}
& $+23.8{\pm}0.1\%$
& $+2.6{\pm}0.2\%$
& $+7.6{\pm}0.2\%$
& $+11.7{\pm}0.0\%$ \\
\texttt{O16}+\texttt{P32}
& $+21.9{\pm}0.2\%$
& $+0.1{\pm}0.2\%$
& $+5.3{\pm}0.1\%$
& $+5.9{\pm}0.0\%$ \\
\bottomrule
\end{tabular}
\end{table}

\section{Conclusion}
\label{sec:conclusion}

Our work identifies numerical errors in low-precision \ac{FA} as the primary source of excess late-stage attention-logit growth in Muon training. These errors are approximately rank one, with stable directions and consistent signs, causing them to accumulate coherently and produce structured high-logit heads. In a representative retrieval task, we prove that persistent rank-one errors lead to early logit overlap followed by late separation, providing theoretical support for the observed dynamics. Finally, we identify a new trade-off among validation performance, logit magnitude, and computational and memory costs: higher-precision storage of the attention output substantially suppresses excess growth, while retaining attention probabilities at higher precision in the forward pass provides further mitigation with additional compute and memory overhead. One limitation of our work is that our experiments focus on \acp{llm}; whether these interventions are also effective in multimodal models remains to be explored.

\section*{Acknowledgements and Disclosure}
Shihua Zhang acknowledges support from the CAS Project for Young Scientists in Basic Research (No.~YSBR-034 to S.Z.), the Strategic Priority Research Program of the Chinese Academy of Sciences (No.~XDB0680101 to S.Z.), and the Robotic AI-Scientist Platform of the Chinese Academy of Sciences. Shenggui Li acknowledges support from the A*STAR ACIS Scholarship. We thank Cunxiao Du for insightful discussions.

\bibliographystyle{ims}
\bibliography{citation}

\appendix
\section{Related Work}
\label{sec:related-work}
\textbf{Low-precision training} has become a standard route to scaling neural-network training. Early mixed-precision methods use \ac{fp16} \citep{micikevicius2017mixed,jia2018highly} or \ac{bf16} \citep{kalamkar2019study} for much of the forward and backward computation while retaining selected computations or states in \ac{fp32}. Building on this mixed-precision framework, more recent work extends training to \ac{fp8} formats \citep{micikevicius2022fp8}. For attention computation in Transformers, low-precision arithmetic is commonly paired with memory-efficient kernels. FlashAttention \citep{dao2022flashattention} and FlashAttention-2 \citep{dao2024flashattention} reduce memory traffic through IO-aware tiling and online softmax, and FlashAttention-3 \citep{shah2024flashattention} further develops \ac{fp8} attention kernels with explicit mechanisms for reducing numerical error.

Beyond computational efficiency, recent studies have begun to examine the numerical consequences of low-precision training and memory-efficient attention kernels. Long-horizon language-model experiments show that \ac{fp8} training can exhibit instabilities over extended training \citep{fishman2025scaling}. In a different setting, \citet{hanqing2026grokking} show that finite-precision errors in softmax cross-entropy backpropagation can break the zero-sum structure of class gradients and induce a systematic parameter drift, leading to abnormal parameter growth and loss spikes. At the attention-kernel level, \citet{golden2024flash} report substantially larger numerical errors for FlashAttention than for baseline attention in isolated \ac{bf16} forward passes. Their proxy analysis further suggests that the resulting effect on model weights is smaller than that of low-precision training. Most closely related, \citet{qiu2025low} attribute a catastrophic loss explosion to the coherent accumulation of biased low-precision errors along low-rank gradient directions.  Motivated by this finding, Kimi K3~\citep{team2026kimi} retains the attention output in \ac{fp32} and redesigns its training kernel to accommodate the increased memory footprint. Together, these works show that low-precision arithmetic can induce numerical deviations, systematic parameter drift, and training instability. In contrast, we study sustained attention-logit growth in a regime where the next-token loss can remain well-behaved.

\textbf{Muon} \citep{jordan2024muon} is an optimizer that has recently attracted increasing attention in \ac{llm} training for its strong empirical performance and distinctive matrix-structured update rule. Muon forms a momentum matrix for each hidden-layer weight matrix and maps it to an approximately semi-orthogonal update through a Newton--Schulz iteration. Building on this update rule, a broad range of follow-up work has extended Muon along several directions. Among efforts aimed at large-scale training and practical deployment, \citet{liu2025muon} demonstrate that Muon can scale to large-scale \ac{llm} training by incorporating weight decay and carefully adjusting the per-parameter update scale, while MuonBP reduces communication overhead through block-periodic orthogonalization \citep{khaled2026muonbp}. A complementary set of methods introduces finer-grained adaptivity into Muon's matrix-level update. NorMuon~\citep{li2025normuon} introduces neuron-wise second-moment scaling and row-wise normalization, AdaMuon \citep{si2025adamuon} combines element-wise adaptivity with orthogonalized updates, and Newton--Muon \citep{du2026newton} incorporates input-side curvature through layer-input second moments. Other work refines or generalizes the orthogonalization operation itself: Polar Express \citep{amsel2026polar} develops efficient polynomial approximations to the polar factor used by Muon, while TEON \citep{zhang2026teon} extends matrix-level orthogonalization to structured higher-order tensors.

Beyond these algorithmic extensions, another line of work aims to understand the optimization behavior of Muon. Building on the view that classical optimizers can be interpreted as steepest descent under different norms \citep{bernstein2024old}, recent studies characterize Muon or gradient orthogonalization through spectral-norm geometry and non-Euclidean trust-region interpretations \citep{kovalev2025understanding}. Recent work interprets matrix-aware optimizers from a unifying preconditioning perspective \citep{lau2025polargrad}, shows that Muon with decoupled weight decay implicitly enforces a spectral-norm constraint on the weight matrices \citep{chen2025muon}, and formalizes the preconditioning effect of spectral orthogonalization in matrix factorization and in-context learning of linear transformers \citep{ma2026preconditioning}. In addition, this unified view also leads to data-adaptive training algorithms for both Muon and Adam~\citep{wang2026opus}. Recent theory further establishes convergence guarantees directly for the finite-step Newton--Schulz iteration used in practical Muon implementations \citep{kim2026convergence}, and \citet{zhang2026relative} empirically show that pairwise differences in token-wise validation losses remain approximately invariant across Muon and other optimizers despite the distinct representations they learn.

A complementary line studies Muon's advantage through its learning dynamics and the representations it induces. \citet{wang2026muon} show that Muon's advantage in Transformers is concentrated in associative-memory learning under heavy-tailed data. In a related associative-memory model, \citet{li2026muon} show that Muon learns frequency components more uniformly than gradient descent and derive improved optimization scaling laws. \citet{wang2026why} further show that Muon exhibits lower normalized directional sharpness and incurs a smaller second-order curvature penalty than Adam. From a generalization perspective, \citet{vasudeva2026muon} show that spectral updates promote more balanced learning across principal components on imbalanced data. More recently, \citet{ruan2026muon} show that Muon learns more robust and transferable features than Adam and SGD and explain these by a more balanced learning under a multi-component feature model. These works provide complementary explanations of Muon's empirical advantage from the perspectives of optimization geometry, spectral dynamics, associative memory, and feature learning. In contrast, our work studies how a structured numerical discrepancy generated by low-precision FlashAttention is averaged by momentum, transformed by the practical five-step Newton--Schulz map, and accumulated in the query and key parameters.

\textbf{Attention-logit growth and QK spectral dynamics} have been repeatedly observed in various settings of large-scale Transformer training. In an 8B-parameter Vision Transformer experiment, \citet{dehghani2023scaling} observe attention logits exceeding $5\times10^{4}$, producing nearly one-hot attention together with unstable losses and gradients. \citet{wortsman2024small} reproduce attention-logit growth in smaller models at aggressive learning rates and study such small-scale behavior as a proxy for large-scale instability. Beyond documenting this phenomenon, several works investigate the mechanisms that produce large or concentrated attention scores. \citet{zhai2023stabilizing} relate training instability to low-entropy, highly concentrated attention and derive a lower bound on the attention entropy related to the spectral norm of the attention logits. \citet{bondarenko2023quantizable} show that attention heads attempting to implement a no-op can drive softmax inputs toward increasingly extreme values, thereby inducing activation outliers. More recently, \citet{hajra2026denselocaldependenciesinduce} attribute one form of attention-logit growth to the interaction between dense local dependencies and the low-rank bottleneck of self-attention. Most closely related to the spectral structure studied here, \citet{xie2026one} show that several coherent low-precision faults can converge onto a shared query--key (QK) spectral-runaway channel. Our work complements these studies by investigating the numerical and optimization mechanisms underlying precision-dependent attention-logit growth in low-precision FlashAttention training.

\textbf{Attention-logit stabilization and control} have been studied by modifying different components of the attention computation. QKNorm \citep{henry2020query} normalizes queries and keys before their dot product to reduce softmax saturation, and related QK normalization \citep{dehghani2023scaling} has been used to stabilize large-scale Transformer training. QK-Guard \citep{xie2026one} monitors a downstream attention-logit signal and activates parameter-free per-head QK normalization after the signal crosses a prescribed threshold. Other methods directly modify the query--key parameters or their updates. \citet{zhai2023stabilizing} propose $\sigma$Reparam to prevent the attention-entropy collapse, \citet{anson2025controlling} use parameter-dependent learning rates for the query and key weights to control changes in attention logits, and QK-Clip \citep{team2025kimi} rescales the query and key projection weights when a per-head maximum exceeds a prescribed threshold. Several methods instead modify the logits or attention rule itself. Gemma~2 \citep{team2024gemma} applies logit soft-capping to attention logits, while clipped softmax and gated attention mitigate extreme scores associated with no-op attention heads \citep{bondarenko2023quantizable}. Long Short-attention (LS-attention) \citep{hajra2026denselocaldependenciesinduce} combines local and full attention heads to mitigate logit explosion in long-sequence training. 
In contrast, our main intervention repairs the numerical discrepancy at its FlashAttention precision boundaries without changing the mathematical attention function or learned parameterization.
\section{Null Hypothsis for Adam and MATH}
\label{app:theory-proofs}
\subsection{Additional Geometric Diagnostics for Adam}
\label{app:adam-geometry}

\begin{figure}[t]
\centering
\subfigure[Stable rank]{
    \includegraphics[width=0.4\linewidth]
    {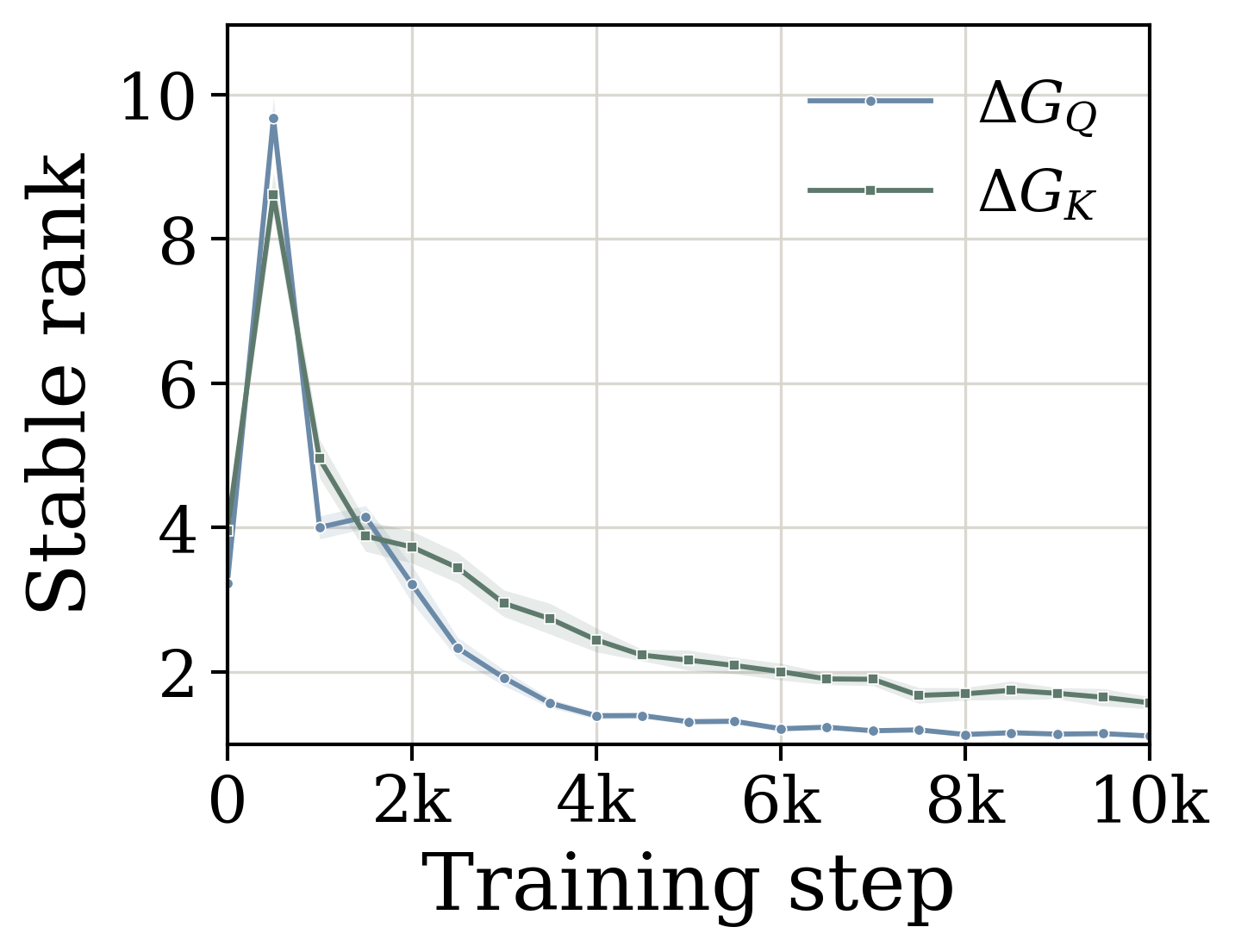}
    \label{fig:adam_low_rank}
}
\hspace{0.05\linewidth}
\subfigure[Token-feature alignment]{
    \includegraphics[width=0.4\linewidth]
    {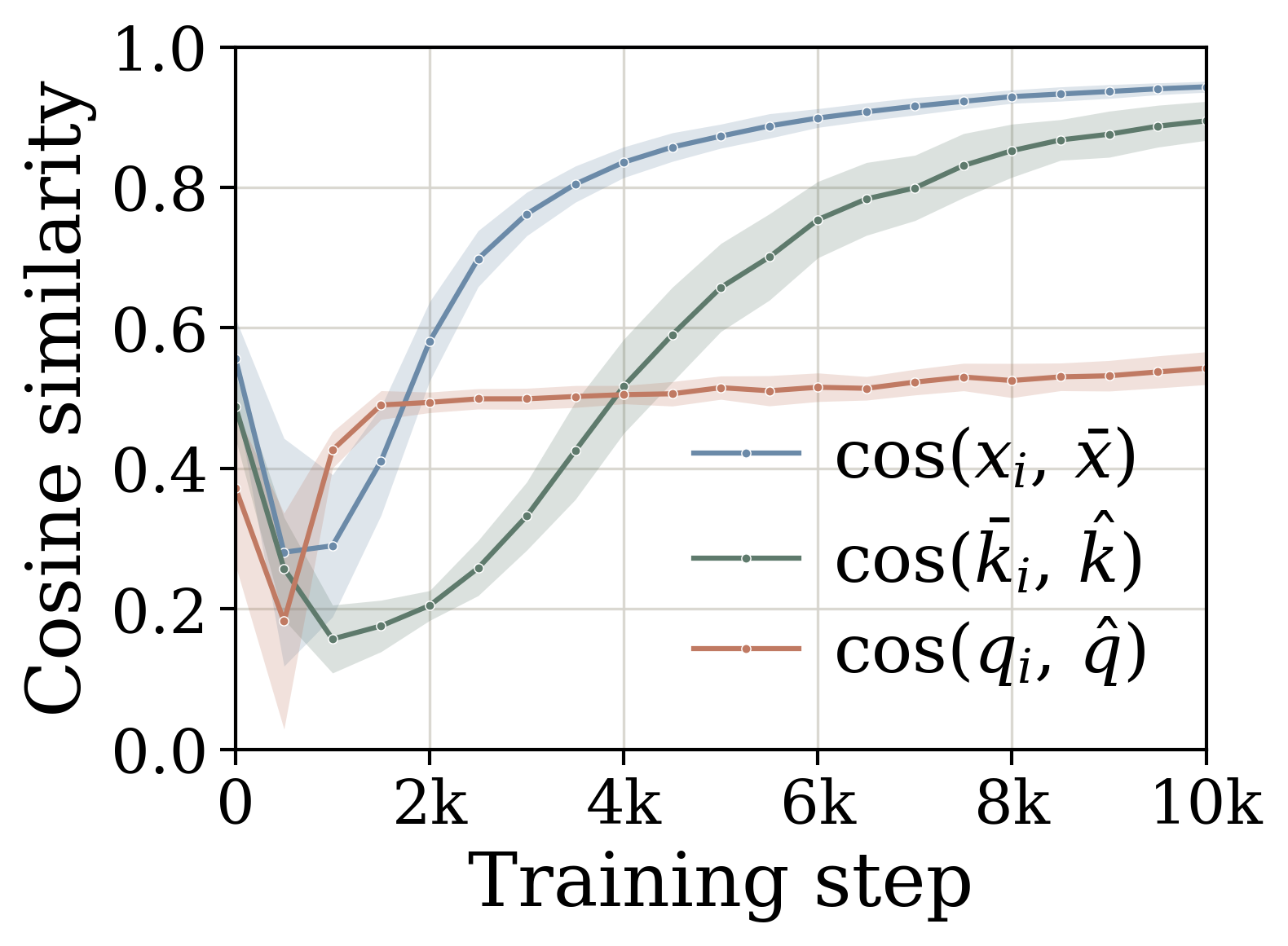}
    \label{fig:adam_token_align}
}
\caption{
Additional geometric diagnostics under FA16--Adam.
The gradient discrepancies exhibit low-rank structure, and token features display substantial common-mode alignment, despite the absence of persistent joint directional and signed alignment.
}
\label{fig:app-adam-geometry}
\end{figure}

Figure~\ref{fig:app-adam-geometry} examines the geometric structure of gradient discrepancies and token features under Adam. Specifically, Figure~\ref{fig:adam_low_rank} shows that $\Delta G_Q$ and $\Delta G_K$ can exhibit low-rank structure under Adam, while Figure~\ref{fig:adam_token_align} shows substantial common-mode alignment among token features.

\subsection{Experiments for Math16--Muon}

\begin{figure}[h]
\centering
\subfigure[Stable rank]{
    \includegraphics[width=0.41\linewidth]{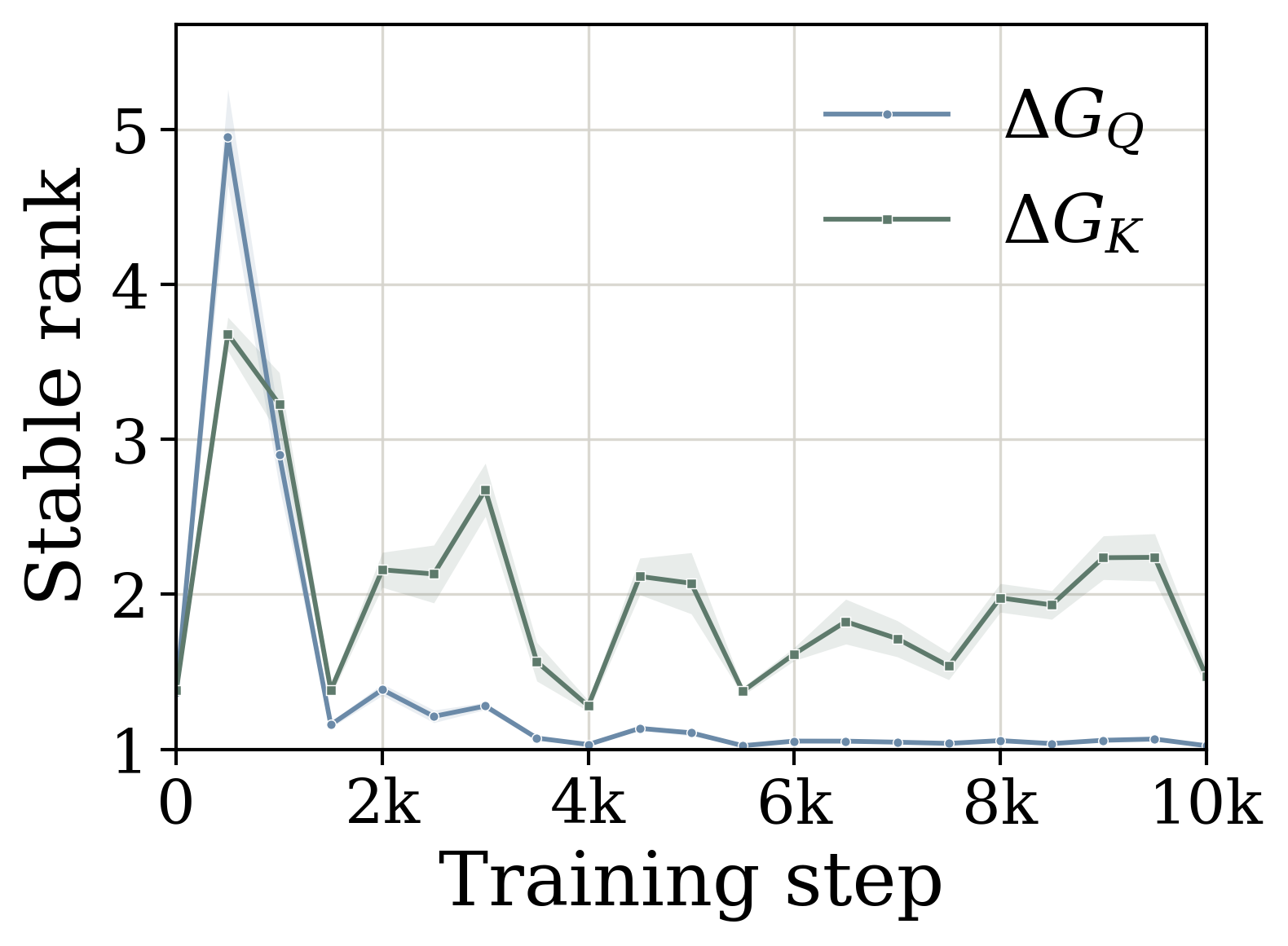}
}
\hspace{0.04\linewidth}
\subfigure[Token-feature alignment]{
    \includegraphics[width=0.41\linewidth]{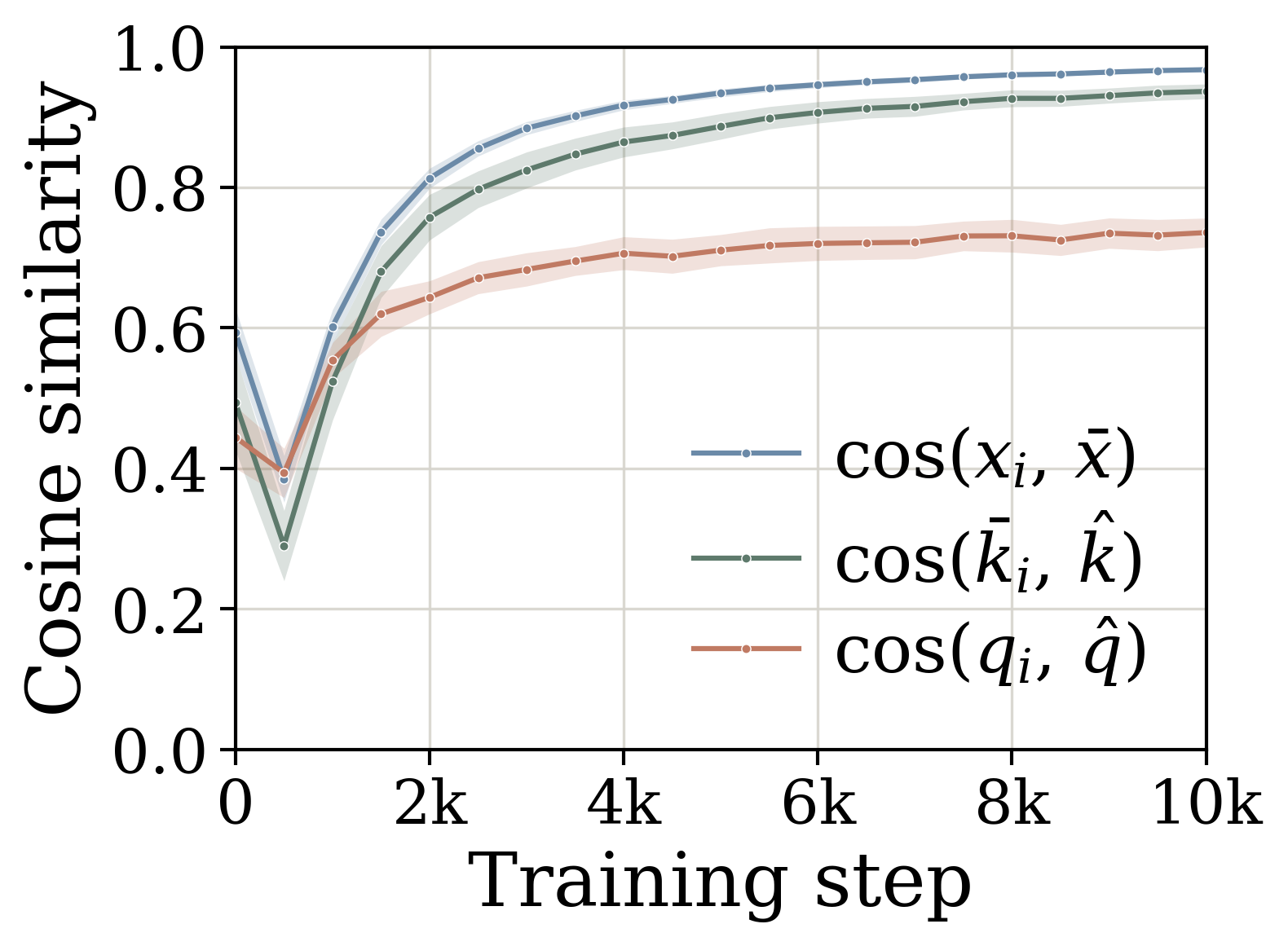}
}

\subfigure[Singular-vector alignment]{
    \includegraphics[width=0.41\linewidth]{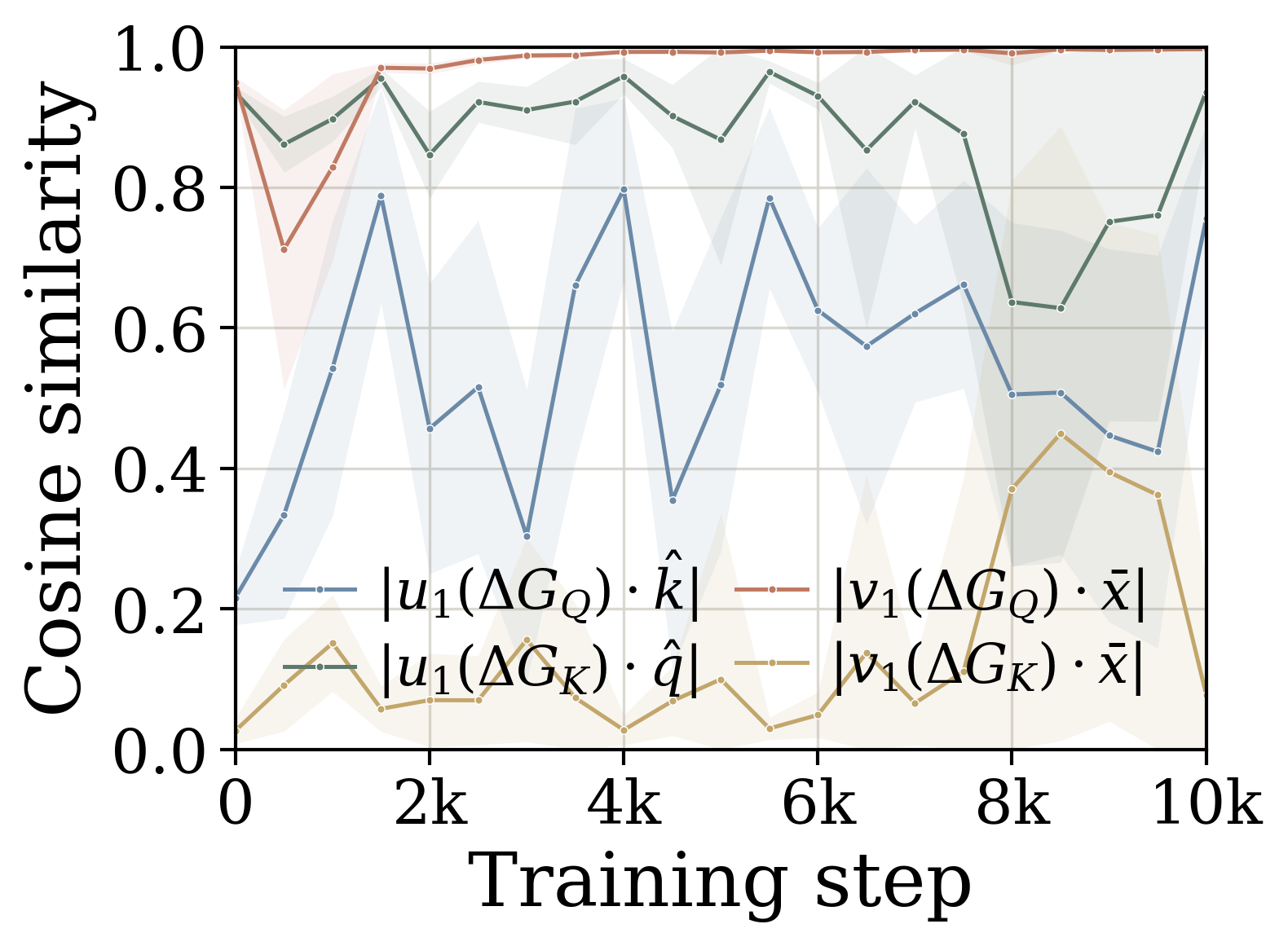}
}
\hspace{0.04\linewidth}
\subfigure[Gamma EMA]{
    \includegraphics[width=0.41\linewidth]{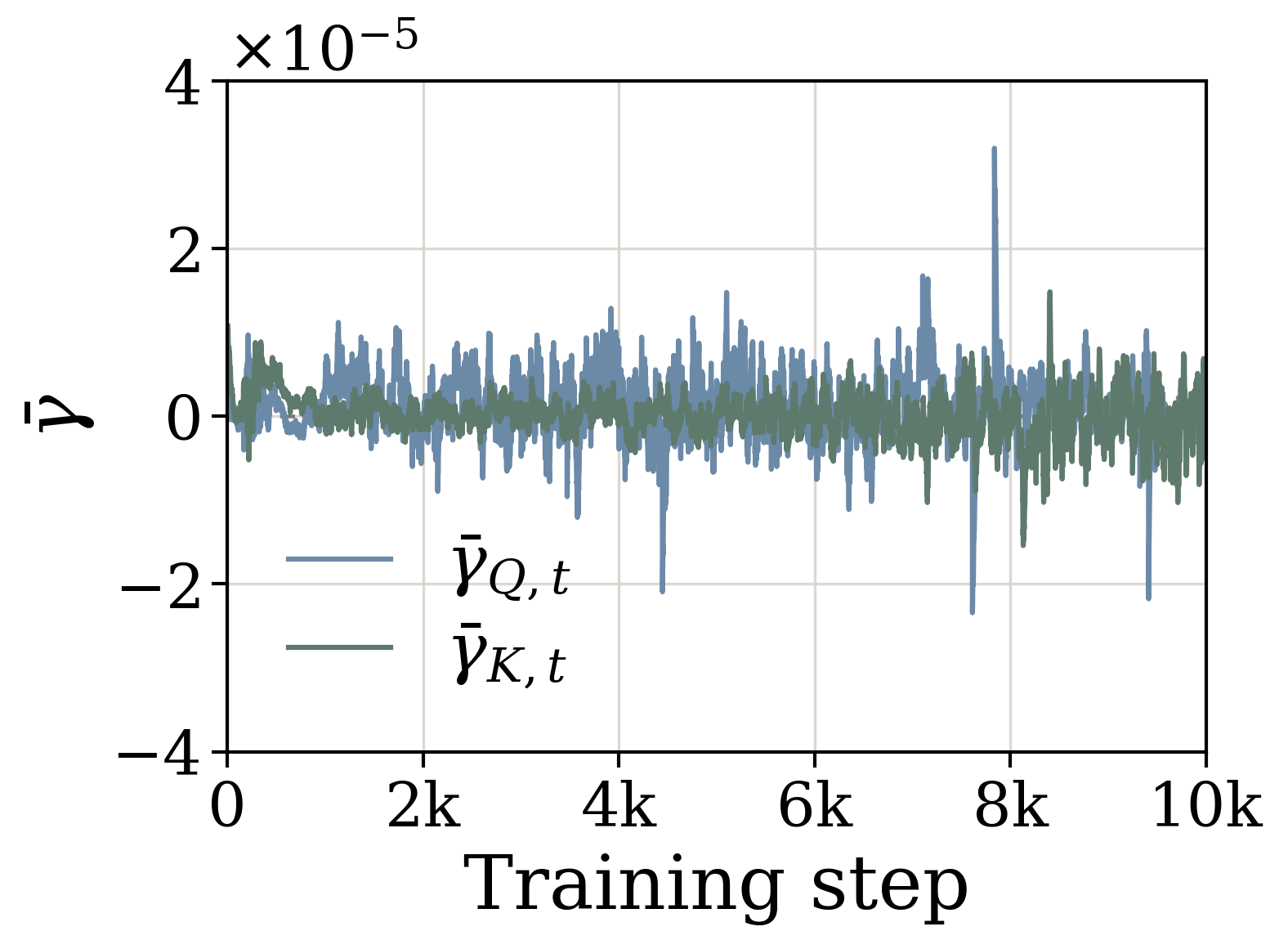}
}
\caption{Math16--Muon: low-rank discrepancy without persistent joint alignment.}
\label{fig:app-null-math-muon}
\end{figure}

Figure~\ref{fig:app-null-math-muon} examines whether the mechanism identified in Section~\ref{sec:noise-model} also holds for Muon with \textsc{Math-16}. Panel (a) shows a pronounced decrease in the stable rank of $\Delta G_Q$ and a relatively low, though more variable, stable rank of $\Delta G_K$, while panel (b) shows that common directions still emerge among token features. However, panel (c) shows that the leading left singular vector of $\Delta G_Q$ does not maintain alignment with $\hat{k}$, and the leading right singular vector of $\Delta G_K$ remains poorly aligned with $\bar{x}$ over much of training. Moreover, panel (d) shows that the momentum-averaged projected errors oscillate around zero without a persistent sign.

In summary, the directional-alignment and sign-consistency conditions do not hold jointly in this \textsc{Math-16} control. Consistent with this difference, the \textsc{Math-16}--Muon trajectory in Figure~\ref{fig:rope-logit} follows the moderate-growth regime, without the pronounced late-stage acceleration observed under \textsc{FA-16}--Muon.

\subsection{Separate numerical failure mode in \cite{qiu2025low}}

\subsubsection{Numerical Underflow in the Implementation of \cite{qiu2025low}}
\begin{figure}[h]
\centering
\subfigure[Maximum attention logit]{
    \includegraphics[width=0.4\linewidth]{\detokenize{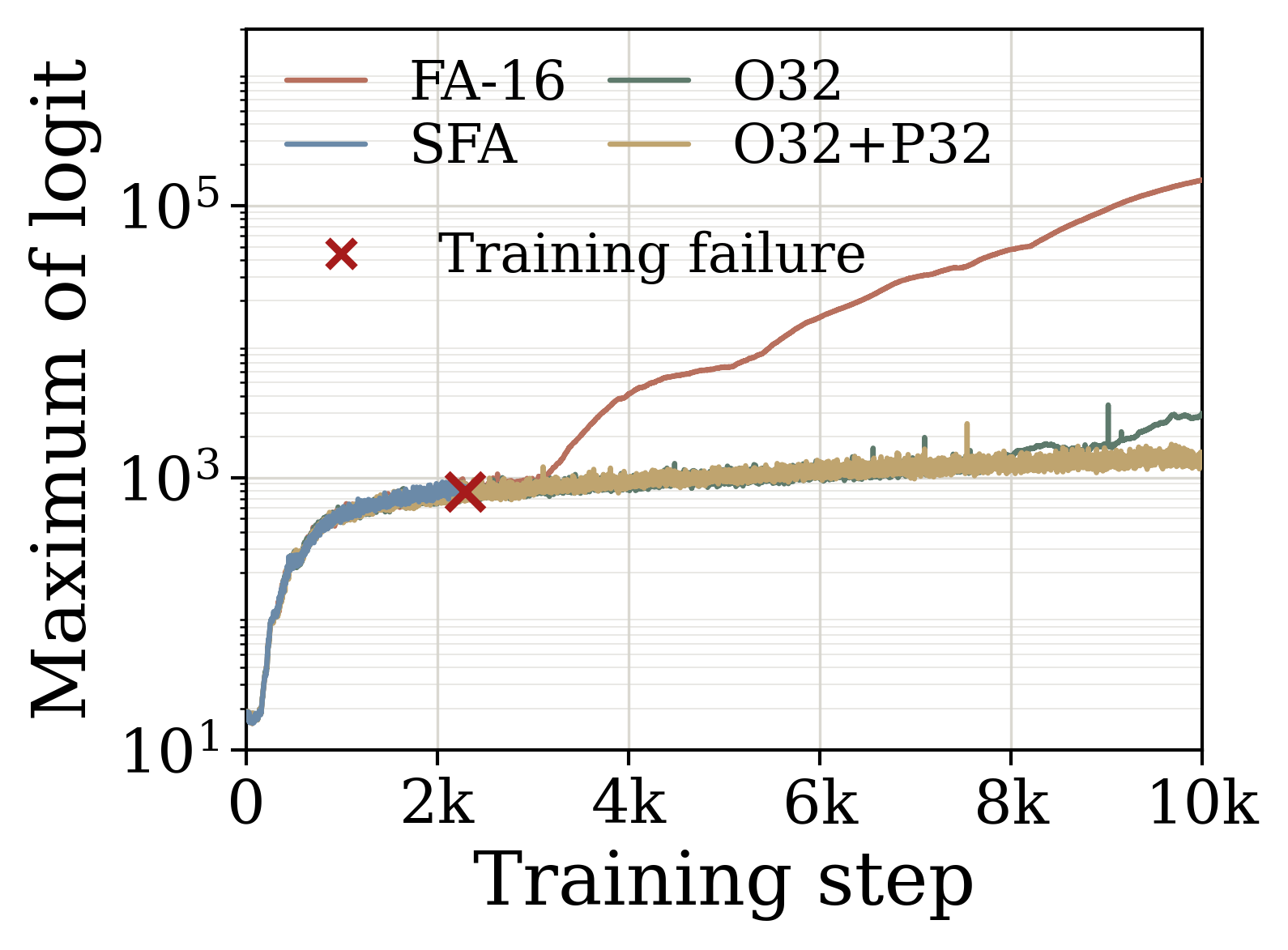}}
}
\hspace{0.05\linewidth}
\subfigure[Training loss]{
    \includegraphics[width=0.40\linewidth]{\detokenize{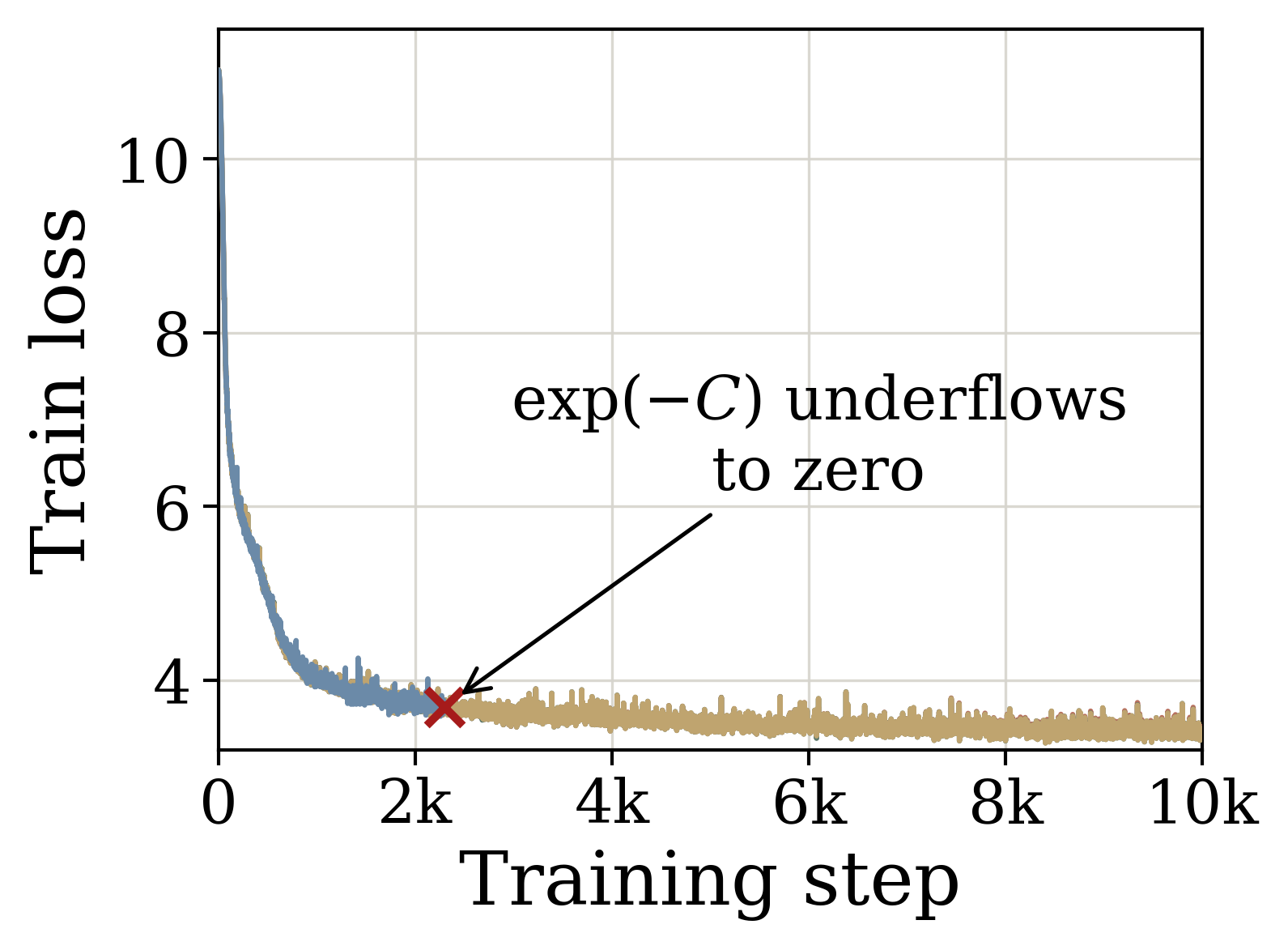}}
}
\caption{SFA numerical failure. The tested SFA run terminates when $\exp(-C)$ underflows to zero, before extreme attention-logit growth.}
\label{fig:app-sfa-underflow}
\end{figure}

Figure~\ref{fig:app-sfa-underflow} shows a distinct numerical failure mode when applying the stabilization method of \citet{qiu2025low} in our setting. Training terminates near step $2{,}300$ because $\exp(-C)$ underflows to zero, while the maximum attention logit remains below $10^3$. This result shows that the method fails in our setting before large logits emerge, further highlighting the distinction between numerical training failures and the excess attention-logit growth studied in our work.

\subsubsection{Distinct Dynamics of Near-Tied Attention Maxima}
\begin{figure}[h]
\centering
\includegraphics[width=0.4\linewidth]{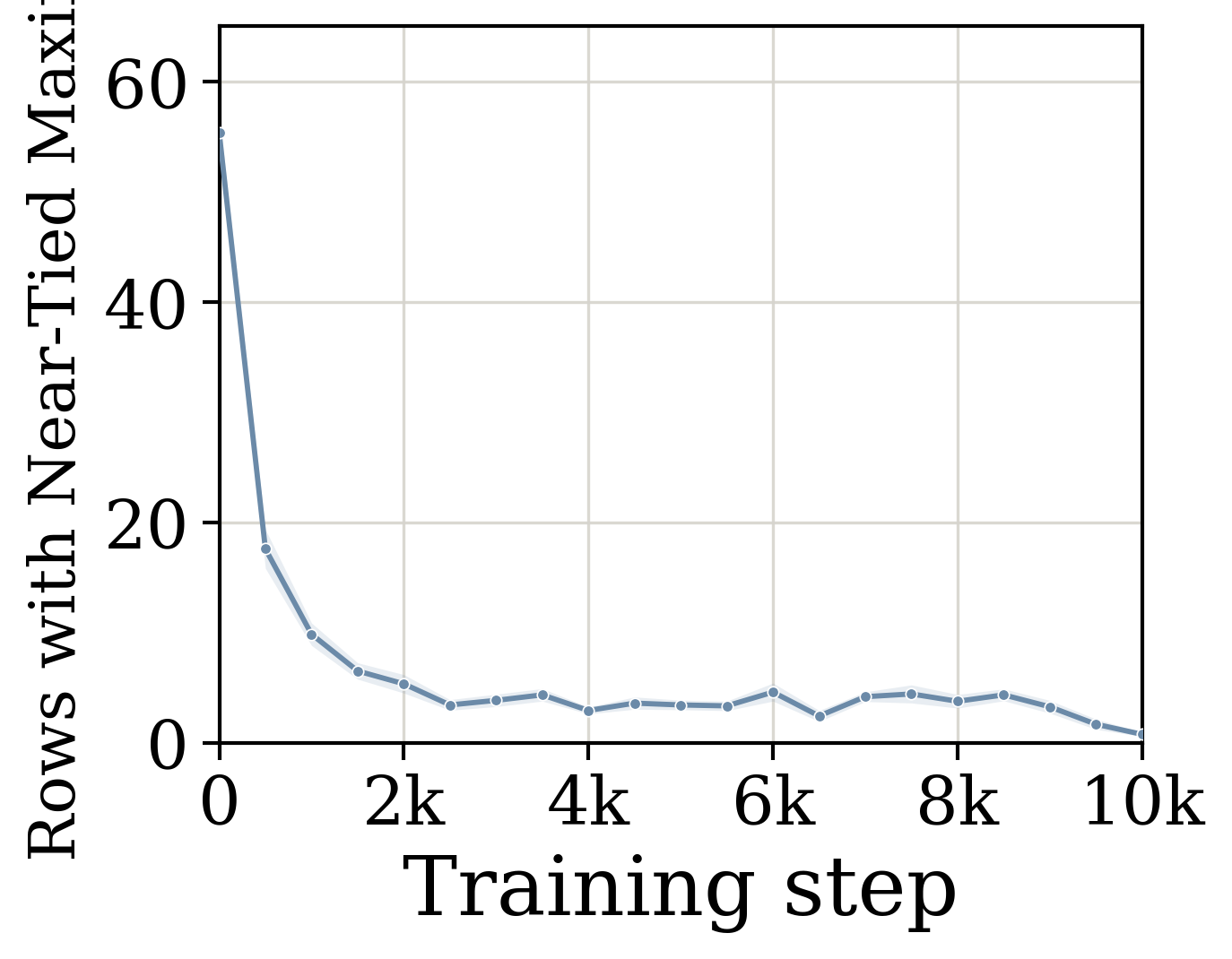}
\caption{\textbf{Rows with near-tied maxima during training.} 
For each query row, we count it as near-tied if the gap between the largest and second-largest attention logits is smaller than $10^{-3}$. The number of such rows gradually decreases over training, rather than increasing.}
\label{fig:app-near-tied-maxima}
\end{figure}

Figure~\ref{fig:app-near-tied-maxima} tracks the number of attention rows whose two largest logits differ by less than $10^{-3}$. This count gradually decreases over training, contrasting with the increasing prevalence of repeated or nearly tied maxima associated with training instability in \citet{qiu2025low}. Thus, the late-stage excess logit growth in our setting cannot be explained by an accumulation of rows with near-tied maxima.

\subsection{The ratio of bias to gradient}

\begin{figure}[h]
\centering
\subfigure[Query gradient]{
    \includegraphics[width=0.4\linewidth]{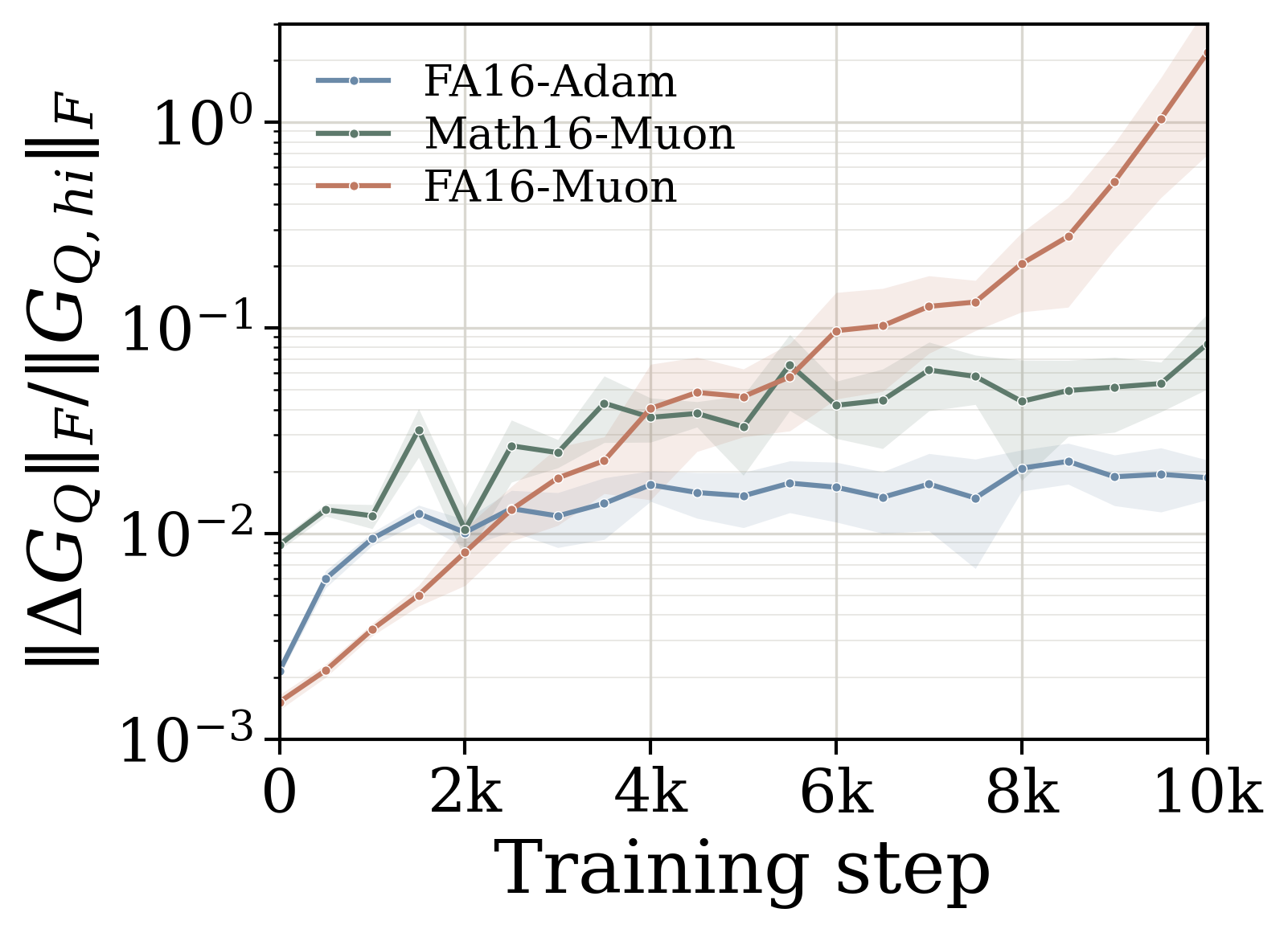}
}
\hspace{0.04\linewidth}
\subfigure[Key gradient]{
    \includegraphics[width=0.4\linewidth]{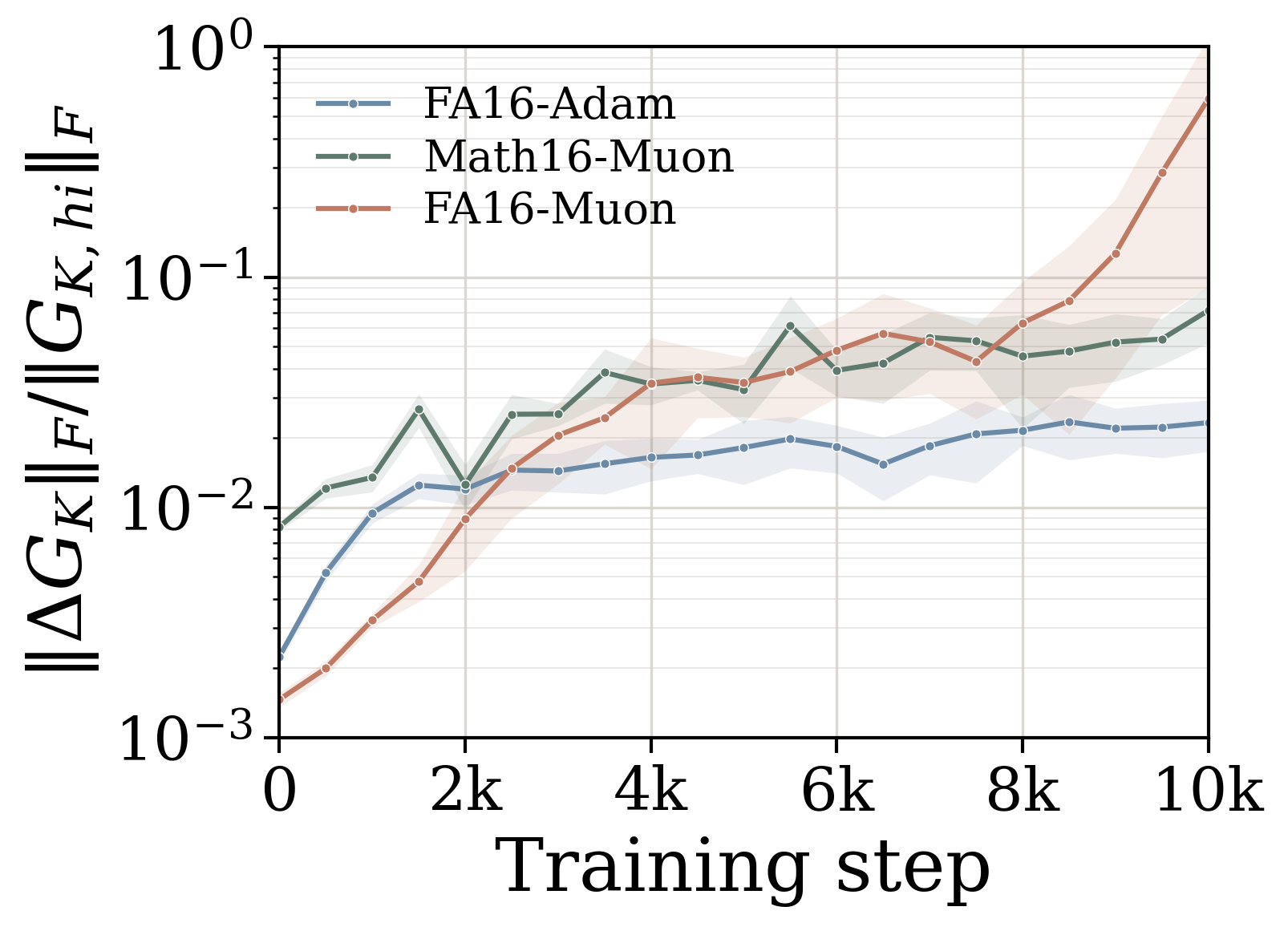}
}
\caption{\textbf{Relative gradient discrepancy under different optimizer--attention settings.} The relative discrepancy grows substantially in FA16--Muon, while remaining comparatively small in FA16--Adam and Math16--Muon. Shaded regions indicate mean $\pm$ std.}
\label{fig:app-relative-gradient-discrepancy}
\end{figure}

Figure~\ref{fig:app-relative-gradient-discrepancy} compares the relative gradient discrepancies $\|\Delta G_Q\|_F/\|G_{Q,\mathrm{hi}}\|_F$ and $\|\Delta G_K\|_F/\|G_{K,\mathrm{hi}}\|_F$ across FA16--Adam, Math16--Muon, and FA16--Muon. Each discrepancy is evaluated using paired high- and low-precision gradients at checkpoints from the corresponding low-precision training run. Thus, the comparison characterizes precision-induced gradient discrepancies along three distinct training trajectories, rather than at shared model parameters.

For both query and key gradients, FA16--Adam exhibits small relative discrepancies on the order of $10^{-2}$, while Math16--Muon shows moderately larger discrepancies, generally below $10^{-1}$. In contrast, FA16--Muon exhibits a pronounced increase in relative gradient discrepancy over training, consistent with its late-stage excess logit growth in Figure~\ref{fig:rope-logit}. Neither control exhibits the corresponding two-stage logit-growth pattern.

\section{Appendix for Section~\ref{sec:noise-model}}
\subsection{Ablation of the Attention-Output Path}
\label{app:output-path-ablation}

We isolate numerical errors along the attention-output path by selectively retaining higher-precision intermediate quantities while keeping all other components unchanged. We compare five settings: Vanilla \textsc{FA-16}, \texttt{O32}, \texttt{P32}, \texttt{O32}+\texttt{P32}, and \textsc{FA-32}. In Vanilla \textsc{FA-16}, $P$ is downcast before the $PV$ multiplication, and the resulting attention output $O$ is stored in \ac{bf16}, the training dtype. Relative to Vanilla \textsc{FA-16}, \texttt{O32} retains an \ac{fp32} copy of $O_i$ for computing $D_i=\langle \mathrm{d}O_i,O_i\rangle$ in the backward pass, whereas \texttt{P32} retains the softmax probabilities $P$ in \ac{fp32} for the $PV$ multiplication. \texttt{O32}+\texttt{P32} combines these two modifications. \textsc{FA-32} serves as the full-precision reference.

\begin{figure}[t]
    \centering
    \includegraphics[width=0.4\linewidth]{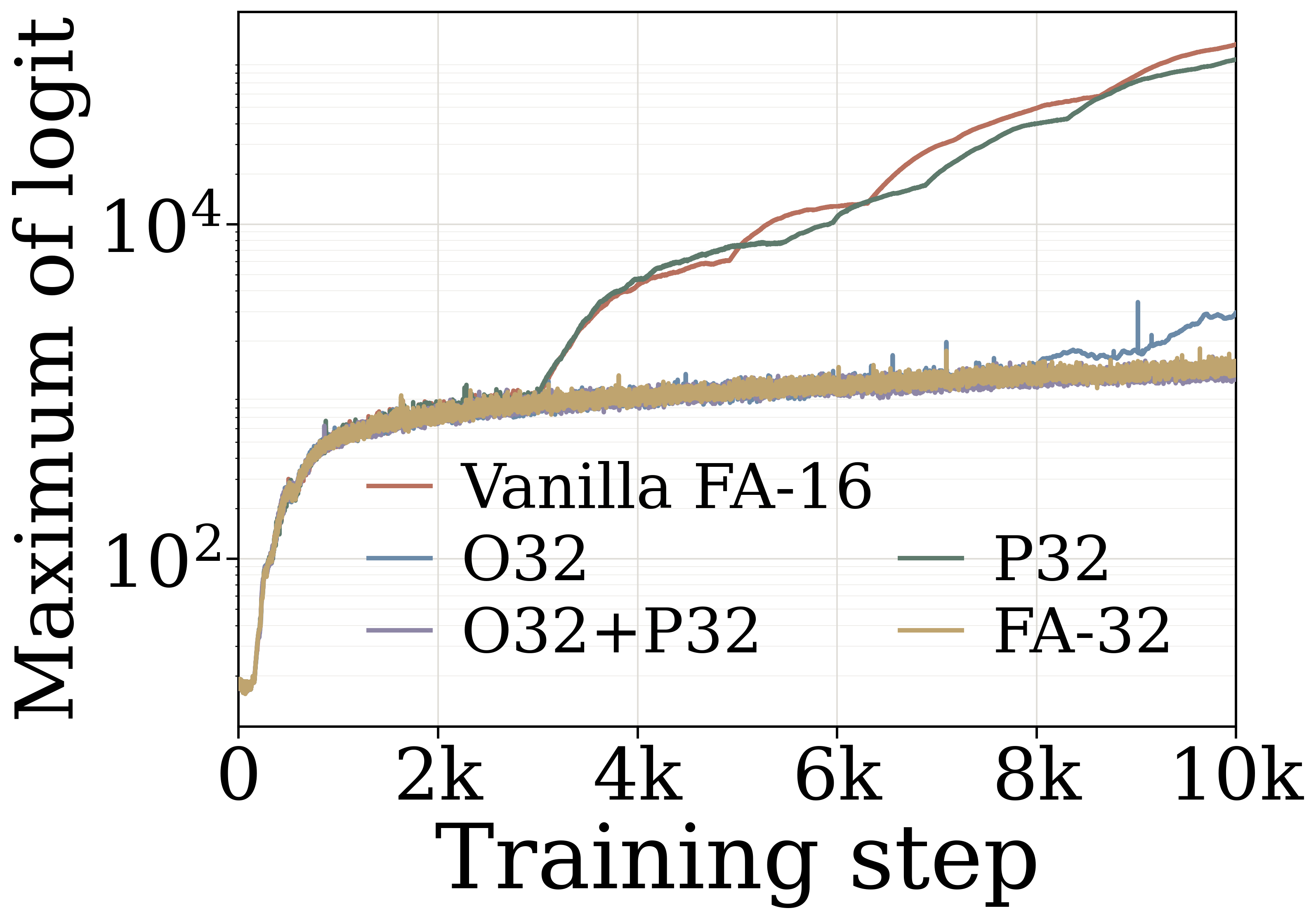}
    \caption{
    Trajectories of maximum logit for output-path precision ablations under NoPE. Preserving $O$ at higher precision suppresses most of the excess growth, while higher-precision $P$ alone has limited effect; combining the two brings the trajectory close to the \textsc{FA-32} reference.
    }
    \label{fig:output-path-ablation}
\end{figure}

As shown in Figure~\ref{fig:output-path-ablation}, Vanilla \textsc{FA-16} exhibits pronounced late-stage excess logit growth. \texttt{P32} alone leaves the excess largely unchanged, whereas \texttt{O32} suppresses most of it, indicating that low-precision storage of the attention output is the dominant contributor along this path. Combining the two modifications, \texttt{O32}+\texttt{P32}, almost entirely removes the remaining excess, yielding a trajectory that is nearly indistinguishable from the \textsc{FA-32} reference. These results motivate our focus below on how errors in the stored attention output propagate through the backward pass.

\subsection{Propagation of the Stored-Output Error}
\label{app:output-error-propagation}

The following proposition isolates how an error in the stored attention output propagates into the query and key parameter gradients.

\begin{proposition}[Gradient structure induced by output-storage error]
\label{prop:output-error-propagation}
Consider two backward evaluations with identical $Q,K,V,P,\mathrm{d}O$, and input features, differing only in the stored attention output $O$. Let
\[
\Delta O_i=O_i^{\mathrm{lo}}-O_i^{\mathrm{hi}},
\]
and define $G_Q=\mathrm{d}W_Q$ and $G_K=\mathrm{d}W_K$. Then, in \ac{FA}, the following statements hold:
\begin{enumerate}
\item The discrepancies in the row-wise correction and score gradient satisfy
\begin{equation}
\Delta D_i=\langle \mathrm{d}O_i,\Delta O_i\rangle,
\qquad
\Delta\mathrm{d}S_{ij}=-P_{ij}\Delta D_i.
\label{eq:output-error-score-gradient}
\end{equation}

\item For RoPE, define
\(
\overline{k}_i=\sum_{j\leq i}P_{ij}R_{ij}k_j.
\)
The induced parameter-gradient discrepancies satisfy
\begin{equation}
\Delta G_Q
=-\tau\sum_i\Delta D_i\,\overline{k}_i x_i^\top,
\qquad
\Delta G_K
=-\tau\sum_i\Delta D_i
\sum_{j\leq i}P_{ij}(R_{ij}^{\top}q_i)x_j^\top.
\label{eq:output-error-parameter-gradient}
\end{equation}
For NoPE, the same identities hold with $R_{ij}=I_{d_h}$.
\end{enumerate}
\end{proposition}

\begin{proof}
Since only the stored output differs, $\mathrm{d}O$ is fixed, and hence
\[
\Delta D_i
=
\langle \mathrm{d}O_i,O_i^{\mathrm{lo}}-O_i^{\mathrm{hi}}\rangle
=
\langle \mathrm{d}O_i,\Delta O_i\rangle.
\]
Moreover, $\mathrm{d}P$ and $P$ are unchanged. From
$\mathrm{d}S_{ij}=P_{ij}(\mathrm{d}P_{ij}-D_i)$,
we therefore obtain
$\Delta\mathrm{d}S_{ij}=-P_{ij}\Delta D_i$. For RoPE, the attention backward gives
\(
\mathrm{d}q_i
=
\tau\sum_{j\leq i}\mathrm{d}S_{ij}R_{ij}k_j,
\,
\mathrm{d}k_j
=
\tau\sum_{i\geq j}\mathrm{d}S_{ij}R_{ij}^{\top}q_i.
\)
Substituting~\eqref{eq:output-error-score-gradient} yields
\(
\Delta\mathrm{d}q_i
=
-\tau\Delta D_i\,\overline{k}_i,
\,
\Delta\mathrm{d}k_j
=
-\tau\sum_{i\geq j}P_{ij}\Delta D_iR_{ij}^{\top}q_i.
\)
Finally, using
\(
G_Q=\sum_i\mathrm{d}q_i x_i^\top,
\,
G_K=\sum_j\mathrm{d}k_j x_j^\top,
\)
and rearranging the sums gives~\eqref{eq:output-error-parameter-gradient}.
\end{proof}
\section{Experimental Support for Theoretical Assumptions}
\label{app:check_assumptions}

\begin{figure}[h]
\centering
\includegraphics[width=0.4\linewidth]{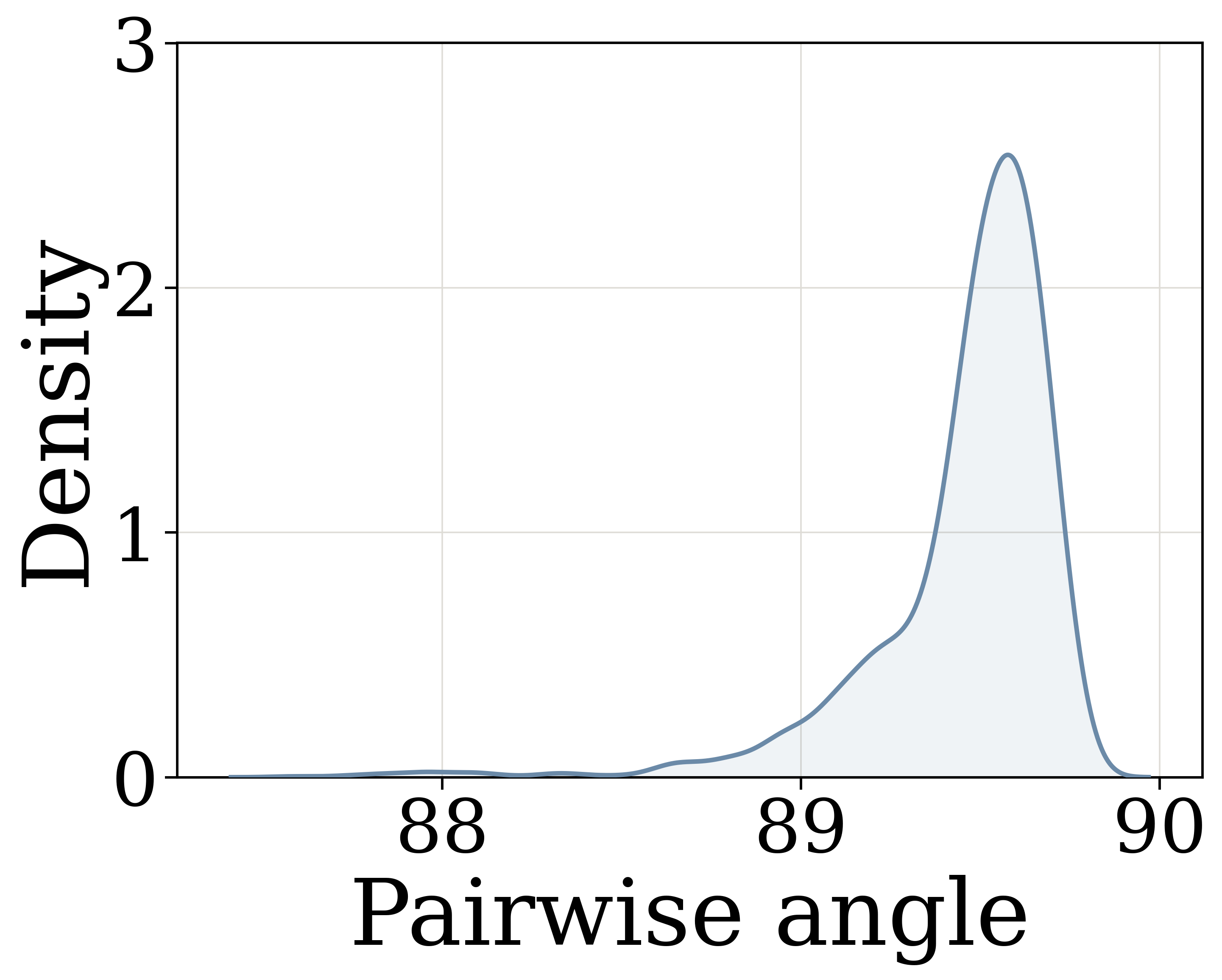}
\caption{Distribution of pairwise angles between centered token features. The mean angle is $89.46^\circ$, indicating approximate orthogonality.}
\label{fig:token-feature-angle-kde}
\end{figure}

\paragraph{Approximate Orthogonality of Centered Features.}
Assumption~\ref{ass:concen} requires the centered feature vectors to be approximately orthogonal on average. To examine this condition, we compute the pairwise angles between centered token features and visualize their distribution using a KDE plot. As shown in Figure~\ref{fig:token-feature-angle-kde}, the angles are tightly concentrated around $90^\circ$, with a mean angle of $89.46^\circ$. This concentration indicates that the centered features exhibit near-orthogonality, supporting Assumption~\ref{ass:concen}.

\paragraph{Approximate Projection Structure at Initialization.}
Assumption~\ref{ass:theory-initialization} models the initialized query and key matrices as scaled projections on their active subspaces. To examine this property, we analyze the Gram matrices at step $0$. For each weight matrix $W\in\{W_Q,W_K\}$, we compute its thin SVD $W=U\Sigma V^\top$ and define the row-space projector $P=VV^\top$. The closest scaled projection within this subspace is $cP$, where
\(
c={\mathrm{tr}(W^\top W)}/{\mathrm{rank}(W^\top W)}.
\)
We then measure the agreement between $W^\top W$ and $cP$ using the projection isotropy score
\(
S_{\mathrm{proj}}
={\mathrm{tr}(W^\top W)^2}/
\left({\mathrm{rank}(W^\top W)\|W^\top W\|_F^2}\right).
\)
The score equals $1$ for an exact scaled projection. At initialization, the scores are $0.9206\pm0.0033$ for $W_Q$ and $0.9222\pm0.0044$ for $W_K$, indicating that both Gram matrices are close to scaled projections on their row spaces.

\begin{figure}[h]
\centering
\includegraphics[width=0.4\linewidth]{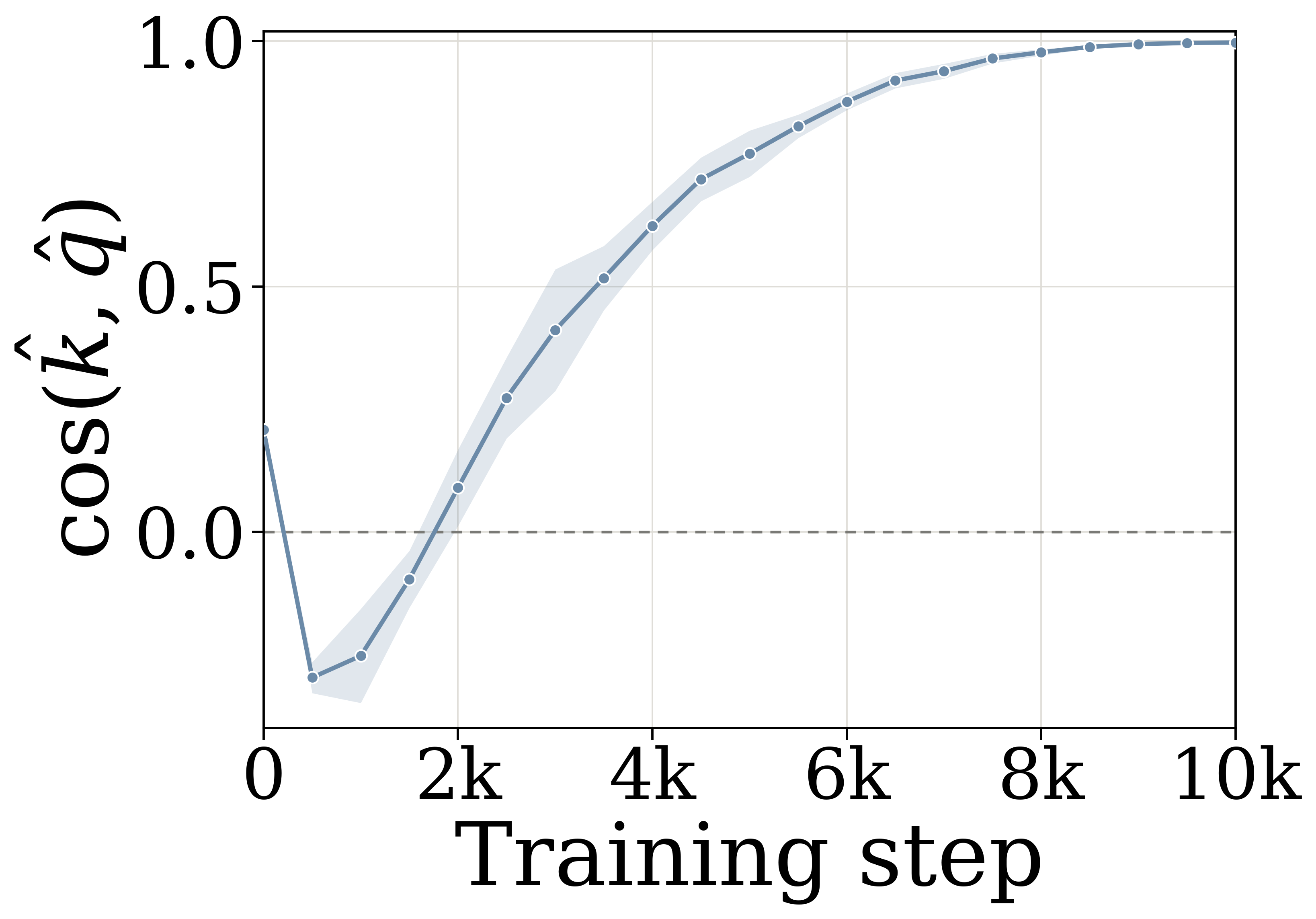}
\caption{
Cosine similarity between the dominant query and key directions $\hat q$ and $\hat k$ during training. 
The two directions become positively aligned after the transition stage and approach near-perfect alignment in the late stage.
}
\label{fig:khat-qhat-cosine}
\end{figure}

\paragraph{Alignment of Dominant Query and Key Error Directions.}
Assumption~\ref{ass:theory-rank-one-error} models the dominant low-precision error as a rank-one perturbation whose directions are determined by $\hat q$ and $\hat k$. 
The rank-one structure and the correspondence between the error and the directions $\hat q^\top x$ and $\hat k^\top x$ have been verified in Section~\ref{sec:noise-model}. 
Here, we examine the remaining directional condition required by the theory. Firstly, we show the positive alignment between the query and key directions. As shown in Figure~\ref{fig:khat-qhat-cosine}, after an initial transition period of several thousand steps, the cosine similarity between $\hat{k}$ and $\hat{q}$ becomes positive and continues increasing toward $1$, indicating that the dominant query and key directions become strongly aligned in the late training stage.

\begin{figure}[h]
\centering
\includegraphics[width=0.4\linewidth]{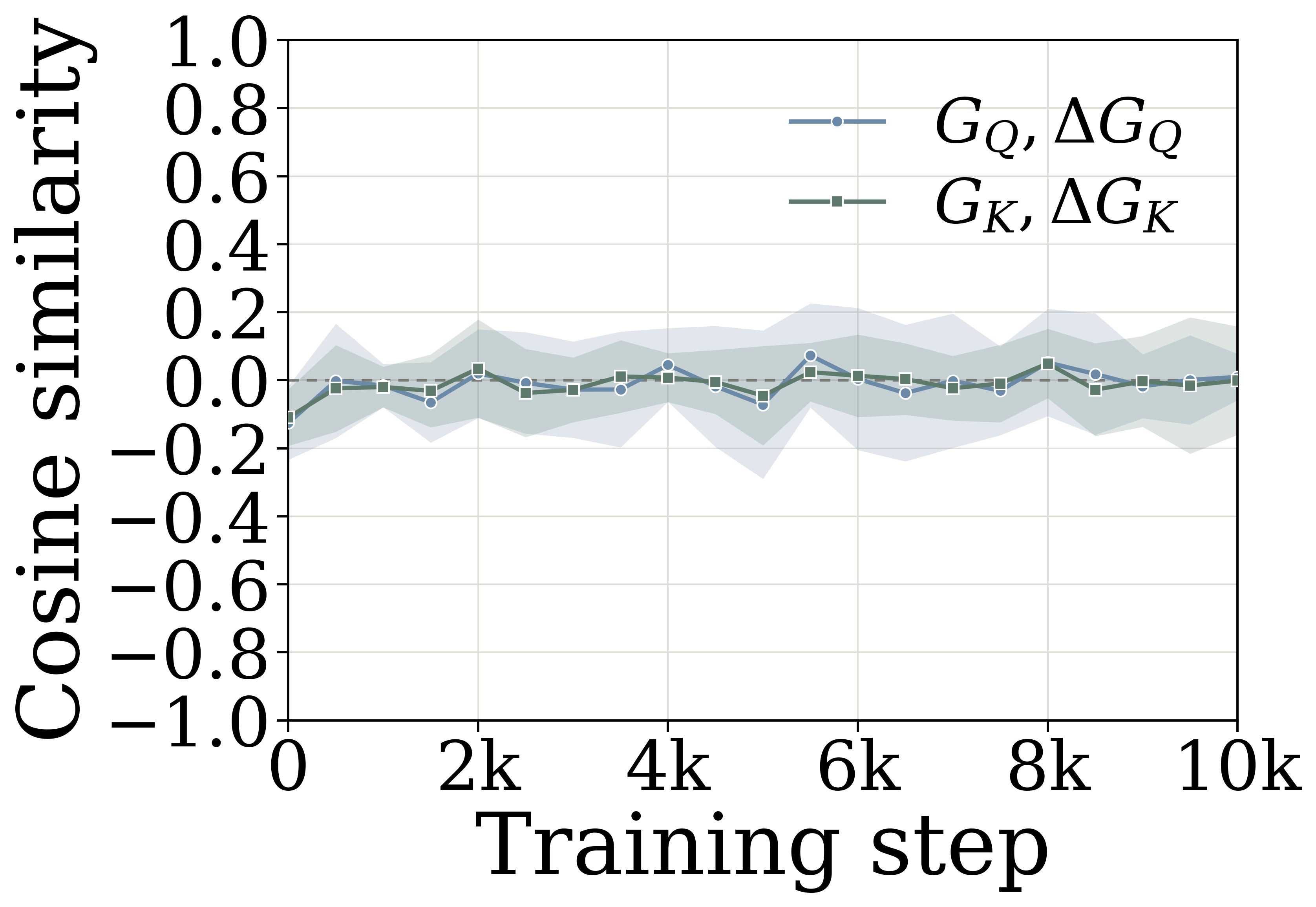}
\caption{
Cosine similarities between the optimization gradients and numerical noise directions for $W_Q$ and $W_K$. The similarities approach zero during training, suggesting near orthogonality between the two directions.
}
\label{fig:g-deltag-cosine}
\end{figure}

Secondly, we examine the empirical motivation for the orthogonality assumption. Our theoretical analysis assumes that the numerical-error directions are orthogonal to the task-relevant subspace. As an empirical sanity check, we measure the cosine similarities between the optimization gradients $G_Q, G_K$ and numerical error directions $\Delta G_Q, \Delta G_K$ for $W_Q$ and $W_K$. As shown in Figure~\ref{fig:g-deltag-cosine}, these similarities approach zero during training, suggesting that the gradient and noise directions are nearly orthogonal in practice. This observation provides empirical support for our orthogonality assumption.

\section{Proof of Theorem~\ref{thm:precision-regimes}}
\label{app:theory-proofs}

\subsection{Notation}

We use the model introduced in Section~\ref{sec:theory}. Throughout the appendix, write
\(
r=M-1,\,
\kappa_m=\tau\sigma_{\mathrm{type}}^2,\,
\kappa_{\mathrm{com}}=\sigma_{\mathrm{com}}^2\chi,\,
C_h=1-1/M,
\)
and let
\(
\gamma_{\mathrm{hi}}=0,\,
\gamma_{\mathrm{lo}}=\Gamma.
\)
As in Section~\ref{sec:theory}, $M$ is the number of token types and $T$ is the number of context tokens; we assume $M,T\geq2$ throughout. We write $y\in[M]$ for the query-type index, so that $x_{T+1}=z_y$ and $x_j=c_{i_j}$ for $j\in[T]$. Given $y$, the joint context law is obtained from $T$ independent uniform samples from $\mathcal C$ by conditioning on at least one occurrence of $c_y$. Write $Z_{M,T}=1-(1-1/M)^T$ for the probability of this conditioning event. $E_Q=\widehat k\overline x^\top$ and $E_K=\widehat q\overline x^\top$; these are independent of the training step by Assumption~\ref{ass:theory-rank-one-error}.

\subsection{Proof of Theorem~\ref{thm:precision-regimes}(i)}
\label{app:proof-learning-main}
\begin{proof}
Our proof contains four steps. We first identify a lower bound on the population loss over all trainable parameters. We then show that the updates preserve a two-dimensional subspace. Next, we express the scores and loss on this subspace and show that the lower bound is sharp. Finally, we prove that both training sequences approach the optimal loss and that their exact gradients vanish.

\textbf{Step 1. Identify a global lower bound on the loss.}
For one sample, let $\pi_i=\sum_{j:i_j=i}P_j$ be the total attention mass assigned to context tokens of type $i$. The masses satisfy $\pi_i\geq0$ and $\sum_i\pi_i=1$. Since $o=\sum_i\pi_if_i$, the fixed readout gives $f_i^\top o=\pi_i-1/M$. Therefore, the loss of each sample satisfies
\begin{equation}
 \log\left(1+\sum_{i\ne y}e^{\lambda(\pi_i-\pi_y)}\right)
 \geq\log(1+r e^{-\lambda})=\ell_\infty,
 \label{eq:global-loss-lower-bound}
\end{equation}
because $\pi_i-\pi_y\geq-1$ for every $i\ne y$. Averaging over the population gives $\mathcal L(W_Q,W_K)\geq\ell_\infty$, and hence $\mathcal L^\star\geq\ell_\infty$.

\textbf{Step 2. Show that the updates preserve a two-dimensional subspace.}
For $g>0$ and $\gamma\geq0$, define
\begin{equation}
h_{\mathrm{task}}(g,\gamma)
=
\psi_5\!\left(
\frac{g}{\sqrt{rg^2+\gamma^2}+\varepsilon_{\mathrm{NS}}}
\right),
\qquad
h_{\mathrm{com}}(g,\gamma)
=
\psi_5\!\left(
\frac{\gamma}{\sqrt{rg^2+\gamma^2}+\varepsilon_{\mathrm{NS}}}
\right).
\label{eq:app-ns5-responses}
\end{equation}
These are the coefficients by which NS5 updates the type-dependent and shared directions, respectively, where $\psi_5=\psi^{\circ5}$, $\psi(t)=\omega_0t+\omega_1t^3+\omega_2t^5$, and $(\omega_0,\omega_1,\omega_2)=(3.4445,-4.7750,2.0315)$.

The following proposition shows that, for each $A\in\{Q,K\}$, the training dynamics remain in the two-dimensional subspace spanned by $\Phi_A$ and $E_A$, and gives the corresponding coordinate updates.
\begin{proposition}[Closed population dynamics]
\label{prop:reduction}
At each precision $\mathfrak b\in\{\mathrm{hi},\mathrm{lo}\}$, there are scalar sequences $u_n^{\mathfrak b}>0$ and $a_n^{\mathfrak b}\geq0$ such that
\begin{equation}
 W_{A,n}^{\mathfrak b}
 =
 u_n^{\mathfrak b}\Phi_A+a_n^{\mathfrak b}E_A,
 \label{eq:invariant-coordinates}
\end{equation}
with $u_0^{\mathfrak b}=u_0$ and $a_0^{\mathfrak b}=0$. The unrestricted population gradients take the form
\begin{equation}
 \nabla_{W_A}\mathcal L_n^{\mathfrak b}
 =
 -g(u_n^{\mathfrak b})\Phi_A,
\end{equation}
for a smooth positive scalar function $g$ on $(0,\infty)$. The same full-gradient identity holds at every state $W_A=u\Phi_A+aE_A$ with $u>0$ and $a\geq0$. The coordinate recurrences are
\begin{equation}
 \begin{aligned}
 u_{n+1}^{\mathfrak b}
 &=
 u_n^{\mathfrak b}
 +\eta h_{\mathrm{task}}
 \bigl(g(u_n^{\mathfrak b}),\gamma_{\mathfrak b}\bigr),\\
 a_{n+1}^{\mathfrak b}
 &=
 a_n^{\mathfrak b}
 +\eta h_{\mathrm{com}}
 \bigl(g(u_n^{\mathfrak b}),\gamma_{\mathfrak b}\bigr).
 \end{aligned}
 \label{eq:closed-dynamics}
\end{equation}
Moreover, $a_n^{\mathrm{hi}}=0$ for every $n$.
\end{proposition}

Since $\Phi_A$ has $r$ unit singular values, $g(u)$ is the magnitude of each task-gradient singular value, and $\sqrt r\,g(u)$ is the Frobenius norm of the task gradient.


\textbf{Step 3. Express the scores and loss on the two-dimensional subspace and show that the lower bound is sharp.}
By Proposition~\ref{prop:reduction}, the training dynamics remain in the family $W_Q=u\Phi_Q+aE_Q$ and $W_K=u\Phi_K+aE_K$. We first characterize the scores and loss on this family. By definition of the model, we have
\begin{equation}
W_Qz_y=\sigma_{\mathrm{type}}u\Phi_Qe_{z,y}+\sigma_{\mathrm{com}}a\widehat k,
\qquad
W_Kc_i=\sigma_{\mathrm{type}}u\Phi_Ke_{c,i}+\sigma_{\mathrm{com}}a\widehat q.
\label{eq:two-coordinate-qk}
\end{equation}
Since $\Phi_Qe_{z,j}=\Phi_Ke_{c,j}$ for each type $j$ and these maps preserve the type-feature inner products, the raw attention logit between query type $y$ and context type $i$ is
$L(i;y)=\kappa_{\mathrm{com}} a^2+(\kappa_m/\tau)u^2\bigl(\mathbf{1}\{i=y\}-1/M\bigr)$, and the corresponding scaled score is
$S(i;y)=\tau\kappa_{\mathrm{com}} a^2+\kappa_m u^2\bigl(\mathbf{1}\{i=y\}-1/M\bigr)$.

Set $m=\kappa_m u^2$ and $s_{\mathrm{com}}=\kappa_{\mathrm{com}} a^2$. For every $i\ne y$, the scaled score gap satisfies $S(y;y)-S(i;y)=m$, so $m$ is the margin, whereas $s_{\mathrm{com}}$ is a type-independent common shift in the raw attention logits. The common shift cancels from the attention softmax and therefore does not affect the loss, but it does shift the raw logits themselves. Since every example contains a matching context token, its maximum raw attention logit is $s_{\mathrm{com}}+C_hm/\tau$.

We now express the loss in terms of the margin. For each example with target $y$, let
$\mathbf N=(N_1,\ldots,N_M)$ denote the type counts among all $T$ context tokens. Given $y$, they are multinomial counts from $T$ uniform draws over the $M$ types, conditioned on $N_y\geq1$. Thus the context contains $N_i$ tokens of type $i$, with $\sum_iN_i=T$ and $N_y\geq1$. After cancelling the common scaled score in the attention softmax, the total attention mass assigned to type $i$ is
\begin{equation}
\pi_i(m)
=
\frac{
N_i
e^{m\mathbf{1}\{i=y\}}
}{
N_ye^m+T-N_y
}.
\label{eq:attention-type-mass}
\end{equation}
By the definitions of the value features and readout, the class-$i$ logit is
$\lambda(\pi_i(m)-1/M)$. The common offset $-\lambda/M$ cancels from the
cross-entropy. Thus, for fixed counts $\mathbf N$ and target $y$, the example
loss depends on the model parameters only through the margin $m$ and is
given by
\(
\ell_{\mathrm{ex}}(m;\mathbf N,y)
=
\log\sum_{i=1}^M e^{\lambda\pi_i(m)}
-\lambda\pi_y(m).
\)
The population loss is therefore
\begin{equation}
\ell(m)
=
\mathbb E_{\mathbf N\mid y}
\left[
\ell_{\mathrm{ex}}(m;\mathbf N,y)
\right],
\label{eq:scalar-loss}
\end{equation}
where the expectation is under the conditional count law above and, by permutation symmetry, has the same value for every target $y$. Hence the original population objective restricted to the two-dimensional family satisfies
\begin{equation}
\mathcal L(u\Phi_Q+aE_Q,u\Phi_K+aE_K)
=
\ell(\kappa_m u^2).
\label{eq:loss-on-two-coordinate-family}
\end{equation}
Thus $\ell$ is exactly the original population loss restricted to this parameter family. Combining this representation with the full-gradient identity in Proposition~\ref{prop:reduction} gives $g(u)=-(\kappa_m u/r)\ell'(\kappa_m u^2)$. Moreover, Lemma~\ref{lem:scalar-loss} shows that $\ell$ is smooth and $\ell'(m)<0$ for every finite $m\geq0$. At training step $n$, we have $m_n^{\mathfrak b}=\kappa_m(u_n^{\mathfrak b})^2$ and $s_{\mathrm{com},n}^{\mathfrak b}=\kappa_{\mathrm{com}}(a_n^{\mathfrak b})^2$. Then $\mathcal L_n^{\mathfrak b}=\ell(m_n^{\mathfrak b})$, $L_n^{\mathfrak b}(i;y)=s_{\mathrm{com},n}^{\mathfrak b}+(m_n^{\mathfrak b}/\tau)\bigl(\mathbf{1}\{i=y\}-1/M\bigr)$, and $\operatorname{Logit}_{\max,n}^{\mathfrak b}=s_{\mathrm{com},n}^{\mathfrak b}+(C_h/\tau)m_n^{\mathfrak b}$. Moreover, $s_{\mathrm{com},n}^{\mathrm{hi}}=0$ for every $n$.

It remains to show that the lower bound from Step~1 is sharp. For this purpose, consider the parameter family with $a=0$ and take the parameter limit $u\to\infty$, so that $m=\kappa_m u^2\to\infty$. Because every example contains at least one matching token, (\ref{eq:attention-type-mass}) gives $\pi_y(m)\to1$ and $\pi_i(m)\to0$ for every $i\ne y$. Substituting these limits into (\ref{eq:scalar-loss}) yields $\ell(m)\to\ell_\infty$. Together with the lower bound from Step~1 and (\ref{eq:loss-on-two-coordinate-family}), we obtain
\begin{equation}
\mathcal L^\star
=\inf_{W_Q,W_K}\mathcal L(W_Q,W_K)
=\ell_\infty
=\log\bigl(1+(M-1)e^{-\lambda}\bigr).
\label{eq:optimal-population-loss}
\end{equation}

\textbf{Step 4. Prove convergence to the global optimum.}
Step~3 has identified $\mathcal L^\star$. It remains to show that the actual training dynamics drive the margin to infinity. We use the following consequence of the scalar recurrences.
\begin{proposition}[Unbounded margin progress]
\label{prop:learning}
At each precision, the task coordinate $u_n^{\mathfrak b}$ diverges to infinity, the population loss $\mathcal L_n^{\mathfrak b}=\ell(m_n^{\mathfrak b})$ converges monotonically to the global optimum $\mathcal L^\star=\ell_\infty$, and the exact gradient coefficient $g(u_n^{\mathfrak b})$ converges to zero.
\end{proposition}
Its proof is in Appendix~\ref{app:proof-learning}. Together with the global characterization in Step~3, the proposition proves that the actual training losses decrease strictly to $\mathcal L^\star$, not merely to the optimum within the two-parameter family. Also $\|\nabla_{W_A}\mathcal L_n^{\mathfrak b}\|_F=\sqrt r\,g(u_n^{\mathfrak b})\to0$ for both query and key. This proves part~(i).
\end{proof}

\subsection{Proof of Theorem~\ref{thm:precision-regimes}(ii)}
\label{app:proof-early}
\begin{proof}
Our proof contains three steps. We first use the fixed gradient level to obtain a parameter interval and a discrete training horizon, both independent of the error magnitude. We then compare the coordinate updates and bound each logit-gap increment uniformly in $\Gamma$. Finally, we sum the increments and divide by a lower bound on the high-precision maximum.

\textbf{Step 1. Choose the interval from a fixed gradient level.} Write ${\mathcal G}(u)=\sqrt r\,g(u)$, ${\mathcal G}_n^{\mathfrak b}={\mathcal G}(u_n^{\mathfrak b})$, and ${\mathcal G}_0={\mathcal G}(u_0)$. Proposition~\ref{prop:reduction} identifies these quantities as exact gradient norms. Let $F_\gamma(u)=h_{\mathrm{task}}(g(u),\gamma)$ and $\kappa_n=h_{\mathrm{com}}(g(u_n^{\mathrm{lo}}),\Gamma)$, so the coordinate increments are $\eta F_{\gamma_{\mathfrak b}}(u_n^{\mathfrak b})$ and $\eta \kappa_n$. Fix $0<{\mathcal G}_{\mathrm E}<{\mathcal G}_0$, independently of $\Gamma$, and define $u_{\mathrm E}=\inf\{u>u_0:{\mathcal G}(u)\leq {\mathcal G}_{\mathrm E}\}$. The function ${\mathcal G}$ is continuous and positive, and Lemma~\ref{lem:scalar-loss} gives ${\mathcal G}(u)\to0$ as $u\to\infty$. Therefore $u_0<u_{\mathrm E}<\infty$, ${\mathcal G}(u_{\mathrm E})={\mathcal G}_{\mathrm E}$, and ${\mathcal G}(u)>{\mathcal G}_{\mathrm E}$ on $[u_0,u_{\mathrm E})$. 

Let $U_5=1.203$ denote the uniform upper bound of the five-step NS polynomial $\psi_5$ on normalized inputs in $[0,1]$. Lemma~\ref{lem:ns5-blocks} gives $0<F_\gamma(u)\leq U_5$ for every $u>0$ and $\gamma\geq0$. Thus each task-coordinate update is at most $\eta U_5$, so traversing the parameter interval from $u_0$ to $u_{\mathrm E}$ requires at least the scaled time $(u_{\mathrm E}-u_0)/U_5$. We therefore define this guaranteed time interval and the corresponding discrete horizon by
\begin{equation}
 T_{\mathrm E}=\frac{u_{\mathrm E}-u_0}{U_5},\qquad
 \eta_{\mathrm E}=\frac{T_{\mathrm E}}2,\qquad
 N_{\mathrm E}=\left\lceil\frac{T_{\mathrm E}}\eta\right\rceil-1.
 \label{eq:fixed-floor-horizon}
\end{equation}
For $0<\eta\leq\eta_{\mathrm E}$, this integer is at least one and satisfies $T_{\mathrm E}-\eta\leq\eta N_{\mathrm E}<T_{\mathrm E}$. Summing the exact updates gives $u_n^{\mathfrak b}\leq u_0+U_5\eta n<u_{\mathrm E}$ for $n\leq N_{\mathrm E}$, at either precision and for every $\Gamma>0$. Hence both gradient norms exceed ${\mathcal G}_{\mathrm E}$ throughout this horizon. Neither $u_{\mathrm E}$ nor $N_{\mathrm E}$ depends on $\Gamma$.

\textbf{Step 2. Bound the updates uniformly in the error magnitude.} Write $\alpha_5=\psi_5'(0)=\omega_0^5$. We use the following exact comparison of the normalized task inputs.
\begin{lemma}[Task perturbation and parameter dependence]
\label{lem:early-perturbation}
For $u>0$ and $\gamma\geq0$, define $\mathcal D_\gamma(u)=\sqrt{rg(u)^2+\gamma^2}+\varepsilon_{\mathrm{NS}}$ and $\rho_\gamma(u)=\frac{g(u)}{\mathcal D_\gamma(u)}.$
With $M_5(u)=\max_{\rho_\Gamma(u)\leq t\leq \rho_0(u)}|\psi_5'(t)|$, the following bounds and identity hold: 
\begin{enumerate}
\item $|F_\Gamma(u)-F_0(u)|\leq M_5(u)\Gamma^2/[2\sqrt r\,\mathcal D_0(u)^2]$.
\item $F_0'(u)=\varepsilon_{\mathrm{NS}}\psi_5'(\rho_0(u))g'(u)/\mathcal D_0(u)^2$.
\item $0\leq h_{\mathrm{com}}(g(u),\Gamma)\leq\alpha_5\Gamma/\mathcal D_\Gamma(u)$.
\end{enumerate}
\end{lemma}
The proof is in Appendix~\ref{app:proof-early-perturbation}. It rationalizes the normalization denominators before applying the mean-value theorem and does not require $\psi_5$ to be close to its linear approximation. On the fixed interval $I_{\mathrm E}=[u_0,u_{\mathrm E}]$, define the following constants
\begin{equation}
 C_{\mathrm E}^{\mathrm{pert}}=\frac{882}{2\sqrt r\,({\mathcal G}_{\mathrm E}+\varepsilon_{\mathrm{NS}})^2},\qquad
 C_{\mathrm E}^{\mathrm{com}}=\frac{\alpha_5}{{\mathcal G}_{\mathrm E}+\varepsilon_{\mathrm{NS}}},\qquad
 \Lambda_{\mathrm E}=\max_{u\in I_{\mathrm E}}|F_0'(u)|.
 \label{eq:fixed-floor-update-constants}
\end{equation}
Here $C_{\mathrm E}^{\mathrm{pert}}$ bounds the direct perturbation of the task update, $C_{\mathrm E}^{\mathrm{com}}$ bounds the common-direction update, and $\Lambda_{\mathrm E}$ controls the sensitivity of the unperturbed task update to changes in $u$. Since $|\psi_5'|\leq882$ on $[0,1]$ and $\mathcal D_\Gamma\geq \mathcal D_0\geq {\mathcal G}_{\mathrm E}+\varepsilon_{\mathrm{NS}}$, the lemma gives $|F_\Gamma-F_0|\leq C_{\mathrm E}^{\mathrm{pert}}\Gamma^2$, $|F_0'|\leq\Lambda_{\mathrm E}$, and $0\leq h_{\mathrm{com}}\leq C_{\mathrm E}^{\mathrm{com}}\Gamma$ on $I_{\mathrm E}$, uniformly over $\Gamma>0$. All three constants are finite and independent of $\Gamma$ and $\eta$. 

We next collect these bounds into constants that control the accumulated task-coordinate mismatch, the accumulated common coordinate, the task-update mismatch, and finally the one-step logit-gap increment:
\begin{equation}
 \begin{gathered}
 C_{\mathrm E}^{u}=C_{\mathrm E}^{\mathrm{pert}}T_{\mathrm E}e^{\Lambda_{\mathrm E}T_{\mathrm E}},\qquad
 C_{\mathrm E}^{a}=C_{\mathrm E}^{\mathrm{com}}T_{\mathrm E},\qquad
 C_{\mathrm E}^{F}=C_{\mathrm E}^{\mathrm{pert}}+\Lambda_{\mathrm E}C_{\mathrm E}^{u},\\
 C_{\mathrm E}^{\mathrm{abs}}=
 \kappa_{\mathrm{com}}(2C_{\mathrm E}^{a}C_{\mathrm E}^{\mathrm{com}}+\eta_{\mathrm E}\bigl(C_{\mathrm E}^{\mathrm{com}}\bigr)^2)
 +\frac{2C_h\kappa_m}{\tau}
 [u_{\mathrm E}C_{\mathrm E}^{F}+U_5C_{\mathrm E}^{u}+\eta_{\mathrm E}U_5C_{\mathrm E}^{F}].
 \end{gathered}
 \label{eq:fixed-floor-gap-constant}
\end{equation}

Specifically, $C_{\mathrm E}^{u}$ bounds the task-coordinate difference after accumulation over the early interval, $C_{\mathrm E}^{a}$ bounds the common coordinate, $C_{\mathrm E}^{F}$ bounds the resulting difference between the two task-update coefficients, and $C_{\mathrm E}^{\mathrm{abs}}$ combines these contributions into a uniform bound on the logit-gap increment.

The following proposition turns these uniform update estimates into the required gap bounds.
\begin{proposition}[Uniform comparison above a fixed gradient floor]
\label{prop:early-tracking}
With the constants and horizon above, for every $\Gamma>0$ and $0<\eta\leq\eta_{\mathrm E}$, we have 
\begin{enumerate}
    \item $
 |u_n^{\mathrm{lo}}-u_n^{\mathrm{hi}}|
 \leq\Gamma^2C_{\mathrm E}^{\mathrm{pert}}\eta n e^{\Lambda_{\mathrm E}\eta n},\,
 0\leq a_n^{\mathrm{lo}}\leq\Gamma C_{\mathrm E}^{\mathrm{com}}\eta n,
 0\leq n\leq N_{\mathrm E},
 $
 \item 
     $|\Delta_{n+1}-\Delta_n|\leq C_{\mathrm E}^{\mathrm{abs}}\Gamma^2\eta,\,
0\leq n<N_{\mathrm E},$

 \item
     $|\Delta_n|\leq C_{\mathrm E}^{\mathrm{abs}}\Gamma^2\eta n,\,
 0\leq n\leq N_{\mathrm E}.$

\end{enumerate}

\end{proposition}
Its proof is in Appendix~\ref{app:proof-early-tracking}. In particular, the factors multiplying $\Gamma^2$ are chosen on a fixed parameter interval, rather than on an interval that changes with $\Gamma$.

\textbf{Step 3. Normalize by the high-precision maximum.} Put $\mu_{\mathrm E}=\min\{2/3,{\mathcal G}_{\mathrm E}/[\sqrt r\,({\mathcal G}_{\mathrm E}+\varepsilon_{\mathrm{NS}})]\}>0$. Since ${\mathcal G}(u_j^{\mathrm{hi}})>{\mathcal G}_{\mathrm E}$ for $j<N_{\mathrm E}$, the lower bound $\psi_5(t)\geq\min\{t,2/3\}$ gives $F_0(u_j^{\mathrm{hi}})\geq\mu_{\mathrm E}$. Summing the high-precision updates and using the raw-logit identity from Step~3 of part~(i) yields
\begin{equation}
 u_n^{\mathrm{hi}}\geq u_0+\mu_{\mathrm E}\eta n,\qquad
 \operatorname{Logit}_{\max,n}^{\mathrm{hi}}\geq\frac{C_h\kappa_m}{\tau}(u_0+\mu_{\mathrm E}\eta n)^2>0.
 \label{eq:early-reference-logit-lower-bound}
\end{equation}
Therefore, we have
\begin{equation}
 \frac{|\Delta_n|}{\operatorname{Logit}_{\max,n}^{\mathrm{hi}}}
 \leq\frac{\tau C_{\mathrm E}^{\mathrm{abs}}\Gamma^2\eta n}
 {C_h\kappa_m(u_0+\mu_{\mathrm E}\eta n)^2}
 \leq C_{\mathrm E}^{\mathrm{rel}}\Gamma^2\frac{\eta n}{(u_0+\eta n)^2},
 \qquad 0\leq n\leq N_{\mathrm E},
 \label{eq:relative-early-gap}
\end{equation}
where $C_{\mathrm E}^{\mathrm{rel}}=\tau C_{\mathrm E}^{\mathrm{abs}}/(C_h\kappa_m\mu_{\mathrm E}^2)$. The second inequality uses $0<\mu_{\mathrm E}\leq2/3<1$. Taking $C_{\mathrm E}=\max\{C_{\mathrm E}^{\mathrm{abs}},C_{\mathrm E}^{\mathrm{rel}}\}$ proves part~(ii), with no dependence of the constants or the horizon on $\Gamma$.
\end{proof}

\subsection{Proof of Theorem~\ref{thm:precision-regimes}(iii)}
\label{app:proof-late}
\begin{proof}
We bound the margins by logarithmic growth, obtain the quadratic common shift directly from the update recurrence, and then compare the logits and their increments. All asymptotics below are for fixed model parameters, $\Gamma>0$, and $\eta>0$.

\textbf{Step 1. Bound the margins.}
By Proposition~\ref{prop:learning}, both margins tend to infinity. Fix either precision and suppress its superscript. For all sufficiently large $n$, $m_n\geq2$. Since the normalization denominator is at least $\varepsilon_{\mathrm{NS}}>0$, Lemmas~\ref{lem:scalar-loss} and~\ref{lem:ns5-blocks} give
\begin{equation*}
 0<u_{n+1}-u_n
 \leq\frac{\eta\omega_0^5}{\varepsilon_{\mathrm{NS}}}g(u_n)
 \leq C u_ne^{-m_n},
 \qquad
 C=\frac{2\eta\omega_0^5\kappa_m\lambda(T-1)}{r\varepsilon_{\mathrm{NS}}}.
\end{equation*}
Expanding $m_n=\kappa_mu_n^2$ after one update yields
\begin{equation*}
 \begin{aligned}
 0<m_{n+1}-m_n
 \leq(2C+C^2e^{-2})m_ne^{-m_n}
 \leq B e^{-m_n/2},\quad
 B=\frac{2}{e}(2C+C^2e^{-2}),
 \end{aligned}
\end{equation*}
where the last inequality uses $m e^{-m/2}\leq2/e$ for $m\geq2$. Thus the margin increments are bounded. Setting $Y_n=e^{m_n/2}$ and using $e^t-1\leq te^t$ for $t\geq0$, we obtain
\begin{equation*}
 Y_{n+1}-Y_n
 \leq\frac{Y_n(m_{n+1}-m_n)}2 e^{(m_{n+1}-m_n)/2}
 \leq\frac B2 e^{B/2}.
\end{equation*}
Summation gives $Y_n=O(n)$ and hence $m_n=O(\log n)$ at both precisions. No finite-step entry bound is needed.

\textbf{Step 2. Obtain the common-shift asymptotics.}
Proposition~\ref{prop:learning} also gives $g(u_n^{\mathrm{lo}})\to0$. Writing $\kappa_n=h_{\mathrm{com}}(g(u_n^{\mathrm{lo}}),\Gamma)$, continuity gives $\kappa_n\to\psi_5(\Gamma/(\Gamma+\varepsilon_{\mathrm{NS}}))=\kappa_\Gamma>0$. Since $a_0^{\mathrm{lo}}=0$, summing the recurrence and taking arithmetic means yields
\begin{equation}
 \begin{aligned}
 a_n^{\mathrm{lo}}
 =\eta\sum_{j=0}^{n-1}\kappa_j
 =\eta \kappa_\Gamma n+o(n),\quad
 s_{\mathrm{com},n}^{\mathrm{lo}}
 =\kappa_{\mathrm{com}}(a_n^{\mathrm{lo}})^2
 =\kappa_{\mathrm{com}}\kappa_\Gamma^2(\eta n)^2+o((\eta n)^2).
 \end{aligned}
 \label{eq:common-asymptotics}
\end{equation}

\textbf{Step 3. Compare the logits and their increments.}
The high-precision maximum satisfies $\operatorname{Logit}_{\max,n}^{\mathrm{hi}}=(C_h/\tau)m_n^{\mathrm{hi}}=O(\log n)$, since its common shift vanishes. Hence, we have
\begin{equation}
 \begin{aligned}
 \Delta_n
 =s_{\mathrm{com},n}^{\mathrm{lo}}+\frac{C_h}{\tau}(m_n^{\mathrm{lo}}-m_n^{\mathrm{hi}})=\kappa_{\mathrm{com}}\kappa_\Gamma^2(\eta n)^2+o((\eta n)^2),
 \end{aligned}
 \label{eq:quadratic-gap-limit}
\end{equation}
because the margin difference is $O(\log n)=o(n^2)$. For the increment, by $a_{n+1}^{\mathrm{lo}}-a_n^{\mathrm{lo}}=\eta \kappa_n$, we obtain
\begin{equation}
 \begin{aligned}
 \Delta_{n+1}-\Delta_n
 &=\kappa_{\mathrm{com}}(2\eta a_n^{\mathrm{lo}}\kappa_n+\eta^2\kappa_n^2)
 +\frac{C_h}{\tau}[(m_{n+1}^{\mathrm{lo}}-m_n^{\mathrm{lo}})
              -(m_{n+1}^{\mathrm{hi}}-m_n^{\mathrm{hi}})]\\
 &=2\kappa_{\mathrm{com}}\kappa_\Gamma^2\eta^2n+o(\eta^2n).
 \end{aligned}
 \label{eq:late-speed-asymptotic}
\end{equation}
Indeed, $a_n^{\mathrm{lo}}=\eta \kappa_\Gamma n+o(n)$ and $\kappa_n\to \kappa_\Gamma$, whereas $\eta^2\kappa_n^2$ and both margin increments are bounded. 
Both leading coefficients are positive, so $\Delta_n=\Theta(n^2)$ and $\Delta_{n+1}-\Delta_n=\Theta(n)$, proving part~(iii). Since $\operatorname{Logit}_{\max,n}^{\mathrm{hi}}>0$ and is $O(\log n)$, this also yields ${\Delta_n}/{\operatorname{Logit}_{\max,n}^{\mathrm{hi}}}
 =\Omega\!\left({n^2}/{\log n}\right).
 \label{eq:relative-late-gap}$
\end{proof}

\section{Proofs of Supporting Propositions}
\label{app:supporting-propositions}

In the supporting proofs, $\ell_{\mathrm{ex}}(m)=\log\sum_i e^{\lambda\pi_i(m)}-\lambda\pi_y(m)$ denotes the scalar loss for fixed counts and target, so that $\ell(m)=\mathbb E_{\mathbf N\mid y}\ell_{\mathrm{ex}}(m)$.

\subsection{Proof of Proposition~\ref{prop:reduction}}
\label{app:proof-reduction}
\begin{proof}
At any candidate state $W_A=u\Phi_A+aE_A$, direct substitution into the model gives the score and loss identities in Step~3 of the proof of Theorem~\ref{thm:precision-regimes}(i); these identities do not require invariance of the training dynamics. Write $g(u)=-(\kappa_m u/r)\ell'(\kappa_m u^2)$. We now show that the actual updates retain this state form. First, we compute the full population gradient at such a state. Second, we show that its task coefficient is positive. Third, we apply NS5 and close an induction over the training steps.

\textbf{Step 1. Identify the full matrix gradient.} Differentiating $\ell(\kappa_m u^2)$ with respect to $u$ would vary $W_Q$ and $W_K$ together and would not by itself determine either full matrix gradient. We instead use the following identity, obtained by differentiating the original example loss before population averaging.
\begin{lemma}[Aligned features and the population gradient]
\label{lem:geometry}\label{lem:population-gradient}
Each $\Phi_A$ has $r$ unit singular values, and satisfies
\begin{equation*}
 \sum_{i=1}^M\Phi_Ke_{c,i}e_{z,i}^\top=\Phi_Q,\qquad
 \sum_{i=1}^M\Phi_Qe_{z,i}e_{c,i}^\top=\Phi_K.
\end{equation*}
For each $A\in\{Q,K\}$, the matrices $\Phi_A$ and $E_A$ have orthogonal row spaces and orthogonal column spaces, and $\|E_A\|_F=1$. At $W_Q=u\Phi_Q+aE_Q$ and $W_K=u\Phi_K+aE_K$, where $u>0$ and $a\geq0$, the unrestricted population gradients satisfy
\begin{equation}
 \nabla_{W_A}\mathcal L=\frac{\kappa_m u}{r}\ell'(\kappa_m u^2)\Phi_A,
 \qquad A\in\{Q,K\}.
 \label{eq:population-gradients}
\end{equation}
In particular, no shared-feature or mixed feature term remains after averaging over the population.
\end{lemma}
The proof is in Appendix~\ref{app:proof-geometry}. The lemma identifies the full gradient as $-g(u)\Phi_A$, not only its projection onto $\Phi_A$. The corresponding objective is already known from (\ref{eq:loss-on-two-coordinate-family}) to be $\ell(m)$ with $m=\kappa_m u^2$. We next check the sign of $g$.

\textbf{Step 2. Verify that the task update increases the margin.} We need $-\ell'(m)>0$. The following lemma also supplies the gradient decay used in part~(iii).
\begin{lemma}[Scalar loss and its derivative]
\label{lem:scalar-loss}\label{lem:loss-derivatives}
The population function $\ell$ defined in (\ref{eq:scalar-loss}) is smooth. For every finite $m\geq0$, we have
\(
 0<-\ell'(m)\leq2\lambda(T-1)e^{-m},\)
 and $\ell(m)$ converges monotonically to $\ell_\infty$ as $m\to\infty$.
\end{lemma}
Its proof is in Appendix~\ref{app:proof-scalar-loss}. Since $u>0$ and $\ell'(\kappa_mu^2)<0$, we have $g(u)>0$. Since $\ell$ is smooth, $g$ is smooth on $(0,\infty)$. At precision $\mathfrak b$, the supplied gradient is therefore $-g(u)\Phi_A-\gamma_{\mathfrak b}E_A$, with $\gamma_{\mathrm{hi}}=0$ and $\gamma_{\mathrm{lo}}=\Gamma$.

\textbf{Step 3. Apply NS5 and prove preservation by induction.} The two summands in the supplied gradient have orthogonal row and column spaces. The next lemma states how the matrix iteration acts on them.
\begin{lemma}[Scalar NS5 response]
\label{lem:ns5-blocks}\label{lem:fixed-ns5}
For $g>0$ and $\gamma\geq0$, we have
\begin{equation}
\operatorname{NS5}\left(
-g\Phi_A-\gamma E_A
\right)
=
-h_{\mathrm{task}}(g,\gamma)\Phi_A
-h_{\mathrm{com}}(g,\gamma)E_A,
 \qquad A\in\{Q,K\}.
\label{eq:ns5-block-decomposition}
\end{equation}
Here, $\operatorname{NS5}$ consists of a normalization step followed by five matrix-polynomial iterations, as defined in Section~\ref{sec:preliminaries}. The polynomial $\psi_5$ is odd and positive on $(0,\infty)$. For $0<t\leq1$,
$
 \min\{t,2/3\}\leq \psi_5(t)\leq U_5=1.203,\,
 \psi_5(t)\leq\omega_0^5t,\, |\psi_5'(t)|\leq882.
$

\end{lemma}
The proof is in Appendix~\ref{app:proof-ns5-blocks}. At $n=0$, the desired form holds with $u=u_0$ and $a=0$. Suppose it holds at step $n$ for one precision. Steps~1--2 give the full supplied gradient at that state. Applying the lemma and subtracting the NS5 update yields
\begin{equation*}
 W_{A,n+1}=
 [u_n+\eta h_{\mathrm{task}}(g(u_n),\gamma)]\Phi_A
 +[a_n+\eta h_{\mathrm{com}}(g(u_n),\gamma)]E_A.
\end{equation*}
The two bracketed coefficients are the same for query and key, so a single pair $u_{n+1},a_{n+1}$ again describes both matrices. Positivity of $\psi_5$ gives $u_{n+1}>u_n>0$ and $a_{n+1}\geq a_n\geq0$. At high precision, $\gamma=0$ makes the common increment zero, so $a_n^{\mathrm{hi}}=0$ for every $n$. This proves the induction and all claims of the proposition.
\end{proof}

\subsection{Proof of Proposition~\ref{prop:learning}}
\label{app:proof-learning}
\begin{proof}
We first rule out a finite limiting task coordinate, then use the global loss value from (\ref{eq:optimal-population-loss}) to identify the limit along training. Fix one precision and suppress its superscript; its error coefficient $\gamma$ is either $0$ or $\Gamma$.

\textbf{Step 1. Prove that the task coordinate diverges.} Proposition~\ref{prop:reduction} gives $u_{n+1}-u_n=\eta h_{\mathrm{task}}(g(u_n),\gamma)>0$. Thus $u_n$ and $m_n=\kappa_mu_n^2$ are strictly increasing. Suppose $u_n\leq R<\infty$ for every $n$. On $[u_0,R]$, the function $u\mapsto h_{\mathrm{task}}(g(u),\gamma)$ is continuous and positive, so its minimum is some $C_R>0$. Every update would then satisfy $u_{n+1}-u_n\geq\eta C_R$, and summing gives $u_n\geq u_0+n\eta C_R$, a contradiction. Hence $u_n\uparrow\infty$ and $m_n\uparrow\infty$.

\textbf{Step 2. Deduce optimal-loss convergence and the gradient limit.} Since $m_n$ increases strictly to infinity and $\ell$ is strictly decreasing, Lemma~\ref{lem:scalar-loss} gives $\mathcal L_n=\ell(m_n)\downarrow\ell_\infty$. Equation (\ref{eq:optimal-population-loss}) identifies this value with the global infimum $\mathcal L^\star$ over the optimized matrices. The same lemma bounds the gradient coefficient by
\begin{equation*}
 0<g(u_n)\leq\frac{2\kappa_m\lambda (T-1)}{r}\,u_ne^{-\kappa_mu_n^2}\longrightarrow0.
\end{equation*}
The exponential factor dominates the factor $u_n$, proving the remaining limit. The argument applies separately at both precisions.
\end{proof}

\subsection{Proof of Proposition~\ref{prop:early-tracking}}
\label{app:proof-early-tracking}
\begin{proof}
We first propagate the task-coordinate difference and accumulate the common coordinate. We then substitute these estimates into the exact one-step logit identity. Finally, we sum the one-step bounds. Throughout, both task coordinates lie in $I_{\mathrm E}$ and $\eta n<T_{\mathrm E}$.

\textbf{Step 1. Compare the coordinates.} Let $d_n=|u_n^{\mathrm{lo}}-u_n^{\mathrm{hi}}|$. Adding and subtracting $F_0(u_n^{\mathrm{lo}})$ in the recurrence gives
\begin{equation}
 \begin{aligned}
 d_{n+1}
 &\leq d_n+\eta|F_0(u_n^{\mathrm{lo}})-F_0(u_n^{\mathrm{hi}})|
       +\eta|F_\Gamma(u_n^{\mathrm{lo}})-F_0(u_n^{\mathrm{lo}})|\\
 &\leq(1+\eta\Lambda_{\mathrm E})d_n+\eta\Gamma^2C_{\mathrm E}^{\mathrm{pert}}.
 \end{aligned}
 \label{eq:early-triangle-decomposition}
\end{equation}
The segment between the two task coordinates lies in $I_{\mathrm E}$, so the second line uses the derivative and forcing bounds from (\ref{eq:fixed-floor-update-constants}). Since $d_0=0$, induction gives
\begin{equation}
 d_n\leq\Gamma^2C_{\mathrm E}^{\mathrm{pert}}\eta\sum_{j=0}^{n-1}(1+\eta\Lambda_{\mathrm E})^j
 \leq\Gamma^2C_{\mathrm E}^{\mathrm{pert}}\eta n e^{\Lambda_{\mathrm E}\eta n}
 \leq\Gamma^2C_{\mathrm E}^{u}.
 \label{eq:early-convolution}
\end{equation}
Indeed, substituting the sum for $d_n$ into (\ref{eq:early-triangle-decomposition}) produces the same sum with one additional term. The remaining inequalities use $1+x\leq e^x$ and $\eta n<T_{\mathrm E}$; the case $\Lambda_{\mathrm E}=0$ is included. For the common coordinate, $a_0^{\mathrm{lo}}=0$ and $0\leq \kappa_j\leq\Gamma C_{\mathrm E}^{\mathrm{com}}$ imply
\begin{equation}
 0\leq a_n^{\mathrm{lo}}=\eta\sum_{j<n}\kappa_j
 \leq\Gamma C_{\mathrm E}^{\mathrm{com}}\eta n\leq\Gamma C_{\mathrm E}^{a}.
 \label{eq:early-common-sum}
\end{equation}

\textbf{Step 2. Bound every term in one logit increment.} Abbreviate $F_n^{\mathrm{lo}}=F_\Gamma(u_n^{\mathrm{lo}})$ and $F_n^{\mathrm{hi}}=F_0(u_n^{\mathrm{hi}})$. The triangle inequality gives
\begin{equation}
 \begin{aligned}
 |F_n^{\mathrm{lo}}-F_n^{\mathrm{hi}}|
 &\leq |F_\Gamma(u_n^{\mathrm{lo}})-F_0(u_n^{\mathrm{lo}})|
       +|F_0(u_n^{\mathrm{lo}})-F_0(u_n^{\mathrm{hi}})|\\
 &\leq\Gamma^2C_{\mathrm E}^{\mathrm{pert}}+\Lambda_{\mathrm E}d_n
 \leq\Gamma^2C_{\mathrm E}^{F}.
 \end{aligned}
 \label{eq:task-response-gap-envelope}
\end{equation}
Since $\operatorname{Logit}_{\max,n}^{\mathfrak b}=\kappa_{\mathrm{com}}(a_n^{\mathfrak b})^2+(C_h\kappa_m/\tau)(u_n^{\mathfrak b})^2$ and $a_n^{\mathrm{hi}}=0$, expanding each square after one update yields
\begin{equation}
 \begin{aligned}
 \Delta_{n+1}-\Delta_n
 &=\kappa_{\mathrm{com}}(2\eta a_n^{\mathrm{lo}}\kappa_n+\eta^2\kappa_n^2)\\
 &\quad+\frac{C_h\kappa_m}{\tau}
 \{2\eta(u_n^{\mathrm{lo}}F_n^{\mathrm{lo}}-u_n^{\mathrm{hi}}F_n^{\mathrm{hi}})
       +\eta^2[(F_n^{\mathrm{lo}})^2-(F_n^{\mathrm{hi}})^2]\}.
 \end{aligned}
 \label{eq:gap-increment-expansion}
\end{equation}
The common term satisfies $|2\eta a_n^{\mathrm{lo}}\kappa_n+\eta^2\kappa_n^2|\leq\Gamma^2\eta(2C_{\mathrm E}^{a}C_{\mathrm E}^{\mathrm{com}}+\eta_{\mathrm E}\bigl(C_{\mathrm E}^{\mathrm{com}}\bigr)^2)$. For the task product, add and subtract $u_n^{\mathrm{lo}}F_n^{\mathrm{hi}}$. Since $u_n^{\mathfrak b}\leq u_{\mathrm E}$ and $F_n^{\mathfrak b}\leq U_5$,
\begin{equation*}
 \begin{aligned}
 |u_n^{\mathrm{lo}}F_n^{\mathrm{lo}}-u_n^{\mathrm{hi}}F_n^{\mathrm{hi}}|
 &\leq u_n^{\mathrm{lo}}|F_n^{\mathrm{lo}}-F_n^{\mathrm{hi}}|+|F_n^{\mathrm{hi}}|d_n\\
 &\leq\Gamma^2(u_{\mathrm E}C_{\mathrm E}^{F}+U_5C_{\mathrm E}^{u}),\\
 |(F_n^{\mathrm{lo}})^2-(F_n^{\mathrm{hi}})^2|
 &=|F_n^{\mathrm{lo}}-F_n^{\mathrm{hi}}|\,|F_n^{\mathrm{lo}}+F_n^{\mathrm{hi}}|
 \leq2\Gamma^2U_5C_{\mathrm E}^{F}.
 \end{aligned}
\end{equation*}
Substitution into (\ref{eq:gap-increment-expansion}), followed by $\eta\leq\eta_{\mathrm E}$, proves $|\Delta_{n+1}-\Delta_n|\leq C_{\mathrm E}^{\mathrm{abs}}\Gamma^2\eta$ with exactly the constant in (\ref{eq:fixed-floor-gap-constant}).

\textbf{Step 3. Sum the increments.} Both precisions have the same initial matrices, so $\Delta_0=0$. Therefore
\begin{equation*}
 |\Delta_n|\leq\sum_{j=0}^{n-1}|\Delta_{j+1}-\Delta_j|
 \leq C_{\mathrm E}^{\mathrm{abs}}\Gamma^2\eta n.
\end{equation*}
This proves the accumulated-gap bound. All constants used in the comparison are independent of $\Gamma$ and of the allowed step size.
\end{proof}

\section{Proofs of Supporting Lemmas}
\label{app:supporting-lemmas}

\subsection{Proof of Lemma~\ref{lem:early-perturbation}}
\label{app:proof-early-perturbation}
\begin{proof}
We compare the normalized task inputs exactly, differentiate the unperturbed update, and then bound the common update.

\textbf{Step 1. Compare the task inputs.} Fix $u>0$ and abbreviate $g=g(u)$, $\mathcal D_0=\sqrt r\,g+\varepsilon_{\mathrm{NS}}$, and $\mathcal D_\Gamma=\sqrt{rg^2+\Gamma^2}+\varepsilon_{\mathrm{NS}}$. Rationalizing the square root gives
\begin{equation}
 \begin{aligned}
 0\leq\frac g{\mathcal D_0}-\frac g{\mathcal D_\Gamma}
 =\frac{g\Gamma^2}{\mathcal D_0\mathcal D_\Gamma(\sqrt{rg^2+\Gamma^2}+\sqrt r\,g)}
 \leq\frac{\Gamma^2}{2\sqrt r\,\mathcal D_0^2}.
 \end{aligned}
 \label{eq:normalized-quadratic-perturbation}
\end{equation}
The last line uses $\mathcal D_\Gamma\geq \mathcal D_0$ and $\sqrt{rg^2+\Gamma^2}+\sqrt r\,g\geq2\sqrt r\,g$. The mean-value theorem on $[\rho_\Gamma(u),\rho_0(u)]$ proves the task-update estimate. Keeping $\mathcal D_0$, rather than replacing it by $\sqrt r\,g$, also retains the stabilizer in this bound.

\textbf{Step 2. Differentiate the exact task update.} The derivative of $g/(\sqrt r\,g+\varepsilon_{\mathrm{NS}})$ with respect to $g$ is $\varepsilon_{\mathrm{NS}}/\mathcal D_0^2$. The chain rule therefore gives $F_0'(u)=\varepsilon_{\mathrm{NS}}\psi_5'(\rho_0(u))g'(u)/\mathcal D_0(u)^2$. $g'(u)$ is obtained directly from $g(u)=-(\kappa_mu/r)\ell'(\kappa_mu^2)$ as $g'(u)=(\kappa_m/r)[-\ell'(m)-2m\ell''(m)]$, where $m=\kappa_mu^2$. Thus the constant $\Lambda_{\mathrm E}$ in (\ref{eq:fixed-floor-update-constants}) depends only on the fixed population loss, ${\mathcal G}_{\mathrm E}$, and the finite polynomial.

\textbf{Step 3. Bound the common update.} Its normalized input is $\Gamma/\mathcal D_\Gamma\in(0,1)$. Positivity and $\psi_5(t)\leq\alpha_5t$ from Lemma~\ref{lem:ns5-blocks} imply $0\leq h_{\mathrm{com}}(g(u),\Gamma)\leq\alpha_5\Gamma/\mathcal D_\Gamma(u)$. This completes the estimates.
\end{proof}

\subsection{Proof of Lemma~\ref{lem:geometry}}
\label{app:proof-geometry}\label{app:proof-population-gradient}
\begin{proof}
We first record the feature identities needed for the matrix calculation. We then differentiate a single example with respect to the full query and key matrices. Finally, we average those gradients over the target and context types.

\textbf{Step 1. Verify the feature identities.} Let $\mathcal E_K=\operatorname{span}\{e_{c,i}:i\in[M]\}$ and $\mathcal E_Q=\operatorname{span}\{e_{z,i}:i\in[M]\}$, and let $\Pi_{\mathcal E_A}$ be the orthogonal projector onto the corresponding span. The two feature spans need not be distinct or orthogonal. Within either family, the Gram identity implies that the squared norm of the sum of its $M$ vectors is $M-M=0$, so the sum is zero. Also, $\sum_i e_{c,i}e_{c,i}^\top$ fixes every $e_{c,j}$ and vanishes on $\mathcal E_K^\perp$, and hence equals $\Pi_{\mathcal E_K}$. The same argument applies to the query family.

Applying $\sum_i\Phi_Ke_{c,i}e_{z,i}^\top$ to $e_{z,j}$ gives $\Phi_Ke_{c,j}=\Phi_Qe_{z,j}$. Both this sum and $\Phi_Q$ vanish on $\mathcal E_Q^\perp$, which proves the first sum identity in the lemma. Interchanging query and key proves the second. The simplex Gram matrix has rank $r=M-1$, so each $\Phi_A$, being an isometry on that span and zero on its orthogonal complement, has $r$ unit singular values. Finally, $\Phi_A\overline x=0$ and the assumed orthogonality of $\widehat k,\widehat q$ to its image give $\Phi_AE_A^\top=0$ and $\Phi_A^\top E_A=0$. These are precisely the row- and column-space orthogonalities. The unit norms in $E_A$ give $\|E_A\|_F=1$.

\textbf{Step 2. Differentiate before restricting the parameter directions.} Let $\mathcal L_{\mathrm{ex}}(W_Q,W_K)$ denote the original cross-entropy for one complete example. Its restriction to the two-coordinate family is $\ell_{\mathrm{ex}}(m)$ from (\ref{eq:scalar-loss}), but the following derivatives are taken before imposing that restriction. For context position $j$, write $L_j=(W_Qz_y)^\top W_Kc_{i_j}$ and $S_j=\tau L_j$ for the scaled score.
Adding a constant to every $S_j$ does not change attention, so \(\sum_j{\partial\mathcal L_{\mathrm{ex}}}/{\partial S_j}=0.\) Evaluate these derivatives at $W_A=u\Phi_A+aE_A$ and put
\(\xi=\sum_j({\partial\mathcal L_{\mathrm{ex}}}/{\partial S_j})
e_{c,i_j}.
\) The chain rule gives
\begin{equation*}
\nabla_{W_Q}\mathcal L_{\mathrm{ex}}
=
\tau\sum_j
\frac{\partial\mathcal L_{\mathrm{ex}}}{\partial S_j}
(W_Kc_{i_j})z_y^\top,
\qquad
\nabla_{W_K}\mathcal L_{\mathrm{ex}}
=
\tau\sum_j
\frac{\partial\mathcal L_{\mathrm{ex}}}{\partial S_j}
(W_Qz_y)c_{i_j}^\top.
\end{equation*}
Substituting (\ref{eq:two-coordinate-qk}) and cancelling the terms proportional to $\sum_j\partial\mathcal L_{\mathrm{ex}}/\partial S_j$ yields
\begin{equation}
 \begin{aligned}
 \nabla_{W_Q}\mathcal L_{\mathrm{ex}}
 &=\tau\sigma_{\mathrm{type}}u\Phi_K\xi
          (\sigma_{\mathrm{com}}\overline x+\sigma_{\mathrm{type}}e_{z,y})^\top,\\
 \nabla_{W_K}\mathcal L_{\mathrm{ex}}
 &=\tau\sigma_{\mathrm{type}}
          (\sigma_{\mathrm{com}}a\widehat k+\sigma_{\mathrm{type}}u\Phi_Qe_{z,y})\xi^\top.
 \end{aligned}
 \label{eq:example-full-gradients}
\end{equation}
The mixed terms in these expressions need not vanish for an individual example. Their population averages are determined next.

\textbf{Step 3. Average using the type symmetry.} Recall
\(\xi=\sum_j({\partial\mathcal L_{\mathrm{ex}}}/{\partial S_j})
e_{c,i_j}.\)
Group the score derivatives by type as \(d_i=\sum_{j:i_j=i}{\partial\mathcal L_{\mathrm{ex}}}/{\partial S_j},\)
then we have \(\xi=\sum_i d_i e_{c,i},\,\sum_i d_i=0.\) Differentiating the score restriction $S_j=\tau s_{\mathrm{com}}+m(\mathbf1\{i_j=y\}-1/M)$ with respect to $m$ gives
\begin{equation*}
\ell_{\mathrm{ex}}'(m)
=
\sum_j
\frac{\partial\mathcal L_{\mathrm{ex}}}{\partial S_j}
\bigl(\mathbf1\{i_j=y\}-1/M\bigr)
=
d_y.
\end{equation*}
Conditional on $y$, the $r$ nonmatching types remain exchangeable, since the event $N_y\geq1$ is invariant under their permutations. Thus $\mathbb E[d_y\mid y]=\ell'(m)$, all $\mathbb E[d_i\mid y]$ for $i\ne y$ are equal, and their sum is $-\ell'(m)$. It follows that
\begin{equation*}
 \mathbb E[\xi\mid y]
 =\ell'(m)e_{c,y}-\frac{\ell'(m)}r\sum_{i\ne y}e_{c,i}
 =\frac Mr\ell'(m)e_{c,y}.
\end{equation*}
Averaging over the uniform target gives $\mathbb E[\xi]=0$, which removes the two mixed terms in (\ref{eq:example-full-gradients}). For the remaining query term,
\begin{equation*}
 \begin{aligned}
 \nabla_{W_Q}\mathcal L
 &=\frac{\kappa_mu\ell'(m)}r
     \sum_{i=1}^M\Phi_Ke_{c,i}e_{z,i}^\top
 =\frac{\kappa_mu\ell'(m)}r\Phi_Q.
 \end{aligned}
\end{equation*}
The second sum identity gives $\nabla_{W_K}\mathcal L=(\kappa_mu/r)\ell'(m)\Phi_K$. This proves the full-gradient formula. 
\end{proof}

\subsection{Proof of Lemma~\ref{lem:scalar-loss}}
\label{app:proof-scalar-loss}\label{app:proof-loss-derivatives}
\begin{proof}
Fix the target and counts. Let $n_{\mathrm{match}}=N_y$ and $n_{\mathrm{other}}=T-N_y$. Equation (\ref{eq:attention-type-mass}) gives
$\pi_y=n_{\mathrm{match}}/(n_{\mathrm{match}}+n_{\mathrm{other}}e^{-m})$ and
$\pi_i=N_ie^{-m}/(n_{\mathrm{match}}+n_{\mathrm{other}}e^{-m})$ for $i\ne y$.
Hence $\pi_y'=\pi_y(1-\pi_y)$ and $\pi_i'=-\pi_y\pi_i$ for $i\ne y$. Write $\widehat p_i=e^{\lambda\pi_i}/\sum_j e^{\lambda\pi_j}$ for the readout probabilities, put $\zeta_i=1-\pi_y+\pi_i$ for $i\ne y$ and $\zeta_y=0$, and let $\nu_1=\sum_i\widehat p_i\zeta_i$. Direct differentiation gives
\[
\ell_{\mathrm{ex}}'(m)
=
\lambda\sum_i \widehat p_i \pi_i'
-\lambda\pi_y'=
-\lambda\pi_y
\left[
(1-\widehat p_y)(1-\pi_y)
+\sum_{i\ne y}\widehat p_i\pi_i
\right]=
-\lambda\pi_y
\sum_{i\ne y}\widehat p_i(1-\pi_y+\pi_i),
\]
where we used $\pi_y'=\pi_y(1-\pi_y)$, $\pi_i'=-\pi_y\pi_i$ for $i\ne y$, and $1-\widehat p_y=\sum_{i\ne y}\widehat p_i$. Therefore, by definition we have $-\ell_{\mathrm{ex}}'(m)=\lambda\pi_y\nu_1.$

There are finitely many count vectors and their probabilities do not depend on $m$, so the population loss is smooth and may be differentiated term by term. If $n_{\mathrm{other}}>0$, then $0<\pi_y<1$ and $\nu_1>0$; if $n_{\mathrm{other}}=0$, the example derivative is zero. Since $M,T\geq2$,
$\mathbb P(n_{\mathrm{other}}>0\mid y)=1-M^{-T}/Z_{M,T}>0$, so $\ell'(m)<0$ at every finite $m$. Moreover, $\zeta_i\leq2(1-\pi_y)$ implies $ 0\leq-\ell_{\mathrm{ex}}'(m)
 \leq2\lambda(1-\pi_y)
 \leq2\lambda(T-1)e^{-m}.$ Averaging proves the upper bound. Finally, $\pi_y\to1$ and $\pi_i\to0$ for $i\ne y$ as $m\to\infty$, so $\ell(m)$ converges monotonically to $\log(e^\lambda+M-1)-\lambda=\ell_\infty$.
\end{proof}

\subsection{Proof of Lemma~\ref{lem:ns5-blocks}}
\label{app:proof-ns5-blocks}\label{app:proof-fixed-ns5}
\begin{proof}
We first show algebraically that each matrix iteration preserves the two gradient directions. We then bound the scalar polynomial and its derivative on the normalized input interval.

\textbf{Step 1. Apply the matrix polynomial to the two orthogonal directions.} By Lemma~\ref{lem:geometry}, $\Phi_AE_A^\top=\Phi_A^\top E_A=0$, $\Phi_A\Phi_A^\top\Phi_A=\Phi_A$, and $E_AE_A^\top E_A=E_A$. Consequently, for $X={b_{\mathrm{task}}}\Phi_A+{b_{\mathrm{com}}}E_A$ with real ${b_{\mathrm{task}}},{b_{\mathrm{com}}}$, we have
\begin{equation*}
 XX^\top X={b_{\mathrm{task}}}^3\Phi_A+{b_{\mathrm{com}}}^3E_A,\qquad
 (XX^\top)^2X={b_{\mathrm{task}}}^5\Phi_A+{b_{\mathrm{com}}}^5E_A.
\end{equation*}
One NS iteration therefore sends $X$ to $\psi({b_{\mathrm{task}}})\Phi_A+\psi({b_{\mathrm{com}}})E_A$. The initial matrix $-g\Phi_A-\gamma E_A$ has squared Frobenius norm $rg^2+\gamma^2$. Following the definition in Section~\ref{sec:preliminaries}, the internal normalization step of NS5 produces signed coefficients $-g/(\sqrt{rg^2+\gamma^2}+\varepsilon_{\mathrm{NS}})$ and $-\gamma/(\sqrt{rg^2+\gamma^2}+\varepsilon_{\mathrm{NS}})$. Applying the internal normalization followed by five iterations and using oddness of $\psi_5$ prove (\ref{eq:ns5-block-decomposition}). 

\textbf{Step 2. Prove the global scalar bounds.} The factorization $\psi(t)=t(\omega_0+\omega_1t^2+\omega_2t^4)$ shows that $\psi$ preserves sign. Indeed, the quadratic in $t^2$ has positive leading coefficient and negative discriminant. Thus $\psi_5$ is positive for every positive input.

Let ${I_{\mathrm{NS}}}=[0,1.203]$. Evaluating $\psi$ at the endpoints and at the real roots of $\psi'$ gives $\psi({I_{\mathrm{NS}}})\subset {I_{\mathrm{NS}}}$ and $\psi([2/3,1.203])\subset[2/3,1.203]$. Also $\psi(t)\geq t$ on $[0,2/3]$. An iterate starting below $2/3$ therefore cannot decrease until it enters the latter interval, and after entering it cannot fall below $2/3$. This proves $\psi_5(t)\geq\min\{t,2/3\}$. The inclusion $\psi({I_{\mathrm{NS}}})\subset {I_{\mathrm{NS}}}$ proves the upper bound $1.203$ for inputs in $[0,1]$. On ${I_{\mathrm{NS}}}$, since $\omega_1t^2+\omega_2t^4\leq0$, hence we have $\psi(t)\leq\omega_0t$. Applying this five times gives $\psi_5(t)\leq\omega_0^5t$. 
Direct differentiation gives $|\psi'|\leq\omega_0$ on $[0,1]$ and $|\psi'|\leq4$ on ${I_{\mathrm{NS}}}$. The chain rule then gives $|\psi_5'|\leq\omega_0 4^4<882$.

\end{proof}

\section{Numerical Illustration of the Two Regimes}
\label{app:toy-experiment}

\label{app:toy-experiment}

We illustrate the two regimes in Theorem~\ref{thm:precision-regimes} with a simple simulation of the reduced scalar dynamics. We use $M=4,\, T=11,\quad u_0=0.1,\, \lambda=4,\,
\kappa_m=1,\, \kappa_{\mathrm{com}}=2,\,
\eta=0.002,\, \varepsilon_{\mathrm{NS}}=10^{-7},\,
\Gamma=10^{-10},\,d=d_h=4$, $\tau=1/2$, $\sigma_{\mathrm{com}}=\sigma_{\mathrm{type}}=\sqrt{2}$, and $\chi=1$. The two trajectories differ only in the prescribed gradient perturbation $\Gamma$;  Figure~\ref{fig:toy-overlap} shows the maximum attention logit under the two precisions. 

\section{Experimental Details}
\label{app:experimental-details}

Our implementation builds on Keller Jordan's \texttt{modded-nanoGPT} codebase and uses a FineWeb dataset. All experiments use the same training configuration summarized in Table~\ref{tab:hyperparameters}. For QK-Norm, we use a parameter-free RMS normalization layer for both queries and keys. For both QK-Norm and QK-Clip, we re-tune the learning rate and method-specific hyperparameters based on validation loss. Experiments on the 124M model are run on two NVIDIA H100 GPUs, with each run taking approximately 10 hours. Experiments on the 1B model are run on 32 NVIDIA H20 GPUs, with each run likewise taking approximately 10 hours. The kernel-level correction benchmarks are conducted on an NVIDIA A40 GPU and require only a few minutes per configuration.

\begin{table}[t]
\centering
\small
\caption{Training hyperparameters for the 124M/1B GPT-2.}
\label{tab:hyperparameters}
\begin{tabular}{@{}ll@{}}
\toprule
Hyperparameter & Value \\
\midrule
Model & 12 layers or 40 layers \\
Sequence length & $1{,}024$ \\
Total batch size & $1{,}048{,}576$ tokens \\
Training steps & $10{,}000$ \\
Training tokens & $10.49$ billion \\
Precision & \ac{bf16} or \ac{fp32} \\
Warmup steps & $700$ \\
Gradient clipping & $1.0$ \\
Weight decay & $0$ \\
Muon learning rate & $1\times10^{-2}$ \\
Adam learning rate & $1\times10^{-3}$ \\
Muon momentum & $0.95$ \\
Muon weight decay & $0$ \\
Validation interval & $250$ steps \\
Checkpoint interval & $250$ steps \\
Default seed & $42,43,\ldots,46$ \\
\bottomrule
\end{tabular}
\end{table}

\section{Additional Experiments}

\subsection{Token Frequency and Column-Selective Attention}
\label{app:token-frequency}

\begin{figure*}[h]
    \centering
    \subfigure[Test-corpus token frequency.]{
        \includegraphics[width=0.44\textwidth]{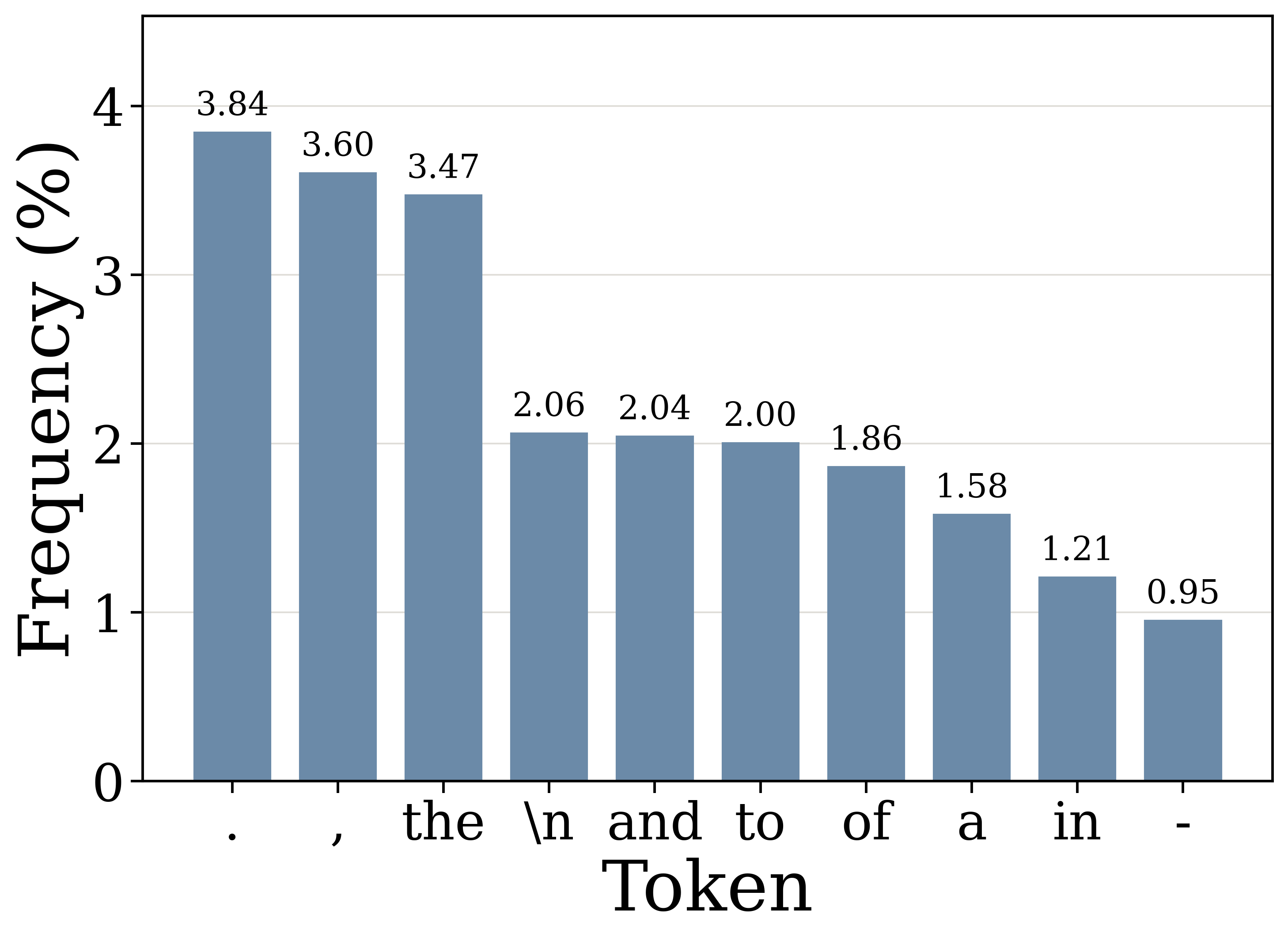}
        \label{fig:test-token-frequency}
    }
    \hspace{0.04\linewidth}
    \subfigure[Key-attention mass share.]{
        \includegraphics[width=0.44\textwidth]{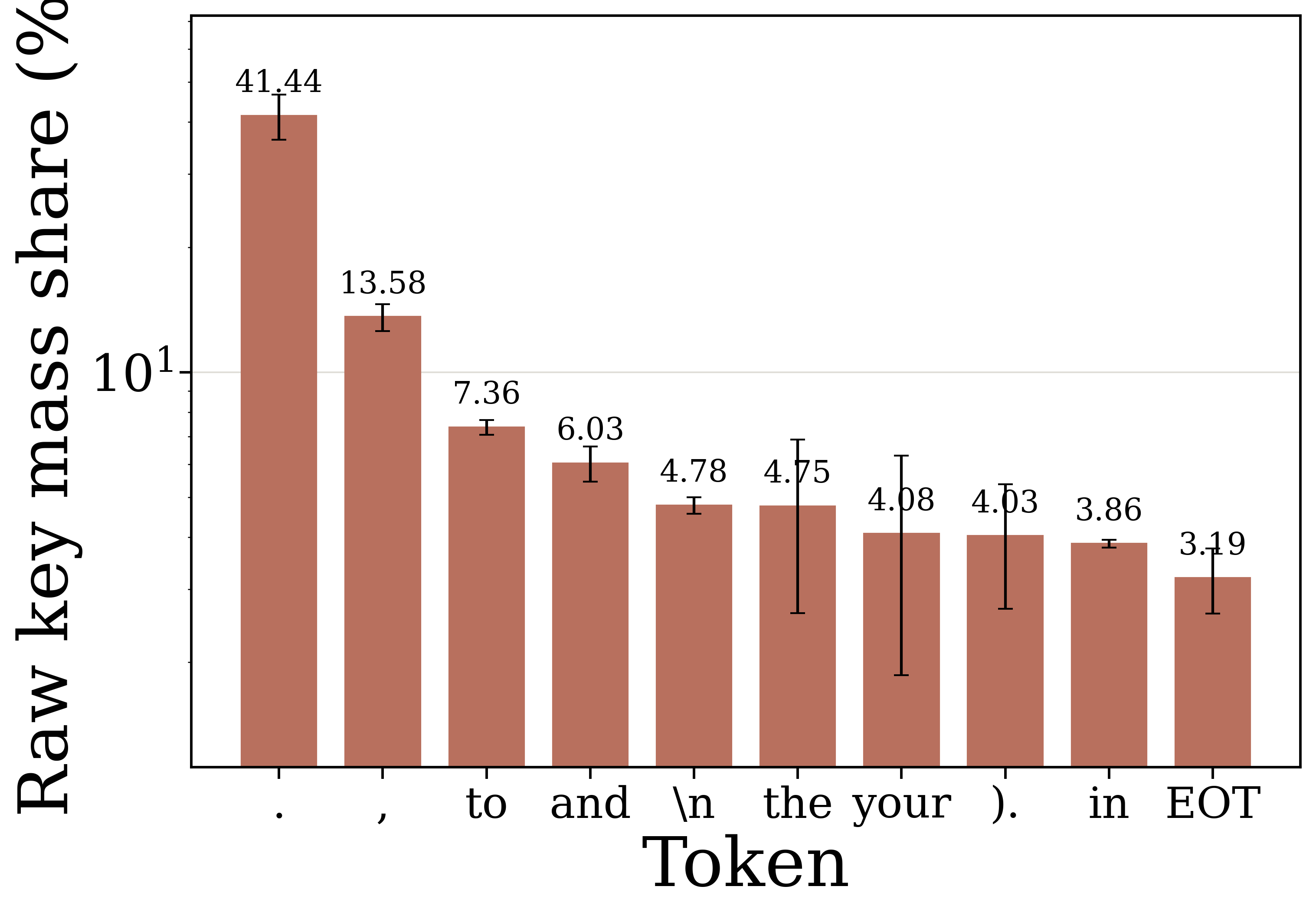}
        \label{fig:key-mass-by-token}
    }
    \caption{
    Corpus-level comparison between token frequency and received key-attention mass for the representative largest-logit RoPE head.
    (a) The ten most frequent tokens in the test corpus.
    (b) The ten token identities receiving the largest aggregate attention mass at key positions. EOT denotes the \texttt{<|endoftext|>} token.
    }
    \label{fig:token-frequency-key-mass}
\end{figure*}

The attention map in Figure~\ref{fig:head-attention-map} illustrates column-selective attention for a representative example. To examine whether this structure persists at the corpus level and how it relates to token frequency, we further aggregate the attention received by key positions according to their token identities over the test corpus. Figure~\ref{fig:token-frequency-key-mass} compares the most frequent tokens in the corpus with the tokens receiving the largest aggregate key-attention mass.

The two rankings exhibit substantial overlap. Seven of the ten most frequent corpus tokens also appear among the ten tokens receiving the largest key-attention mass, and their attention-mass shares are often noticeably larger than their corpus frequencies. The distinction is also evident for \texttt{EOT}, which receives the second-largest key-attention mass despite not appearing among the ten most frequent corpus tokens. This suggests that column selectivity is shaped not only by raw occurrence frequency, but also by token identity and learned structure. Overall, the corpus-level statistics support the observation in section~\ref{sec:data-architecture}: the largest-logit head concentrates attention on a small set of recurring token types.

\subsection{Experiments for 1B model}
\label{app:1Bmodel}
We further evaluate the mitigation methods on the 1B model. Table~\ref{tab:fix-rope-1b} 
shows that all kernel-level methods effectively suppress excess logit growth and achieve lower validation losses than vanilla \ac{FA}, QK-Norm, and QK-Clip. Moreover, \texttt{O32}+\texttt{P32} consistently improves over \texttt{O32} in both metrics across different positional encodings. These results are consistent with the observations in the main experiments.

\begin{table}[h]
\centering
\caption{Mitigation results under RoPE at step $10{,}000$. Mean $\pm$ std over five seeds.}
\label{tab:fix-rope-1b}
\begin{tabular}{lcc}
\toprule
Setting & $\operatorname{Logit}_{\max}\,(\downarrow)$ & $\text{Val. loss}\,(\downarrow)$ \\
\midrule
Vanilla \textsc{FA-16}
    & $46592\pm10752$ & $2.8631\pm0.0011$ \\
\midrule
\texttt{O32}
    & $1580\pm252$ & $2.8624\pm0.0005$ \\
\texttt{O16}
    & $1568\pm8$ & $2.8627\pm0.0005$ \\
\texttt{O32}+\texttt{P32}
    & $1376\pm80$ & $2.8619\pm0.0004$ \\
\texttt{O16}+\texttt{P32}
    & $1304\pm57$ & $2.8624\pm0.0008$ \\
\midrule
QK-Clip
    & $796\pm6$ & $2.8630\pm0.0006$ \\
QK-Norm
    & $62.75\pm0$ & $2.8734\pm0.0006$ \\
\bottomrule
\end{tabular}
\end{table}


\subsection{Additional Experiments under NoPE and sinusoidal}
\label{app:additional-pe-experiments}

The main text uses RoPE to separate precision-dependent logit growth from ordinary task learning and to identify the structure of the numerical gradient errors. We now examine the same signatures under NoPE and sinusoidal. The additional measurements support a common qualitative picture of broad logit lift, nearly rank-one gradient discrepancies, and increasingly persistent reference directions.

\paragraph{Scope and notation.} We use the training and paired-gradient conventions of Sections~\ref{subsec:observation-setting} and~\ref{sec:noise-model}. We focus on the max-logit heads, namely layer 1 head 5 (L1H5) in the NoPE setting and layer 11 head 3 (L11H3) in the sinusoidal setting.  

\subsubsection{Positional architectures}
\label{app:positional-architectures}

\begin{figure}[h]
    \centering
    \includegraphics[width=0.42\linewidth]{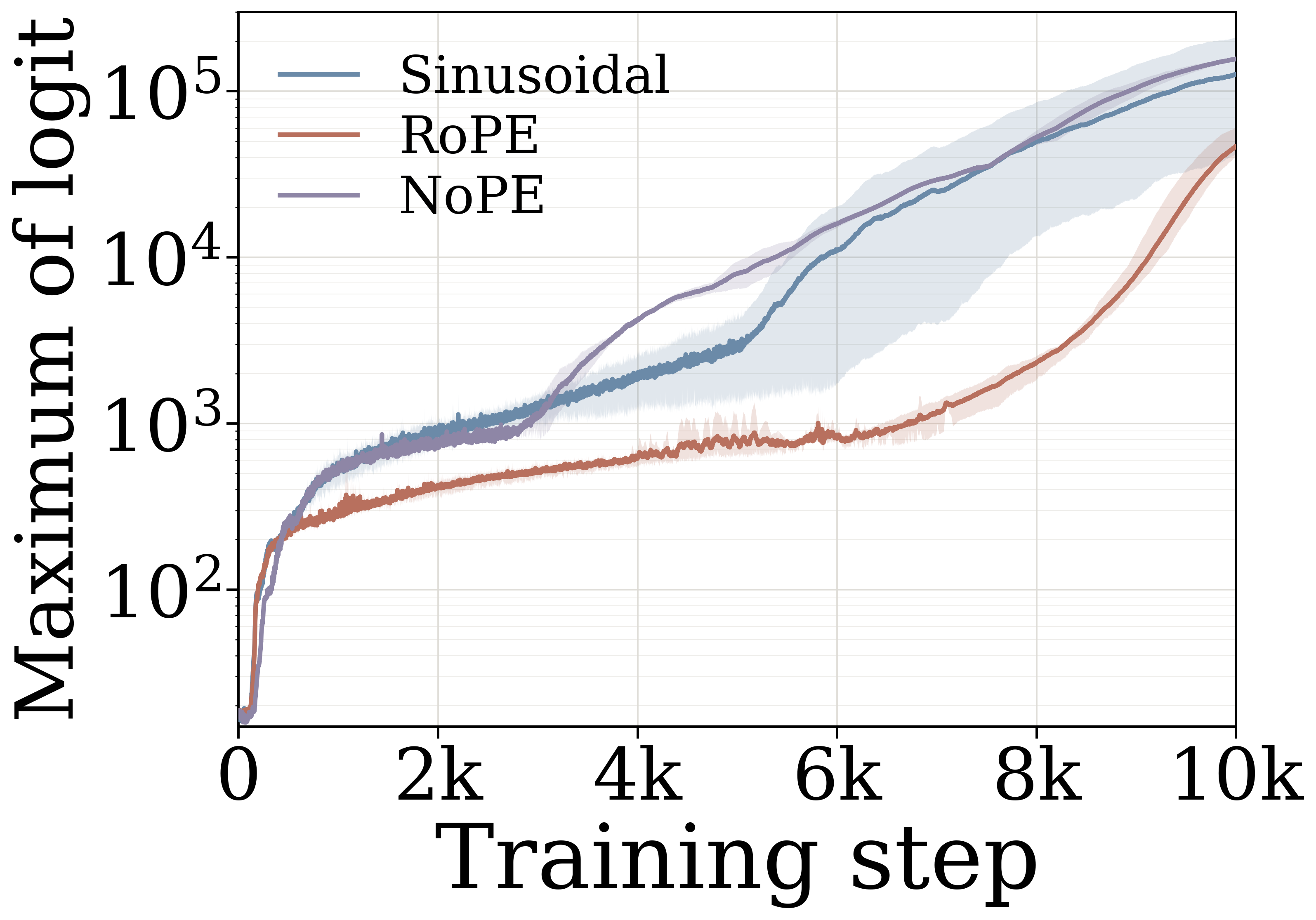}
    \caption{
\textbf{Two-stage attention-logit dynamics across positional architectures.}
RoPE, sinusoidal positional encoding, and NoPE consistently exhibit an early stage in which low-precision \textsc{FA} logit growth slows, followed by a late stage in which the logits re-accelerate and exhibit excess growth.
}
    \label{fig:pe-two-stage}
\end{figure}

Figure~\ref{fig:pe-two-stage} shows the maximum attention-logit trajectories under RoPE, sinusoidal positional encoding and NoPE. They consistently exhibit the same two-stage behavior: the growth of the low-precision \textsc{FA} logits first enter an approximately linear growth regime, and is followed by a later re-acceleration with substantially faster excess growth. NoPE and Sinusoidal logits reach larger logits than RoPE. These results indicate that the extent of late-stage logit growth is architecture dependent, while the slowdown--re-acceleration pattern is consistently observed.

\subsubsection{Common-mode lift within the affected head}
\label{app:pe-common-lift}

\begin{figure}[H]
\centering
\subfigure[NoPE, L1H5]{
    \includegraphics[width=0.4\linewidth]{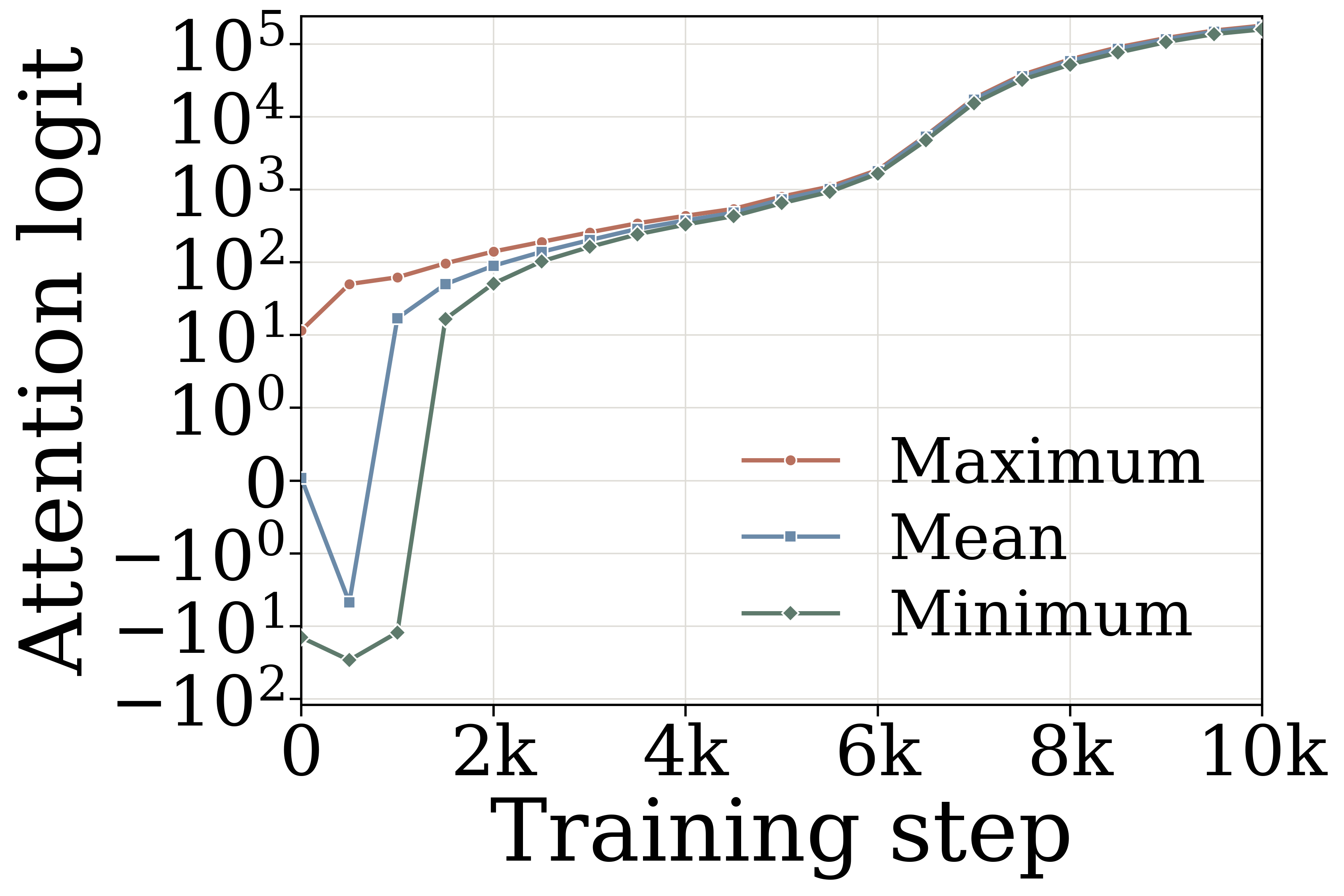}
}
\hspace{0.05\linewidth}
\subfigure[Sinusoidal, L11H3]{
    \includegraphics[width=0.4\linewidth]{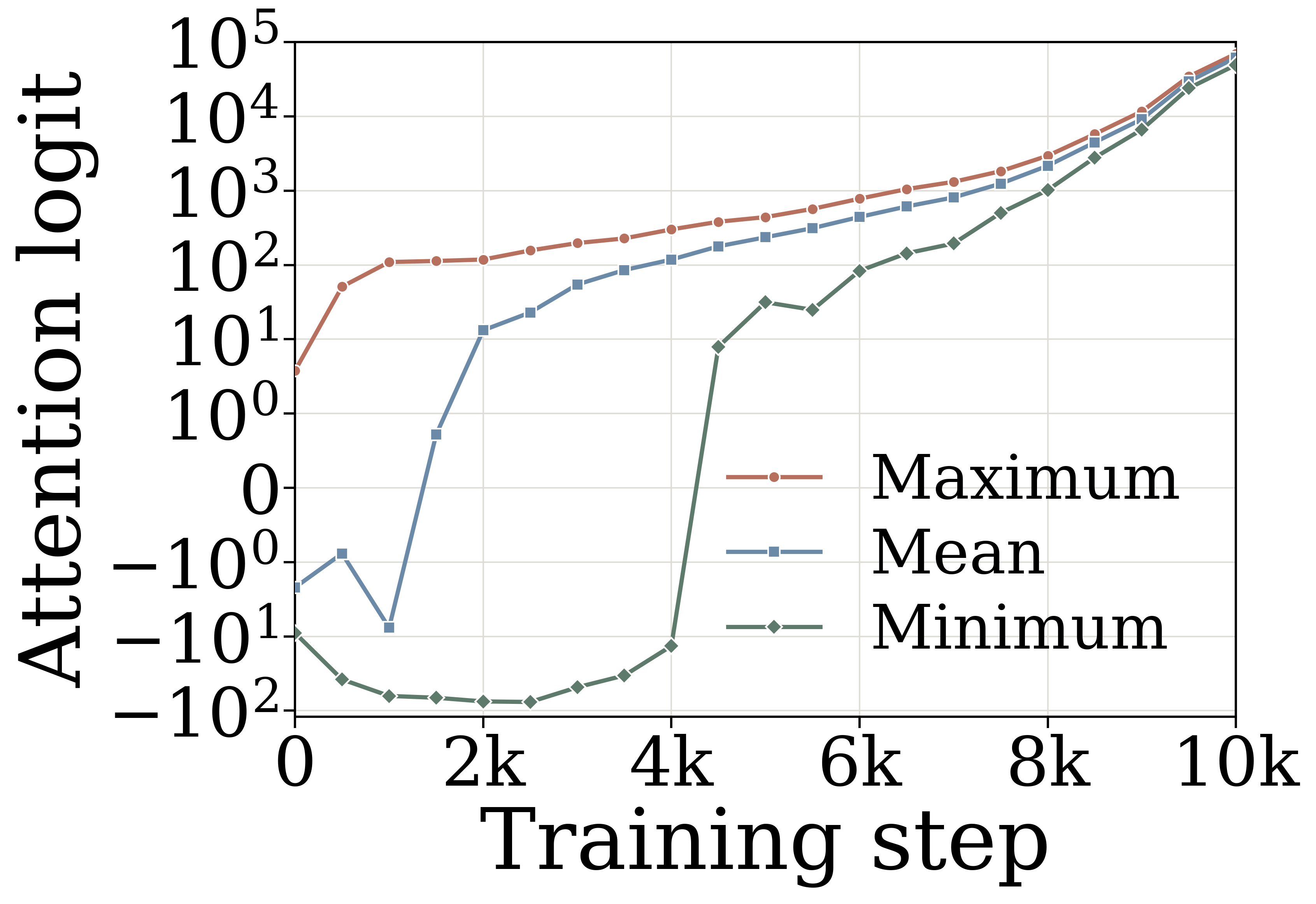}
}
\caption{\textbf{Joint growth of the minimum, mean, and maximum logits.} Statistics over finite causal entries in the indicated heads. Both heads develop a later common lift. These fixed-head quantities need not equal the maximum taken over all attention heads.}
\label{fig:app-pe-common-lift}
\end{figure}

Figure~\ref{fig:app-pe-common-lift} extends the common-mode measurements in Figure~\ref{fig:head-logit-statistics} to NoPE and sinusoidal. In both heads, the minimum eventually becomes positive and rises together with the mean and maximum, indicating common-mode lift rather than an isolated extreme.

\subsubsection{Rank-one structure and alignment of the gradient errors}
\label{app:pe-rank-one}

\begin{figure}[H]
\centering
\subfigure[NoPE, L1H5]{
    \includegraphics[width=0.4\linewidth]{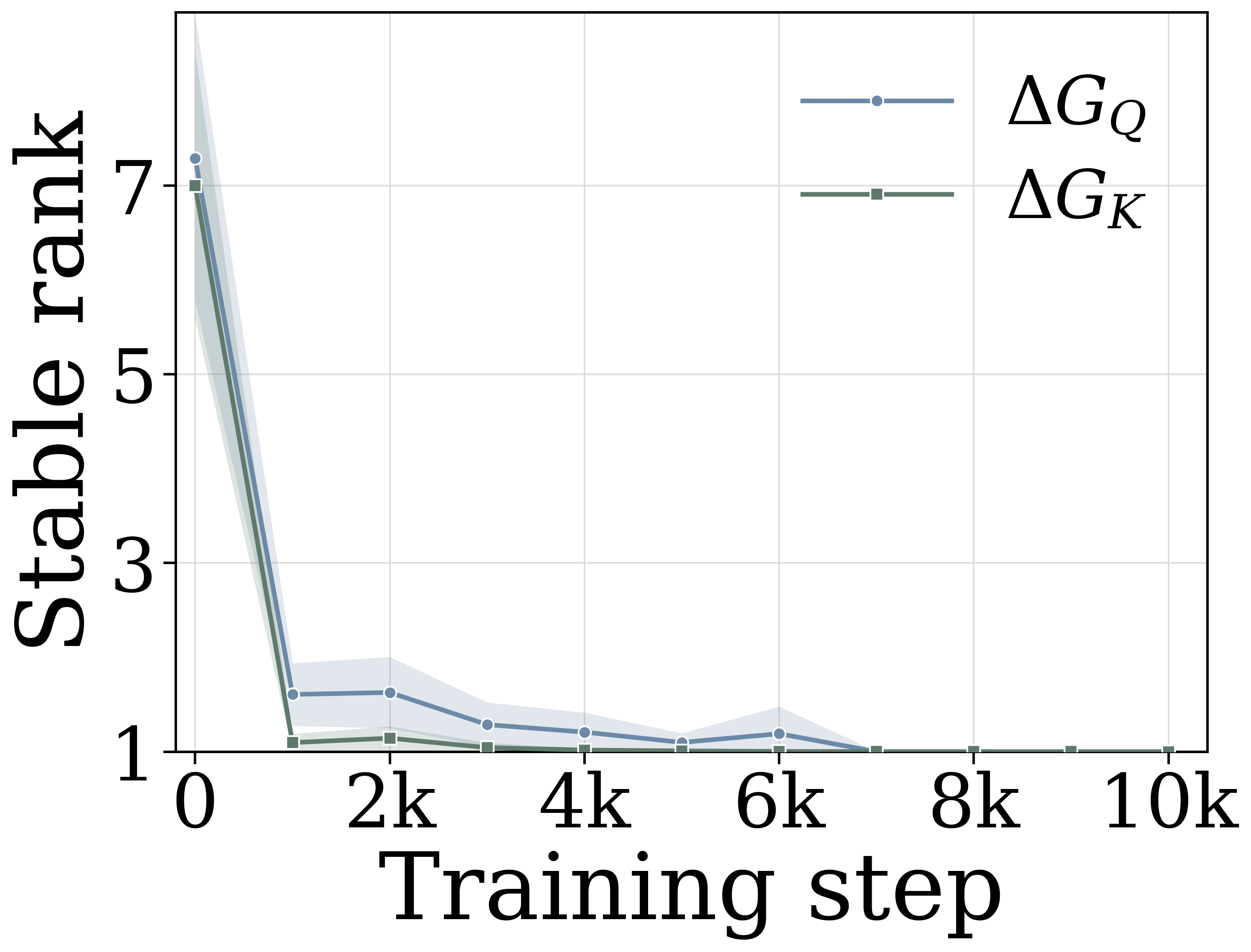}
}
\hspace{0.05\linewidth}
\subfigure[Sinusoidal, L11H3]{
    \includegraphics[width=0.4\linewidth]{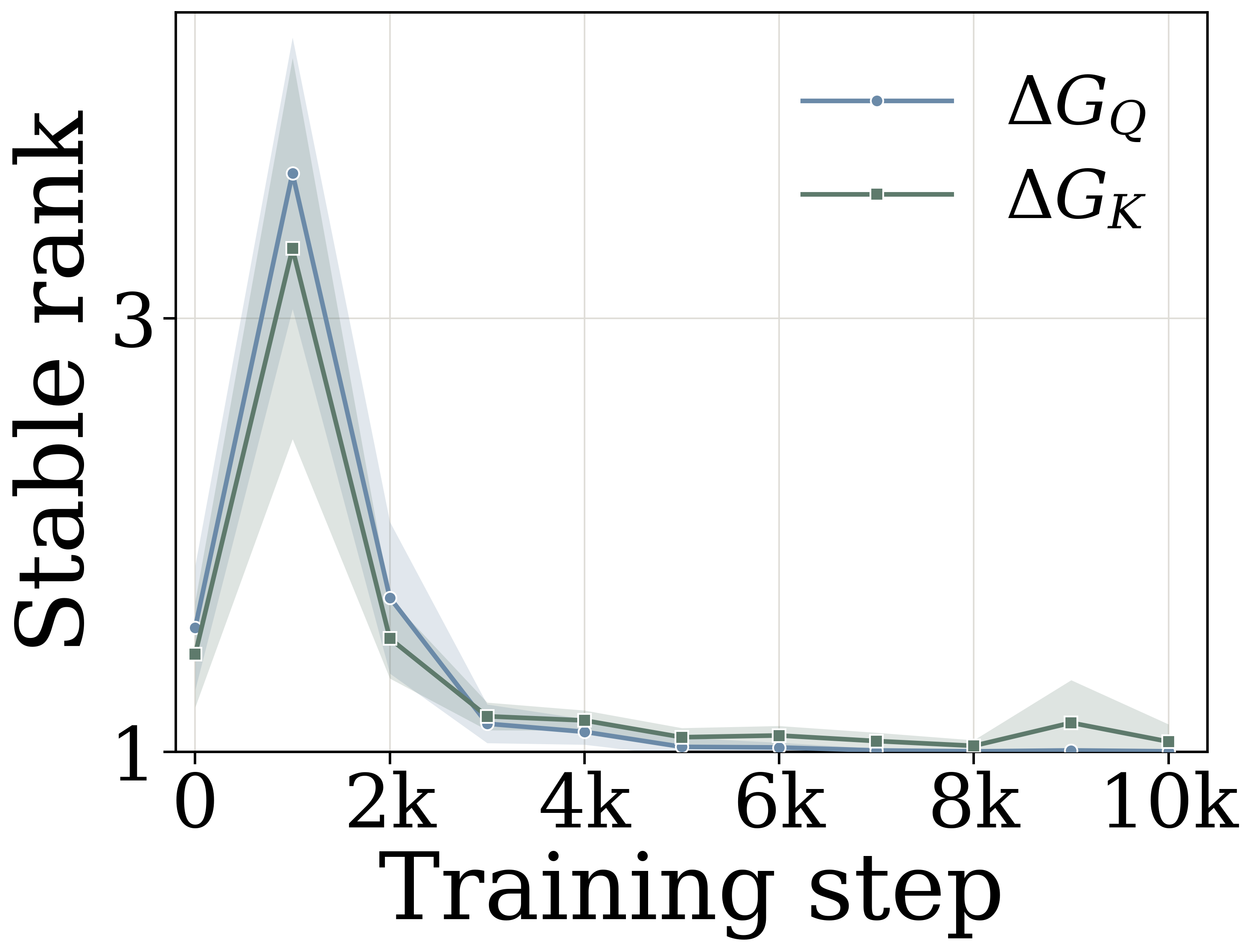}
}
\caption{\textbf{Nearly rank-one query- and key-gradient discrepancies beyond RoPE.} Stable ranks of $\Delta G_Q$ and $\Delta G_K$ during training, using the same definition as Figure~\ref{fig:rank-one-stable-rank}. Despite different transients, both architectures approach stable rank one in the later checkpoints. }
\label{fig:app-pe-stable-rank}
\end{figure}

\paragraph{Spectral concentration} appears in both architectures. Figure~\ref{fig:app-pe-stable-rank} applies $\operatorname{srank}(Z)=\|Z\|_F^2/\|Z\|_2^2$ to the paired discrepancies $\delta G_Q$ and $\delta G_K$. NoPE ranks fall sharply from initialization, while sinusoidal first exhibits a transient peak. Both approach one at later checkpoints, extending the nearly rank-one error geometry beyond RoPE. 

\begin{figure}[H]
\centering
\subfigure[NoPE, L1H5]{
    \includegraphics[width=0.4\linewidth]{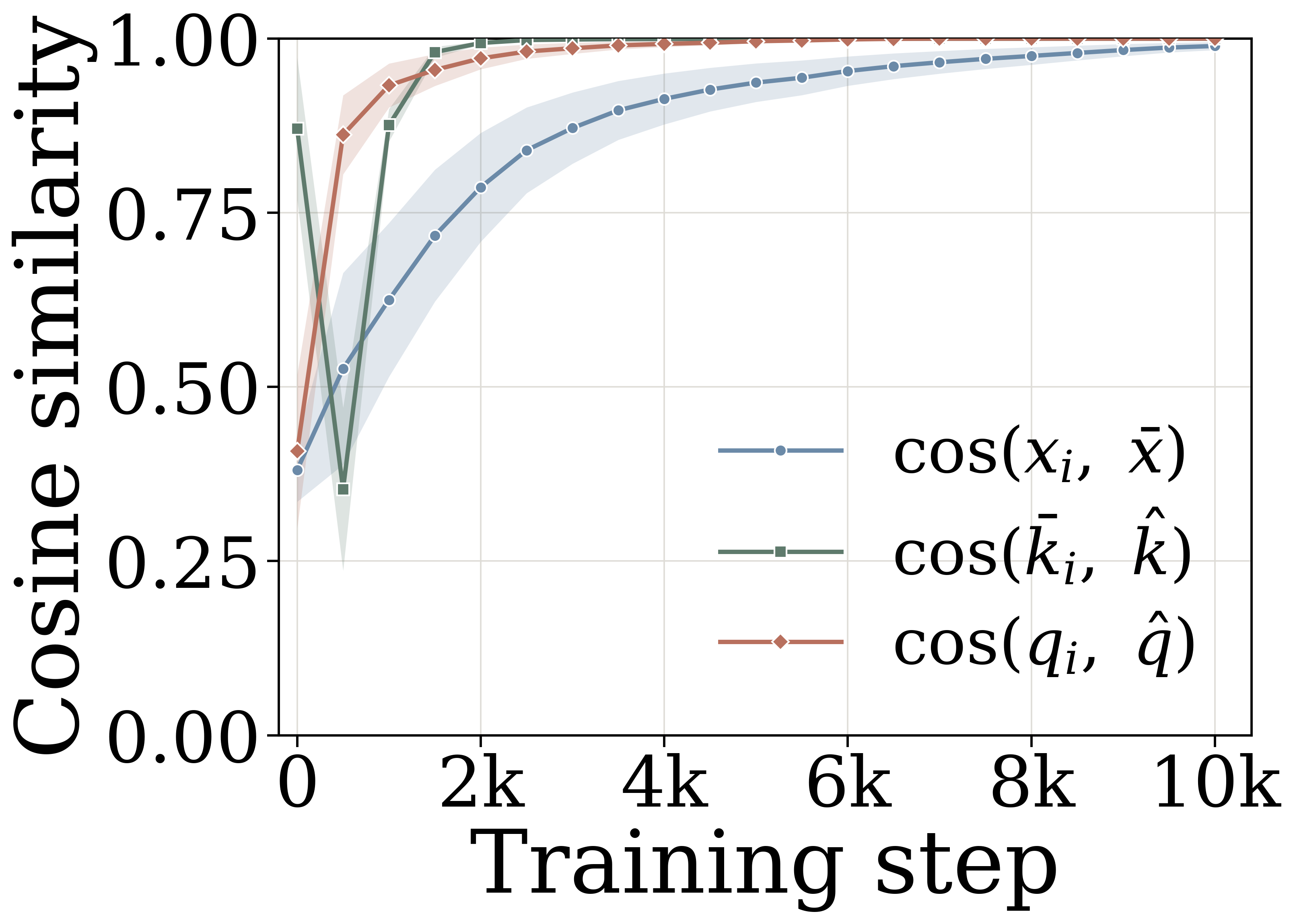}
}
\hspace{0.05\linewidth}
\subfigure[Sinusoidal, L11H3]{
    \includegraphics[width=0.4\linewidth]{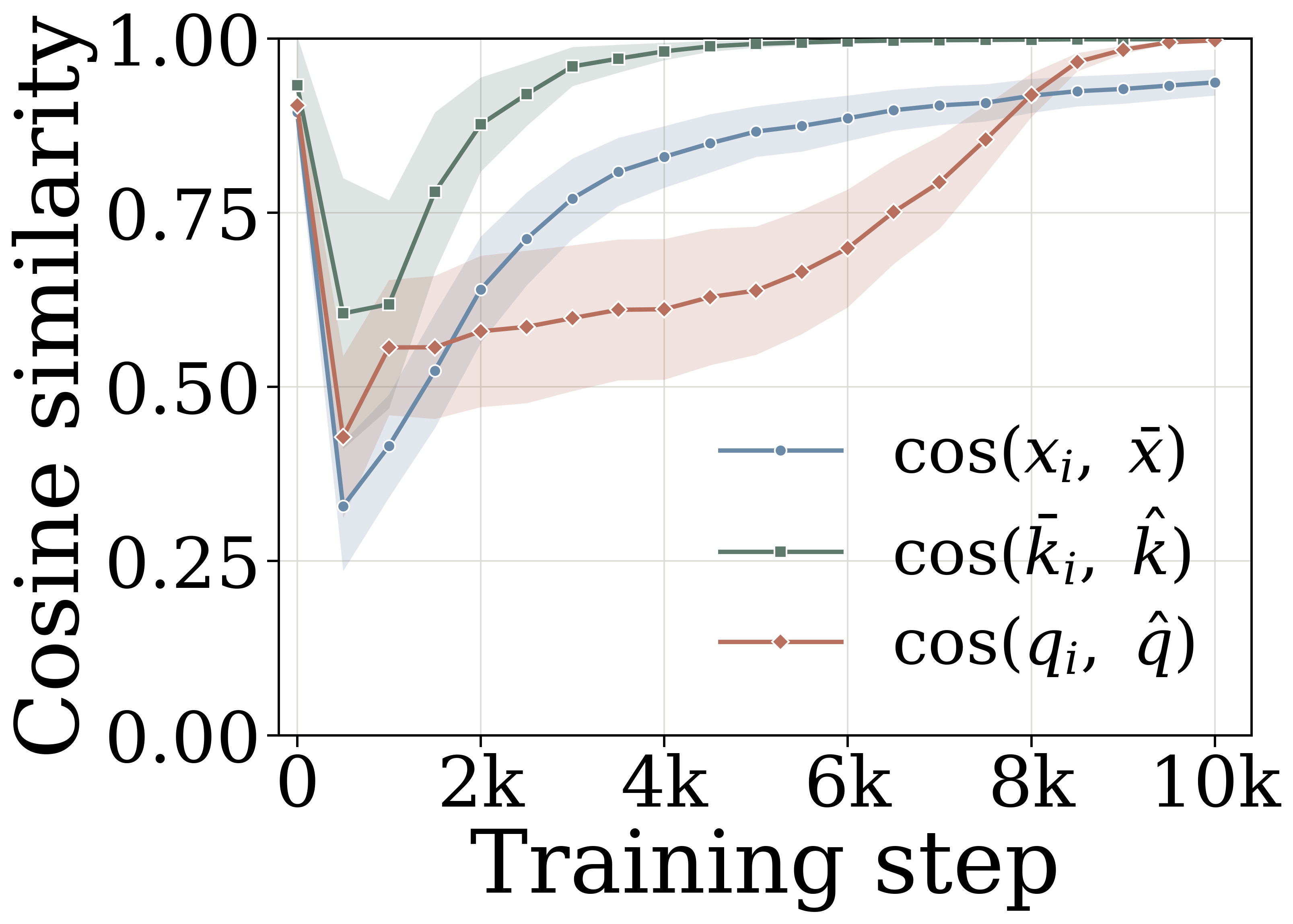}
}
\caption{\textbf{Alignment of the factors in the gradient-error identities.} The three curves compare token inputs, effective keys, and effective queries with $\overline x$, $\widehat k$, and $\widehat q$, respectively. NoPE shows increasingly strong alignment of all three factors. In sinusoidal, the effective key aligns sooner than the query factor, and the input alignment remains below one. The dashed line marks perfect alignment.}
\label{fig:app-pe-factor-alignment}
\end{figure}

\paragraph{Input and effective query--key factors} explain why mean directions are useful candidates. Figure~\ref{fig:app-pe-factor-alignment} compares $x_i$ with $\overline x$, the attention-weighted key $\overline k_i$ with $\widehat k$, and the query $q_i$ with $\widehat q$, using the definitions in Section~\ref{sec:noise-model}. These alignments strengthen over training in both examples. This behavior supports the same factor-based construction of the candidate directions as in the RoPE analysis.

\begin{figure}[H]
\centering
\subfigure[NoPE, L1H5]{
    \includegraphics[width=0.4\linewidth]{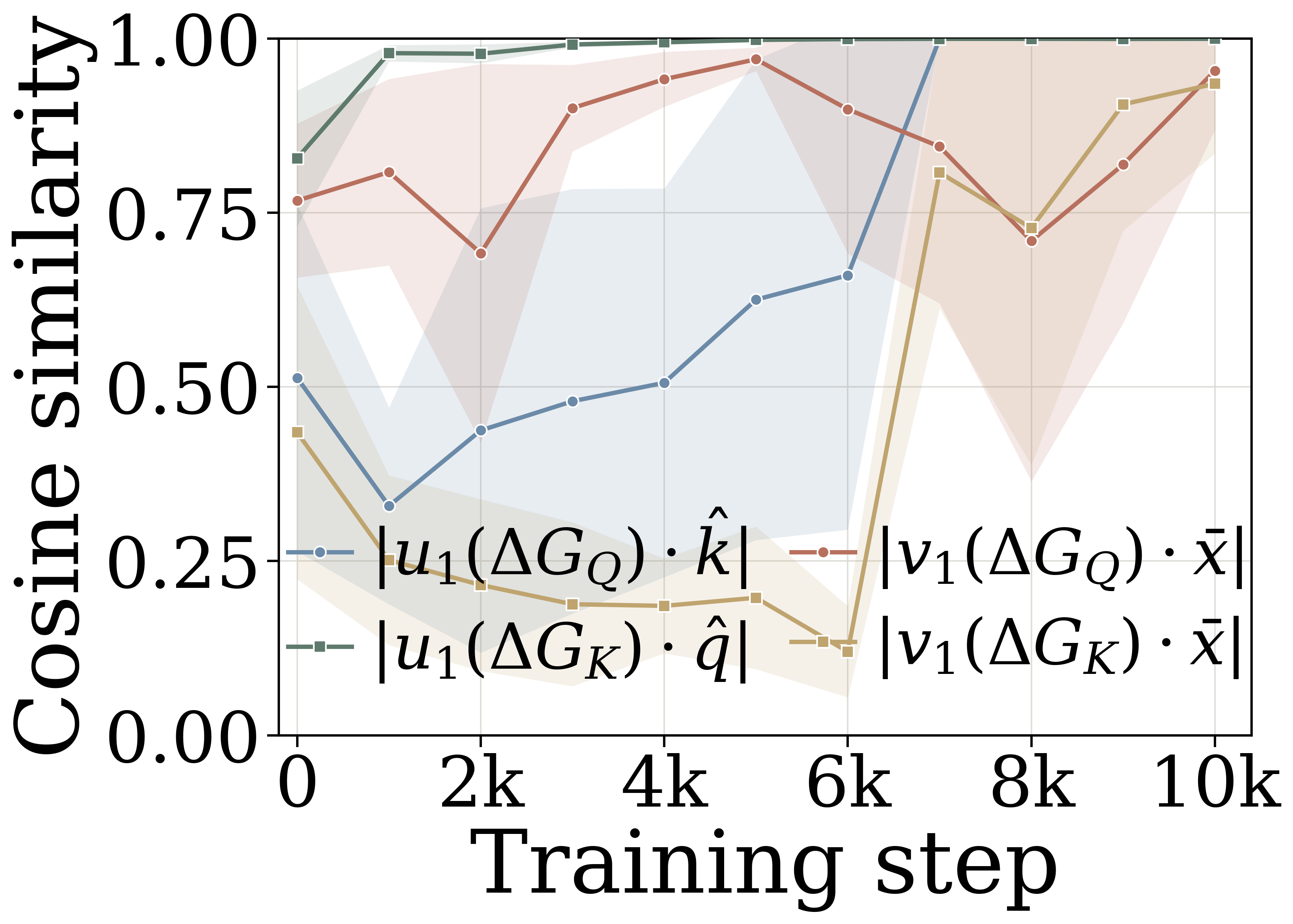}
}
\hspace{0.05\linewidth}
\subfigure[Sinusoidal, L11H3]{
    \includegraphics[width=0.4\linewidth]{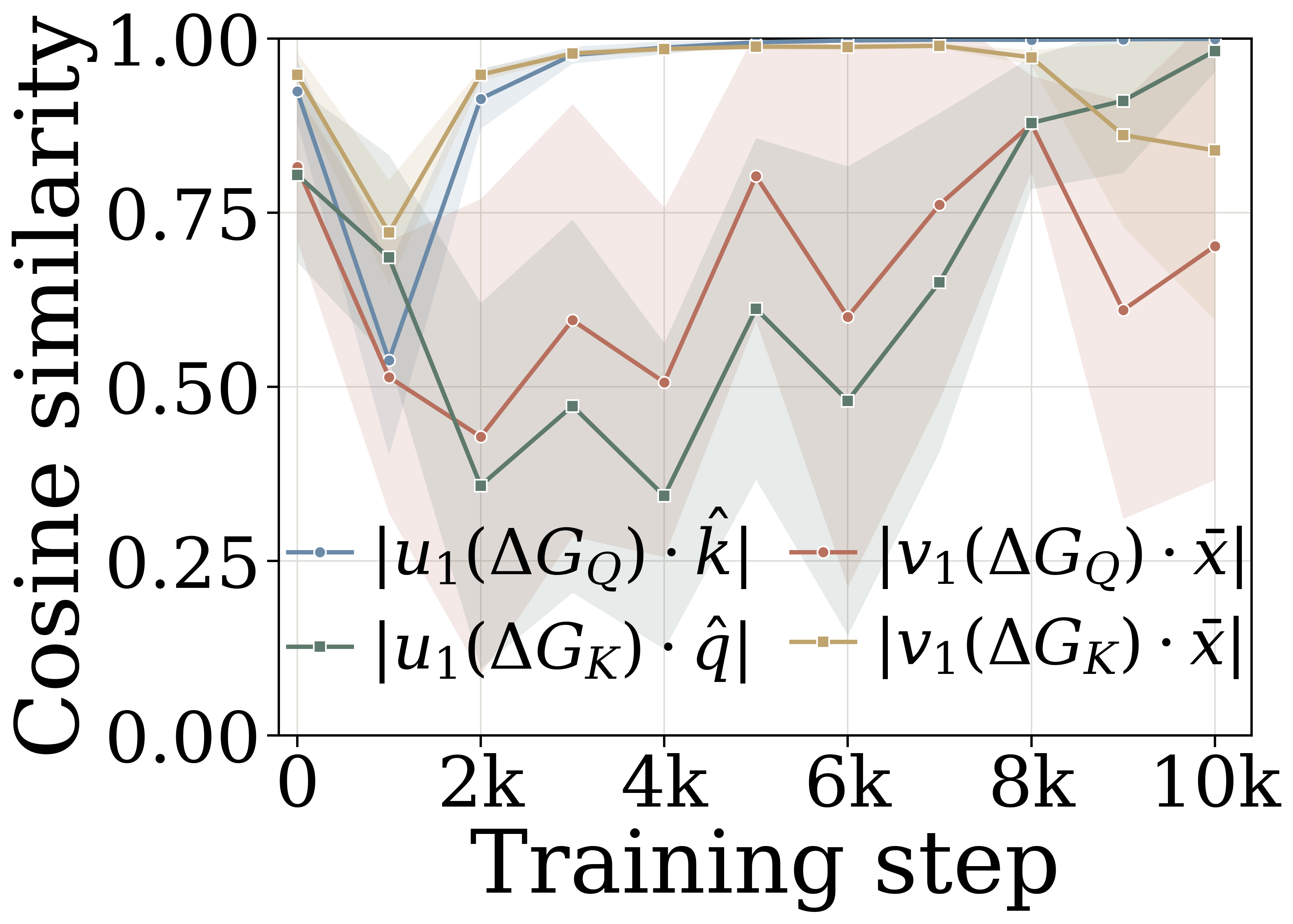}
}
\caption{\textbf{Singular-axis alignment with the proposed rank-one factors.} For each discrepancy, the left singular vector is compared with its predicted head-space direction and the right singular vector with $\overline x$.}
\label{fig:app-pe-singular-alignment}
\end{figure}

\paragraph{Leading singular vectors} provide a separate test of the proposed directions. Let $u_1(Z)$ and $v_1(Z)$ be the leading left and right singular vectors of $Z$. As shown in Figure~\ref{fig:app-pe-singular-alignment}, under the NoPE setting, the singular directions become well-aligned with the predicted directions after thousands of training steps. In the sinusoidal setting, both directions exhibit consistent alignment throughout most of the training trajectory, generally maintaining a cosine similarity greater than 0.5. Consequently, Eqn.~\ref{eq:gq-rank1} remains useful projection decompositions.

\subsubsection{Temporal persistence of the reference directions}
\label{app:pe-axis-persistence}

\begin{figure}[H]
\centering
\subfigure[$\overline x$, layer 1]{
    \includegraphics[width=0.31\linewidth]{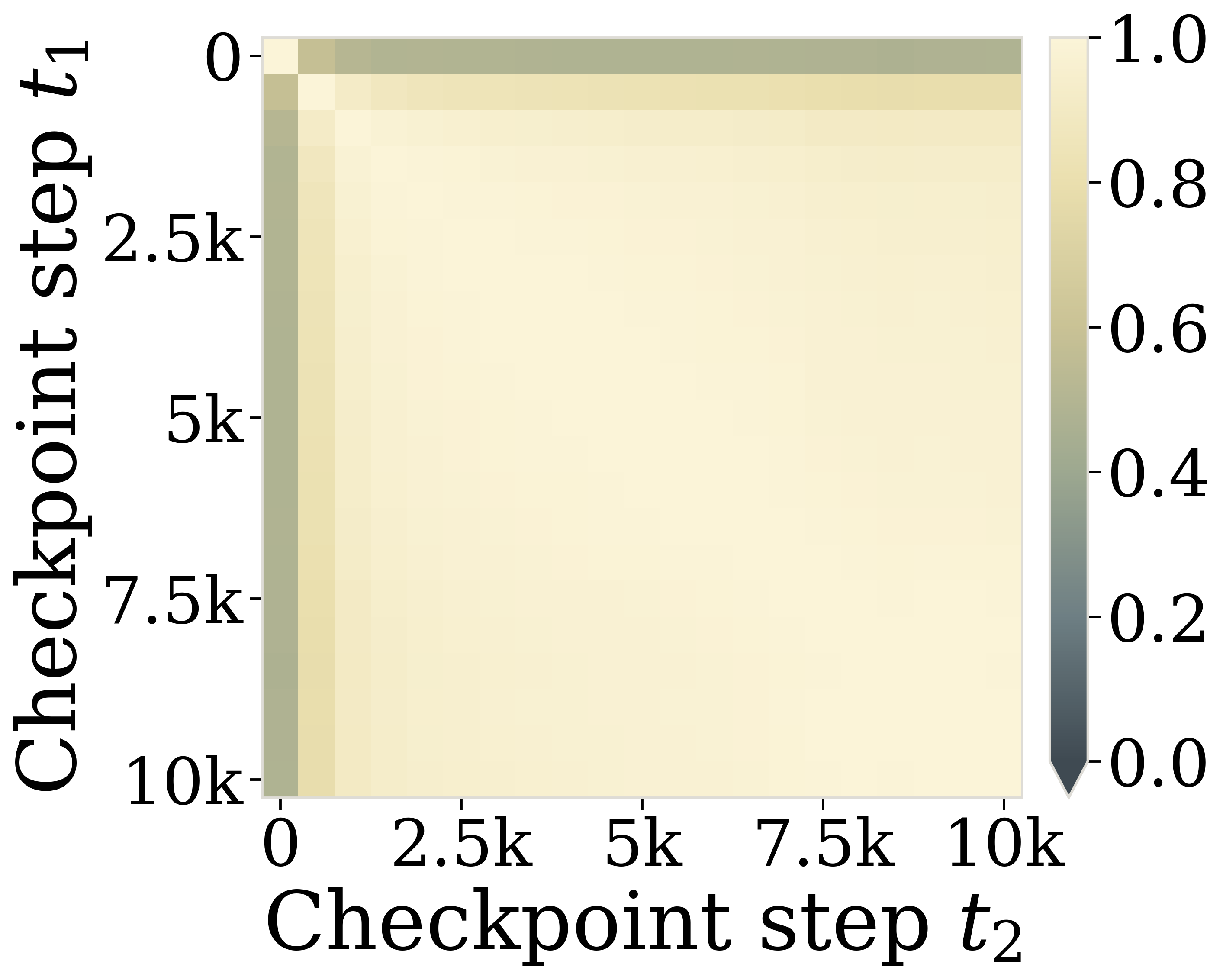}
}
\hfill
\subfigure[$\widehat k$, L1H5]{
    \includegraphics[width=0.31\linewidth]{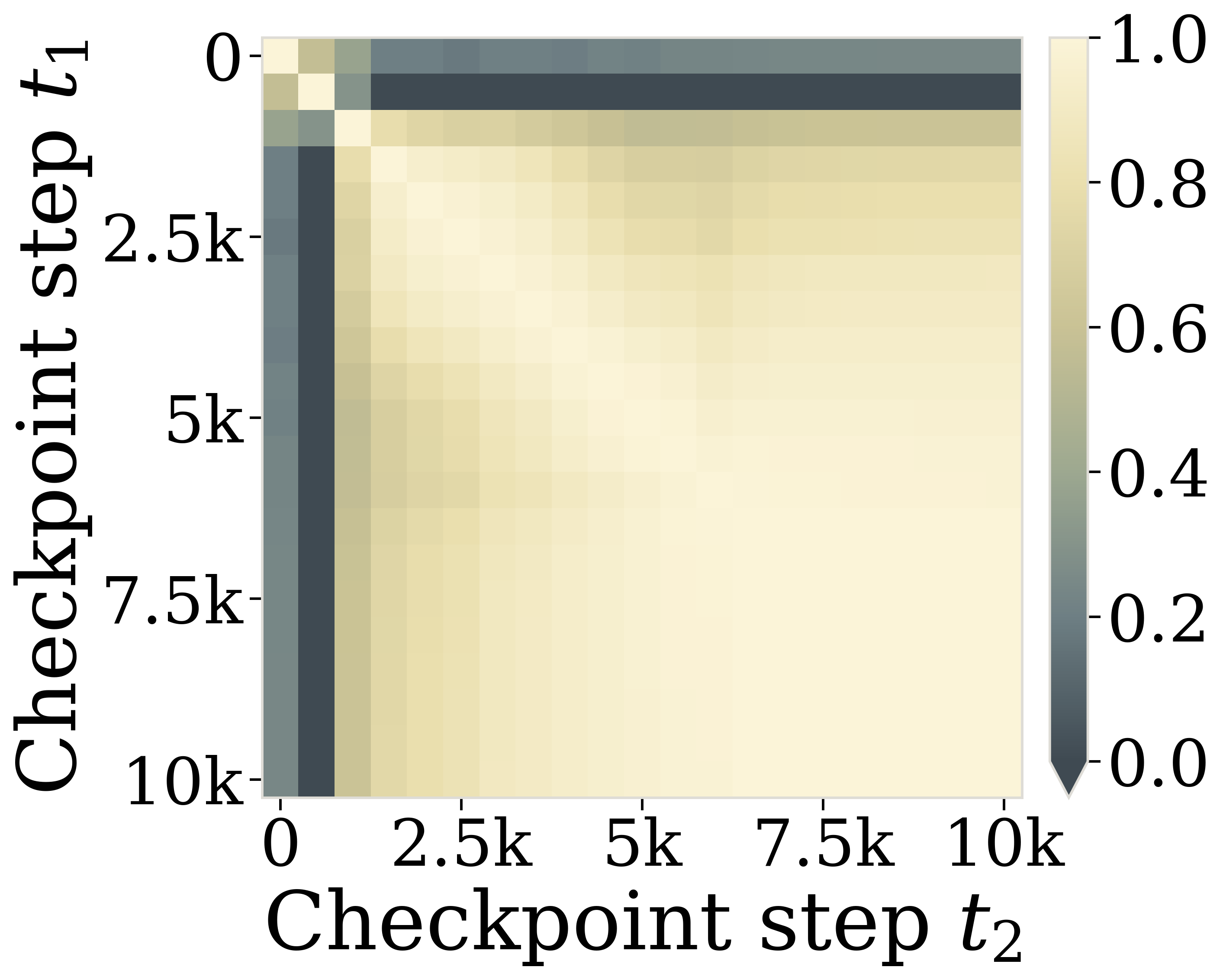}
}
\hfill
\subfigure[$\widehat q$, L1H5]{
    \includegraphics[width=0.31\linewidth]{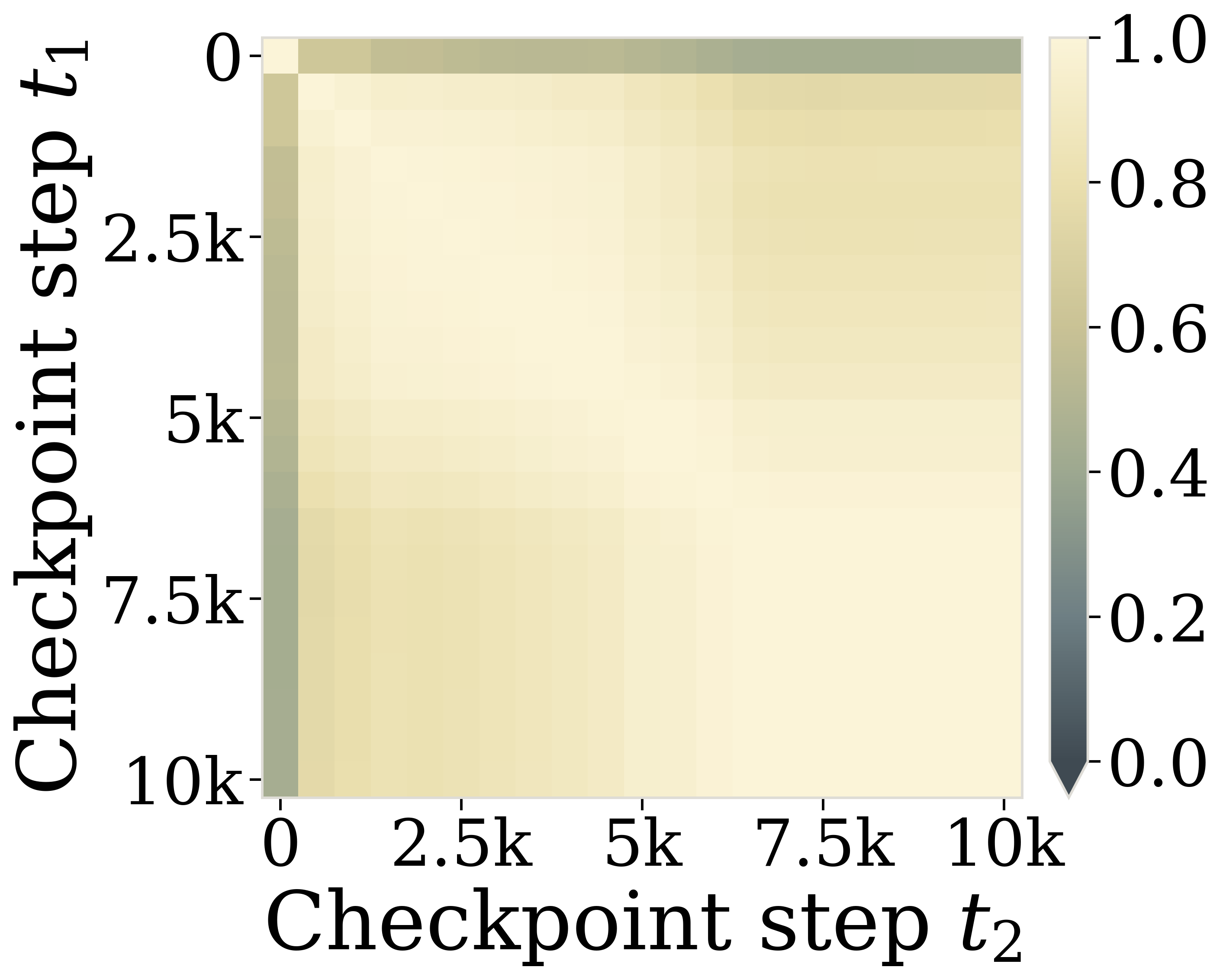}
}
\caption{\textbf{Persistence of the mean-input and query--key directions under NoPE.} Each panel shows cosine similarity between the indicated direction at two checkpoints, with the displayed color bar giving its scale.}
\label{fig:app-nope-axis-persistence}
\end{figure}

\begin{figure}[H]
\centering
\subfigure[$\overline x$, layer 11]{
    \includegraphics[width=0.31\linewidth]{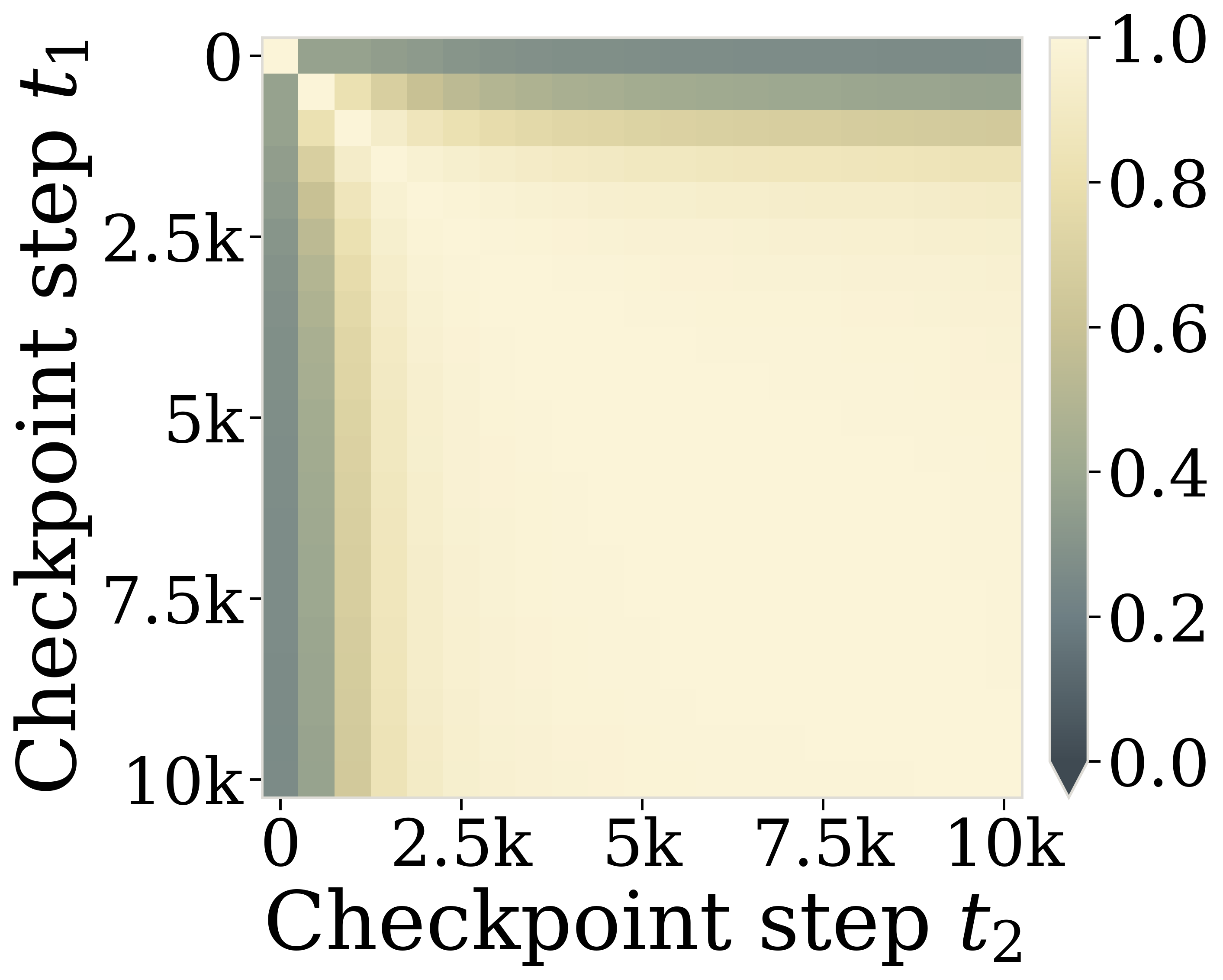}
}
\hfill
\subfigure[$\widehat k$, L11H3]{
    \includegraphics[width=0.31\linewidth]{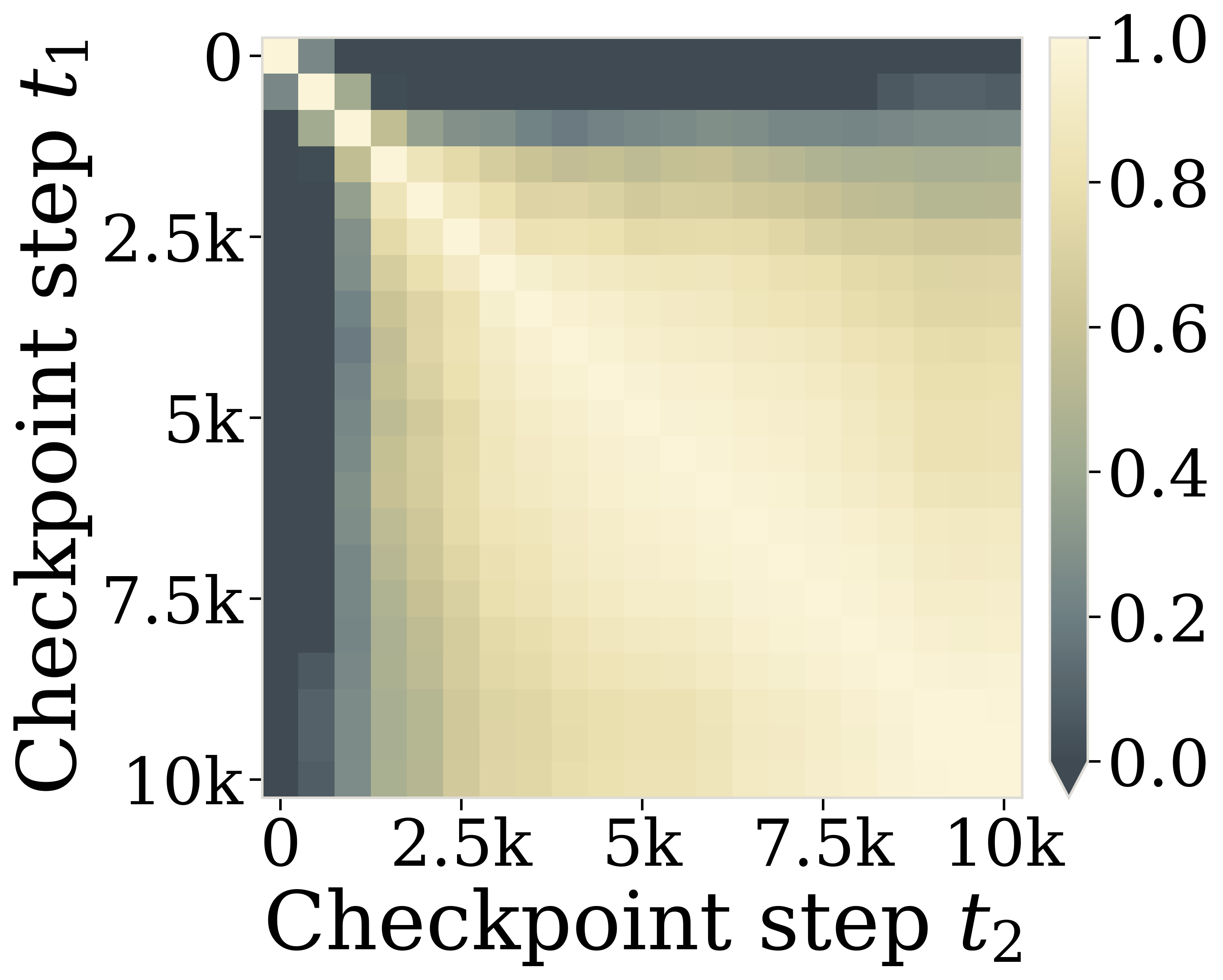}
}
\hfill
\subfigure[$\widehat q$, L11H3]{
    \includegraphics[width=0.31\linewidth]{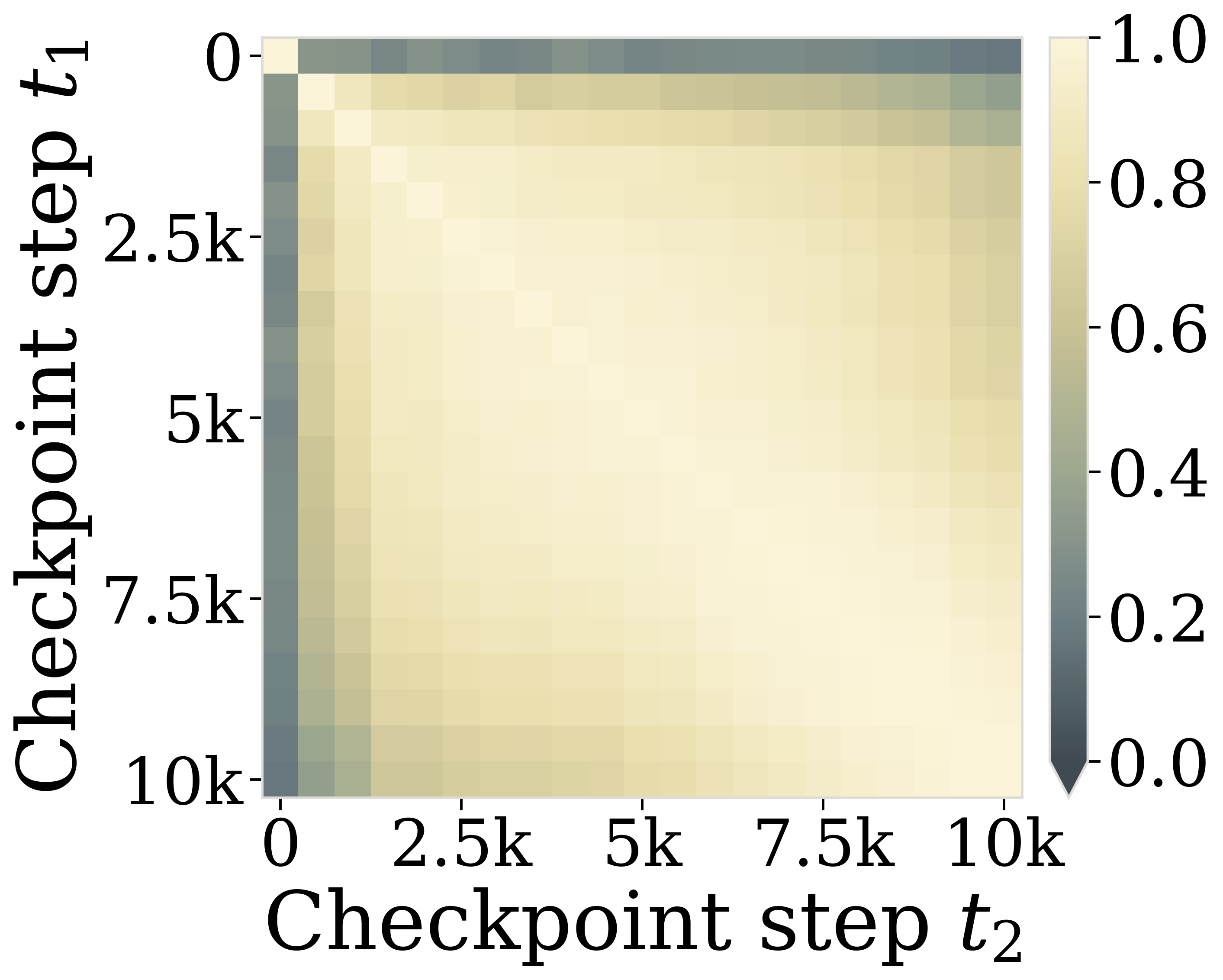}
}
\caption{\textbf{Persistence of the corresponding directions under sinusoidal.} Each panel shows cosine similarity between the indicated direction at two checkpoints, with the displayed color bar giving its scale. The same checkpoint-pair diagnostic is applied to the layer-11 mean input and the L11H3 query/key directions.  }
\label{fig:app-sinpe-axis-persistence}
\end{figure}

Figures~\ref{fig:app-nope-axis-persistence} and~\ref{fig:app-sinpe-axis-persistence} extend the checkpoint-to-checkpoint comparison in Figure~\ref{fig:common-axis-persistence}. For a normalized direction $v_t\in\{\overline x_t,\widehat k_t,\widehat q_t\}$, a heatmap entry compares $v_{t_1}$ and $v_{t_2}$ by cosine similarity. In both architectures, broad high-similarity regions develop away from the initial checkpoints, showing that the reference directions change slowly over much of the later window.

\end{document}